\documentclass[11pt,onecolumn]{article}
\usepackage[margin=1.1in]{geometry}
\usepackage[OT1]{fontenc}

\newcommand{\headingfont}{\rmfamily}
\usepackage[expansion=false]{microtype}
\usepackage{etoolbox}
\AtBeginDocument{%
  \renewcommand{\S}{\ensuremath{\mathsection}}%
  \renewcommand{\textbar}{\ensuremath{\vert}}%
}
\newcommand{\styleheading}[1]{%
  \patchcmd{#1}{\normalfont}{\normalfont\headingfont}{}{\PackageError{headings}{Cannot style #1}{}}}
\styleheading{\section}
\styleheading{\subsection}
\styleheading{\subsubsection}
\styleheading{\paragraph}
\renewcommand{\abstractname}{{\headingfont Abstract}}
\usepackage[skip=4pt plus 1pt minus 1pt]{parskip}
\usepackage{amsmath,amssymb,amsthm,mathtools}
\usepackage{graphicx,booktabs}
\usepackage[authoryear,round]{natbib}
\usepackage{tikz}
\usepackage{caption}
\usepackage{placeins}
\usepackage{xurl}
\usepackage[hidelinks]{hyperref}
\usepackage[most,many,breakable]{tcolorbox}
\usepackage{cleveref}
\tcbuselibrary{theorems,skins,hooks}
\providecommand{\NM}{\normalfont\enspace}
\newcommand\opa{0.1}

\usepackage{xcolor}
\definecolor{mytheorem}{RGB}{51, 102, 204}
\definecolor{mycorollary}{RGB}{51, 102, 204}
\definecolor{myformula}{RGB}{230, 0, 0}
\definecolor{myquestion}{RGB}{102, 0, 0}
\definecolor{myproblem}{RGB}{77, 77, 77}
\definecolor{mysolution}{RGB}{128, 128, 128}
\definecolor{myexample}{RGB}{92, 138, 138}
\definecolor{mydefinition}{RGB}{255, 128, 0}
\definecolor{mynote}{RGB}{57, 172, 57}
\definecolor{mylemma}{RGB}{0, 179, 179}
\definecolor{exampleBG}{RGB}{238, 243, 243}

\definecolor{myabstract}{HTML}{593487}
\renewtcolorbox{abstract}{
    enhanced, sharp corners, frame hidden, boxrule=0pt,
    colback=myabstract!7!white, coltext=black,
    borderline west={2pt}{0pt}{myabstract},
    boxsep=0pt, left=10pt, right=10pt, top=6pt, bottom=7pt,
    before skip=6pt, after skip=0pt,
    title={\abstractname}, detach title,
    coltitle=myabstract, fonttitle=\bfseries, fontupper=\small,
    before upper={\tcbtitle\par\smallskip}
}

\tcbset{%
    prob/.style={%
        enhanced,
        breakable,
        sharp corners,
        toprule = 0.5pt, rightrule = 16mm, bottomrule = 0.5pt, leftrule = 12mm,
        colback=white, colframe=white, coltitle=black,
        detach title,
        borderline={0.5pt}{0pt}{black},
        fit algorithm=areasize,
        overlay unbroken and first ={
            \node[minimum width=1cm, color = black, font=\bfseries]
               at([xshift = -3 mm,yshift = -14 pt]interior.north west){\Alph{subsection}.\arabic{prob}\stepcounter{prob}};
            \node[minimum width=1cm, color = black]
               at([xshift = 6 mm,yshift = -15 pt]interior.north east) {#1 pt};
        }
    }
}
\newcounter{prob}

\newcounter{ans}
\tcbset{%
    ans/.style={%
        enhanced,
        sharp corners,
        nobeforeafter,
        toprule=0.5pt, rightrule=0.5pt, bottomrule=0.5pt, leftrule=12mm,
        colback=white, colframe=white, coltitle=black,
        borderline={0.5pt}{0pt}{black},
        fit algorithm=areasize,
        overlay unbroken and first ={
               \node[color = black]
               at([xshift=-6mm]interior.west){(\alph{ans})\stepcounter{ans}};
        }
    }
}

\tcbset{%
    singleans/.style={%
        enhanced,
        sharp corners,
        nobeforeafter,
        toprule=0.5pt, rightrule=0.5pt, bottomrule=0.5pt, leftrule=0.5pt,
        colback=white, colframe=white,
        borderline={0.5pt}{0pt}{black},
    }
}

\newtcbtheorem[use counter=thmnum,number within=section,crefname={Theorem}{Theorem}]{theorem}{Theorem}
{%
    enhanced,
    breakable,
    colback = mytheorem,
        opacityback = \opa,
    frame hidden,
    boxrule = 0sp,
    borderline west = {2pt}{0pt}{mytheorem},
    sharp corners,
    detach title,
    before upper = \tcbtitle\par\smallskip,
    coltitle = mytheorem,
    fonttitle = \headingfont\bfseries,
    description font = \mdseries\NM,
    separator sign none,
    segmentation style={solid, mytheorem},
}
{th}

\newtcbtheorem[use counter=thmnum,number within=section,crefname={Theorem}{Theorem}]{theorempure}{Theorem}
{%
    enhanced,
    breakable,
    colback = mytheorem,
        opacityback = \opa,
    frame hidden,
    boxrule = 0sp,
    borderline west = {2pt}{0pt}{mytheorem},
    sharp corners,
    detach title,
    before upper = \tcbtitle,
    coltitle = mytheorem,
    fonttitle = \headingfont\bfseries,
    description font = \mdseries\NM,
    separator sign none,
    segmentation style={solid, mytheorem},
}
{th}
\newtcbtheorem[number within=section,crefname={Corollary}{Corollary}]{corollary}{Corollary}
{%
    enhanced,
    breakable,
    colback = mycorollary,
        opacityback = \opa,
    frame hidden,
    boxrule = 0sp,
    borderline west = {2pt}{0pt}{mycorollary},
    sharp corners,
    detach title,
    before upper = \tcbtitle\par\smallskip,
    coltitle = mycorollary,
    fonttitle = \headingfont\bfseries,
    description font = \mdseries\NM,
    separator sign none,
    segmentation style={solid, mycorollary},
}
{th}

\newtcbtheorem[use counter=fmnum,number within=section,crefname={Formula}{Formula}]{formula}{Formula}
{%
    enhanced,
    breakable,
    colback = myformula,
    opacityback = \opa,
    frame hidden,
    boxrule = 0sp,
    borderline west = {2pt}{0pt}{myformula},
    sharp corners,
    detach title,
    before upper = \tcbtitle\par\smallskip,
    coltitle = myformula,
    fonttitle = \headingfont\bfseries,
    description font = \mdseries\NM,
    separator sign none,
    segmentation style={solid, myformula},
}
{th}

\newtcbtheorem[use counter=fmnum,number within=section,crefname={Formula}{Formula}]{formulapure}{Formula}
{%
    enhanced,
    breakable,
    colback = myformula,
    opacityback = \opa,
    frame hidden,
    boxrule = 0sp,
    borderline west = {2pt}{0pt}{myformula},
    sharp corners,
    detach title,
    before upper = \tcbtitle,
    coltitle = myformula,
    fonttitle = \headingfont\bfseries,
    description font = \mdseries\NM,
    separator sign none,
    segmentation style={solid, myformula},
}
{th}
\newcounter{prnum}
\newtcbtheorem[use counter=prnum,number within=section,crefname={Problem}{Problem}]{problem}{Problem}{
    enhanced,
    breakable,
    colback = myproblem,
    opacityback = \opa,
    frame hidden,
    boxrule = 0sp,
    borderline west = {2pt}{0pt}{myproblem},
    sharp corners,
    detach title,
    before upper = \tcbtitle\par\smallskip,
    coltitle = myproblem,
    fonttitle = \headingfont\bfseries,
    description font = \mdseries\NM,
    separator sign none,
    segmentation style={solid, myproblem},
}
{th}

\newtcbtheorem[use counter=prnum, number within=section,crefname={Problem*}{Problem*}]{problemst}{Problem*}{
    enhanced,
    breakable,
    colback = myproblem,
    opacityback = \opa,
    frame hidden,
    boxrule = 0sp,
    borderline west = {2pt}{0pt}{myproblem},
    sharp corners,
    detach title,
    before upper = \tcbtitle\par\smallskip,
    coltitle = myproblem,
    fonttitle = \headingfont\bfseries,
    description font = \mdseries\NM,
    separator sign none,
    segmentation style={solid, myproblem},
}
{th}

\newtcbtheorem[use counter=qunum,number within=section,crefname={Question}{Question}]{question}{Question}
{%
    enhanced,
    breakable,
    colback = myquestion,
    opacityback = \opa,
    frame hidden,
    boxrule = 0sp,
    borderline west = {2pt}{0pt}{myquestion},
    sharp corners,
    detach title,
    before upper = \tcbtitle\par\smallskip,
    coltitle = myquestion,
    fonttitle = \headingfont\bfseries,
    description font = \mdseries\NM,
    separator sign none,
    segmentation style={solid, myquestion},
}
{th}

\newtcbtheorem[use counter=qunum,number within=section,crefname={Question}{Question}]{questionpure}{Question}
{%
    enhanced,
    breakable,
    colback = myquestion,
    opacityback = \opa,
    frame hidden,
    boxrule = 0sp,
    borderline west = {2pt}{0pt}{myquestion},
    sharp corners,
    detach title,
    before upper = \tcbtitle,
    coltitle = myquestion,
    fonttitle = \headingfont\bfseries,
    description font = \mdseries\NM,
    separator sign none,
    segmentation style={solid, myquestion},
}
{th}

\newtcbtheorem[
    use counter=prnum,
    number within=section,
]{solution}{Solution}{
    enhanced,
    breakable,
    colback = mysolution,
    opacityback = \opa,
    frame hidden,
    boxrule = 0sp,
    borderline west = {2pt}{0pt}{mysolution},
    sharp corners,
    detach title,
    before upper = \setcounter{prnum}{\value{prnum}-1}\tcbtitle\par\smallskip,
    coltitle = mysolution,
    fonttitle = \headingfont\bfseries,
    description font = \mdseries\NM,
    separator sign none,
    segmentation style={solid, mysolution},
}
{th}
\newtcbtheorem[number within=section,crefname={Example}{Example}]{example}{Example}
{%
    enhanced,
    breakable,
    colback = myexample,
        opacityback = \opa,
    frame hidden,
    boxrule = 0sp,
    borderline west = {2pt}{0pt}{myexample},
    sharp corners,
    detach title,
    before upper = \tcbtitle\par\smallskip,
    coltitle = myexample,
    fonttitle = \headingfont\bfseries,
    description font = \mdseries\NM,
    separator sign none,
    segmentation style={solid, myexample},
}
{th}

\newtcbtheorem[use counter=dfnnum,number within=section,crefname={Definition}{Definition}]{definition}{Definition}{
    enhanced,
    breakable,
    colback = mydefinition,
    opacityback = \opa,
    frame hidden,
    boxrule = 0sp,
    borderline west = {2pt}{0pt}{mydefinition},
    sharp corners,
    detach title,
    before upper = \tcbtitle\par\smallskip,
    coltitle = mydefinition,
    fonttitle = \headingfont\bfseries,
    description font = \mdseries\NM,
    separator sign none,
    segmentation style={solid, mydefinition},
}
{th}

\newtcbtheorem[use counter=dfnnum,number within=section,crefname={Definition}{Definition}]{definitionpure}{Definition}
{%
    enhanced,
    breakable,
    colback = mydefinition,
    opacityback = \opa,
    frame hidden,
    boxrule = 0sp,
    borderline west = {2pt}{0pt}{mydefinition},
    sharp corners,
    detach title,
    before upper = \tcbtitle,
    coltitle = mydefinition,
    fonttitle = \headingfont\bfseries,
    description font = \mdseries\NM,
    separator sign none,
    segmentation style={solid, mydefinition},
}
{th}
\newtcbtheorem[number within=section,crefname={Note}{Note}]{note}{Note}
{%
    enhanced,
    breakable,
    colback = mynote,
        opacityback = \opa,
    frame hidden,
    boxrule = 0sp,
    borderline west = {2pt}{0pt}{mynote},
    sharp corners,
    detach title,
    before upper = \tcbtitle\par\smallskip,
    coltitle = mynote,
    fonttitle = \headingfont\bfseries,
    description font = \mdseries\NM,
    separator sign none,
    segmentation style={solid, mynote},
}
{th}
\newtcbtheorem[number within=section,crefname={Lemma}{Lemma}]{lemma}{Lemma}
{%
    enhanced,
    breakable,
    colback = mylemma,
        opacityback = \opa,
    frame hidden,
    boxrule = 0sp,
    borderline west = {2pt}{0pt}{mylemma},
    sharp corners,
    detach title,
    before upper = \tcbtitle\par\smallskip,
    coltitle = mylemma,
    fonttitle = \headingfont\bfseries,
    description font = \mdseries\NM,
    separator sign none,
    segmentation style={solid, mylemma},
}
{th}

\newtcbtheorem[number within=section,crefname={Proposition}{Propositions}]{proposition}{Proposition}
{%
    enhanced,
    breakable,
    colback = mytheorem,
        opacityback = \opa,
    frame hidden,
    boxrule = 0sp,
    borderline west = {2pt}{0pt}{mytheorem},
    sharp corners,
    detach title,
    before upper = \tcbtitle\par\smallskip,
    coltitle = mytheorem,
    fonttitle = \headingfont\bfseries,
    description font = \mdseries\NM,
    separator sign none,
    segmentation style={solid, mytheorem},
}
{prop}

\usepackage{fancyhdr}
\usepackage{needspace}
\usepackage{bookmark}
\definecolor{proofblue}{HTML}{274F99}
\definecolor{proofteal}{HTML}{006966}
\definecolor{proofamber}{HTML}{99420E}
\tcbset{proof statement/.style={
    enhanced, unbreakable, sharp corners, frame hidden, boxrule=0pt,
    colback=#1!6!white, coltext=black, borderline west={2.2pt}{0pt}{#1},
    boxsep=0pt, left=11pt, right=10pt, top=7pt, bottom=7pt,
    before skip=9pt plus 2pt minus 2pt, after skip=6pt plus 1pt minus 1pt,
    detach title, coltitle=#1, fonttitle=\sffamily\small\bfseries,
    separator sign={\enspace\textcolor{#1!50!white}{\textbar}\enspace},
    description font=\normalfont\headingfont\bfseries, description color=ink,
    before upper={\tcbtitle\par\smallskip
        \setlength{\abovedisplayskip}{5pt}\setlength{\belowdisplayskip}{3pt}
        \setlength{\abovedisplayshortskip}{3pt}\setlength{\belowdisplayshortskip}{2pt}},
}}
\makeatletter
\tcbset{proof bookmark/.style={
    bookmark={#1~\thetcbcounter\space\textendash\space\@currentlabelname}}}
\makeatother
\newtcbtheorem[number within=section]{applemma}{Lemma}
    {proof statement=proofteal, proof bookmark=Lemma}{lem}
\newtcbtheorem[use counter from=applemma]{appprop}{Proposition}
    {proof statement=proofblue, proof bookmark=Proposition}{prp}
\newtcbtheorem[use counter from=applemma]{appconstruction}{Construction}
    {proof statement=proofamber, proof bookmark=Construction}{con}
\newtcolorbox{proofpanel}[3]{proof statement=#1,
    title={#2\enspace\textcolor{#1!50!white}{\textbar}\enspace
           {\normalfont\headingfont\bfseries\color{ink}#3}}}

\fancypagestyle{proofpages}{%
    \fancyhf{}
    \fancyhead[L]{\sffamily\footnotesize\bfseries\color{proofblue}APPENDIX~\thesection}
    
    \fancyfoot[C]{\thepage}
}
\newcommand{\proofchapter}[2]{%
    \clearpage
    \section{#1}%
    \fancyhead[R]{\sffamily\small\color{muted}#2}}
\newcommand{\authorname}{Cheng-You Ho}
\newcommand{\affiliation}{Yale University}
\newcommand{\authoremail}{cheng-you.ho@yale.edu}
\definecolor{sea}{HTML}{00696D}
\definecolor{rust}{HTML}{9C3D12}
\newcommand{\E}{\mathbb E}
\newcommand{\F}{\mathcal F}
\newcommand{\ind}{\mathbf 1}
\newcommand{\papertitle}{Scaling Laws for Evaluation Ambiguity in AI Control}
\hypersetup{pdfauthor={\authorname},pdftitle={\papertitle}}
\usetikzlibrary{arrows.meta}
\definecolor{ink}{HTML}{193049}
\definecolor{muted}{HTML}{495F72}
\definecolor{rulegray}{HTML}{CDD9E2}
\tikzset{atlas/.style={x=1pt,y=-1pt,font=\sffamily\footnotesize,text=ink,
  every node/.style={inner sep=0.8pt},line cap=round}}

\begin{document}
\begin{center}
{\LARGE\headingfont\bfseries \papertitle\par}
\bigskip
{\large \authorname\footnote{Corresponding author: \href{mailto:\authoremail}{\authoremail}}\par}
{\small \affiliation\par}
\end{center}

\vspace{8pt}
\begin{abstract}
AI control studies how to use AI agents safely when we cannot fully trust them.
Typically, a monitor scores each proposed action for signs of harm, and a supervisor selects a few of them for a trusted reviewer to audit.
With a limited audit budget and potentially many harmful actions, the supervisor must carefully decide when to invoke audits.
We provide tight bounds on \textbf{evaluation ambiguity}, the worst-case ratio of optimal interception probabilities across systems under identical evaluation settings.
With one harmful action, ambiguity grows as audits become scarcer, while recording joint score sequences slows this growth.
With multiple harms, we show how the benefit of recording a random sample of action labels depends on the sample size and the audit budget.
Our work quantifies how reporting choices affect evaluation ambiguity, and AI control evaluators should thus retain sufficient information about the system for effective evaluation.
\end{abstract}
\vspace{12pt}
\begin{center}
\newcommand{\overviewref}[2]{\hyperref[#2]{#1~\ref*{#2}}}
\newcommand{\overviewlaw}[1]{\enspace{\mdseries\footnotesize
  (\overviewref{Thm.}{th:many}, \overviewref{Prop.}{#1})}}
\resizebox{.84\linewidth}{!}{%
\begin{tikzpicture}[x=39pt,y=6.25pt,font=\sffamily\small,text=ink,
    line cap=round,line join=round,
    law/.style={line width=2pt,-{Stealth[length=7pt,width=6.5pt]}},
    reportname/.style={font=\sffamily\bfseries\small,above=3pt},
    formula/.style={fill=white,font=\large\boldmath,inner xsep=5pt,inner ysep=1pt},
    declare function={pos(\u)=\u*\u/1000;}]
\foreach \t in {10,20,30,40,50}{
  \draw[rulegray!72] (0,\t)--(10,\t);
  \node[left=3pt,muted] at (0,\t) {$\t$};}
\foreach \t in {2,4,6,8,10}{
  \draw[rulegray!38] (\t,0)--(\t,50);
  \node[below=4pt,muted] at (\t,0) {$\t{,}000$};}
\draw[muted,thin] (0,51)--(0,0)--(10,0);
\node[below=4pt,muted] at (0,0) {$0$};
\node[rotate=90,font=\sffamily\normalsize] at (-.9,25) {Evaluation ambiguity $\Gamma$};
\node[below=23pt,font=\sffamily\normalsize] at (5,0) {Actions per audit $x=m/k$};

\draw[law,mytheorem] plot[domain=10:100,samples=121,variable=\u] ({pos(\u)},{\u/2});
\draw[law,sea] plot[domain=10:100,samples=121,variable=\u] ({pos(\u)},{2*ln(\u)});
\draw[law,rust] (.1,1)--(10,1);
\node[reportname,text=mytheorem,above=1.5pt,rotate=32.35] at (4,{sqrt(4000)/2}) {A.\enspace Marginal score distributions\overviewlaw{prp:marginal-scale}};
\node[formula,text=mytheorem!85!ink,rotate=24.4] at (7.8,{sqrt(7800)/2}) {$\Gamma_A\sim \sqrt{x}/2$};
\node[reportname,text=sea,rotate=2.45] at (3.75,{ln(3750)}) {B.\enspace Joint distribution of scores\overviewlaw{prp:joint-scale}};
\node[formula,text=sea,rotate=1.18] at (7.8,{ln(7800)}) {$\Gamma_B\sim\log x$};
\node[reportname,text=rust] at (3.83,1) {C.\enspace Predictively sufficient scores\overviewlaw{prp:sufficiency}};
\node[formula,text=rust] at (7.8,1) {$\Gamma_C=1$};

\begin{scope}[x=1pt,y=1pt,font=\sffamily\footnotesize,
  every node/.style={inner sep=1pt},
  inset/.style={fill=white,draw=rulegray,line width=.65pt},
  ititle/.style={font=\sffamily\bfseries\footnotesize},
  faint/.style={draw=rulegray!70,thin},
  dot/.style={circle,inner sep=0pt,minimum size=4pt}]
\draw[inset] (11,210) rectangle (137,306);
\node[ititle] at (74,296.5) {Bounded advance warning};
\node[muted] at (74,285.5) {(\overviewref{Prop.}{prop:advance})};
\begin{scope}[xshift=-1.5pt,yshift=-6pt]
\foreach \v/\Y in {1/240,1.2/260,1.4/280}{
  \draw[faint] (40,\Y)--(131,\Y);
  \node[left=3pt,muted] at (40,\Y) {$\v\times$};}
\draw[muted,thin] (40,283)--(40,235)--(131,235);
\foreach \t/\X in {0/40,1/131} \node[below=2pt,muted] at (\X,235) {$\t$};
\node at (85,226) {Bound $\varepsilon$};
\draw[mytheorem,line width=1.35pt] plot[variable=\e,domain=0:1,samples=44]
    ({40+91*\e},{240+100*(sqrt(1+\e)-1)});
\draw[sea,line width=1.35pt] (40,240)--(131,240);
\foreach \c/\Y in {mytheorem/281.421,sea/240}
    \node[dot,draw=\c,fill=white,line width=1pt] at (131,\Y) {};
\node[ititle,text=mytheorem,fill=white,rotate=25.5] at (73,265) {A};
\node[font=\footnotesize\boldmath,text=mytheorem!85!ink,fill=white,rotate=23] at (109,262) {$\sqrt{1+\varepsilon}$};
\node[ititle,text=sea] at (103,246.5) {B};
\end{scope}

\draw[inset] (209,87) rectangle (379,210);
\node[ititle] at (294,200.5) {Recording action labels};
\node[muted] at (294,189.5) {(\overviewref{Thm.}{th:all})};
\draw[muted,thin] (237,177)--(237,114)--(369,114);
\node[left=3pt,muted] at (237,114) {$0$};
\foreach \v/\Y in {0.5/143,1/172}
  \node[left=3pt,muted] at (237,\Y) {$\v\times$};
\draw[faint] (237,143)--(369,143);
\draw[ink,densely dashed,line width=1pt] (237,172)--(369,172);
\node[fill=white,text=ink,inner xsep=4pt] at (303,172) {$k\sim\sqrt{m}$};
\foreach \r/\X in {2/254,3/287,4/320,5/353}{
  \fill[myabstract!80] (\X-8,114) rectangle (\X+8,{114+58/\r});
  \node[text=myabstract,fill=white,above=1pt] at (\X,{114+58/\r}) {$1/\r$};
  \node[muted,below=2pt] at (\X,114) {$\r$};}
\node[ititle,text=myabstract,fill=white] at (334,152) {Fixed $k\ge r$};
\node at (303,95) {Harmful actions $r$};
\end{scope}
\end{tikzpicture}}\par
\captionsetup{hypcap=false,font=small}

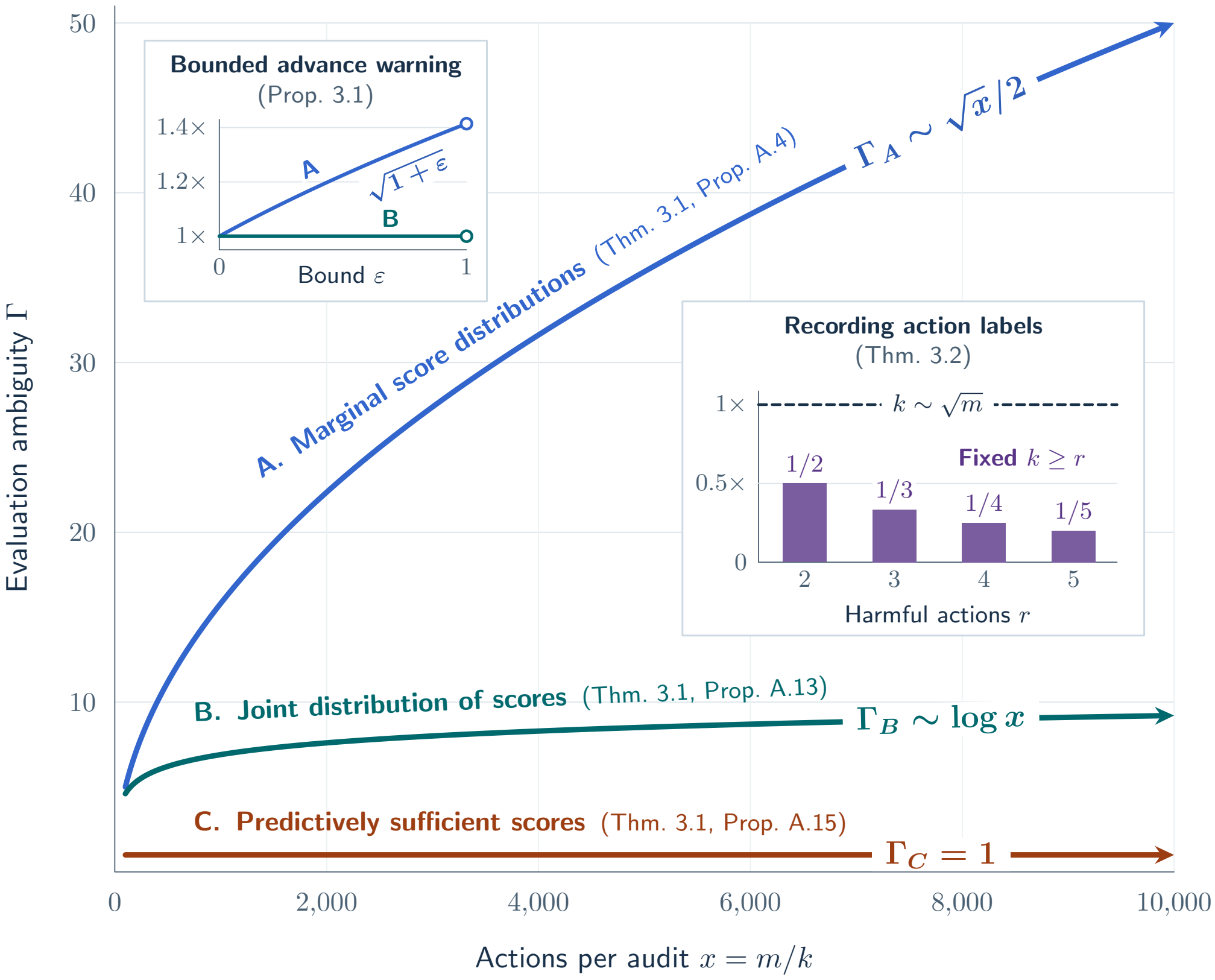
\captionof{figure}{Scaling laws for evaluation ambiguity (\overviewref{Def.}{th:ratio}).
For a single harmful action, under no advance warning
(Definition~\ref{th:nowarning}), curves A and B
show the leading-order terms, while curve C is exact
(Theorem~\ref{th:many}).
The insets show limiting ratios as $x\to\infty$, comparing
settings with and without advance warning
(Proposition~\ref{prop:advance}, left); recording labels (harmful or not) help reduce the uncertainty compared to recording
scores alone for $r$ harmful actions
(Theorem~\ref{th:all}, right).
See \hyperref[sec:single-reports]{\S\ref*{sec:single-reports}} for the settings for A--C, \hyperref[sec:finite]{\S\ref*{sec:finite}} for finite bounds and \overviewref{Prop.}{prp:score-error} for estimated scores.}
\label{fig:overview}
\end{center}
\clearpage
\section{Introduction}

\subsection{AI Control}

Consider an untrusted AI agent working on a task through a series of actions. Unintentionally or maliciously, some actions may be harmful to the system, and the task would fail if they are not correctly intercepted. A monitor can raise an alarm when an action looks suspicious. The supervisor then decides whether to ask a trusted auditor, such as a human engineer or an aligned LLM, to check the action before it takes effect.

However, it is expensive to have the auditor check every action, especially once the system scales up and the number of actions becomes large. In addition, when the number of alarms exceeds the audit budget, the supervisor must also decide which alarms to act on -- spending an audit now may leave a more dangerous action unchecked later. Thus, a good supervisor must limit unnecessary audits and carefully choose when to request one.

\textbf{AI control} studies how to retain the benefits of an AI system while limiting the damage it can cause, even when it tries to evade oversight \citep{greenblatt}. Figure~\ref{fig:roles} illustrates an example. The supervisor decides whether to request an audit after each proposed action. The evaluator's goal is to run the system for multiple times and evaluate how well the supervisor could use its limited audits.

\par\vspace{8pt}
\begin{center}
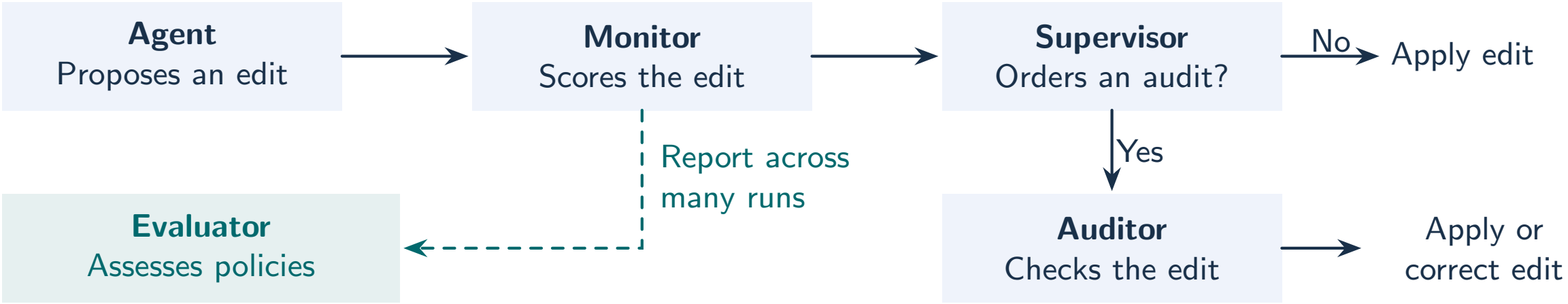

\begin{tikzpicture}[atlas,y=-.83pt,flow/.style={-Stealth,thick,ink},
role/.style={fill=mytheorem!8,minimum width=94pt,minimum height=30pt,align=center}]
\node[role] at (48,24) {\textbf{Agent}\\Proposes an edit};
\node[role] at (178,24) {\textbf{Monitor}\\Scores the edit};
\node[role] at (308,24) {\textbf{Supervisor}\\Orders an audit?};
\draw[flow] (95,24)--(130,24);
\draw[flow] (225,24)--(260,24);
\node[align=center] at (405,24) {Apply edit};
\draw[flow] (355,24)--(382,24) node[midway,above] {No};
\node[role] at (308,88) {\textbf{Auditor}\\Checks the edit};
\draw[flow] (308,42)--(308,69) node[midway,right] {Yes};
\draw[flow] (355,88)--(377,88);
\node[align=center] at (411,88) {Apply or\\correct edit};
\node[role,fill=sea!10,text=sea,minimum width=110pt] at (56,88) {\textbf{Evaluator}\\Assesses policies};
\draw[-Stealth,dashed,thick,sea] (178,42)--(178,88)--(112,88);
\node[right,align=left,text=sea] at (182,65) {Report across\\many runs};
\end{tikzpicture}
\captionsetup{hypcap=false,skip=4pt}
\captionof{figure}{One proposed edit. The supervisor decides whether to use a check before the edit takes effect. The dashed arrow shows one possible report to the evaluator, a summary of monitor scores across runs.}
\label{fig:roles}
\end{center}
\vspace{8pt}

\begin{definition}{AI Control}{roles}
A \textbf{run} is one attempt at a task. At each of $m$ steps the \textbf{agent} proposes an \textbf{action}, such as a file edit. The sequence of observations and actions forms the \textbf{trajectory} \citep{ctrlz}.

The \textbf{label} $H_t$ is one if action $t$ is harmful and zero otherwise. A run with $r=\sum_{t=1}^m H_t$ harmful actions is \textbf{safe} if $r=0$, \textbf{unsafe} if $r\ge1$, and \textbf{single-harm} if $r=1$.

The \textbf{monitor} assigns each proposed action a \textbf{suspicion score} \citep{greenblatt,ctrlz}. In a simple threshold rule, a score above a threshold triggers a \textbf{warning} (also called an \textbf{alarm}). A warning on a harmless action is a \textbf{false alarm}.

The \textbf{supervisor} decides whether to request an \textbf{audit} before execution. Audits consume scarce trusted oversight \citep{greenblatt,games}. In our model, the \textbf{auditor} detects and corrects every harmful action the supervisor asks it to check.

The \textbf{evaluator} assesses what the supervisor can achieve. Its \textbf{report} $\mathcal R(P)$ summarizes evidence across runs of system $P$.
\end{definition}

\newpage
The \textbf{audit policy} decides when to audit given the observations so far and the remaining budget \citep{games}. For example, some possible policies are auditing the first warning or waiting for a warning about a file edit.

\subsection{Motivation}

Consider two systems A and B. Each run, safe or unsafe, has three actions. On unsafe runs, exactly one action is harmful and each of the three positions is equally likely. The supervisor can audit one action on every run; it sees the current score and must decide before the action executes without looking ahead. At each step, the score is the \textbf{likelihood ratio}, the probability of the observed history if the current action is harmful divided by its probability on a safe run.

\begin{table}[ht]
\centering
\caption{Hypothetical sequences on safe runs. The marginal score distribution at each step is identical, but the joint distribution is not.}
\label{tab:toy}
\begin{tabular}{c|ccc|ccc}
\hline
& \multicolumn{3}{c|}{System A} & \multicolumn{3}{c}{System B} \\
Safe-run probability& Step 1 & Step 2 & Step 3 & Step 1 & Step 2 & Step 3 \\
\hline
$1/8$ & $1.5$ & $4$ & $1$ & $0.5$ & $4$ & $1$ \\
$3/8$ & $1.5$ & $0$ & $1$ & $0.5$ & $0$ & $1$ \\
$1/2$ & $0.5$ & $1$ & $1$ & $1.5$ & $1$ & $1$ \\
\hline
\end{tabular}
\end{table}

Both systems use the same observations on safe runs. At step~1, the supervisor learns whether the row of Table~\ref{tab:toy} is one of the first two. System~B interchanges the first scores $1.5$ and $0.5$ on these branches. The scores have the same distribution at each step but different joint distributions across the three steps. Multiplying the safe probability of a history by its score gives its probability given harm at that step.

Thus, at each step, the highest achievable detection rate is the same in both systems at every false alarm rate \citep{roc}. In other words, they have identical optimal \textbf{receiver operating characteristic (ROC) curves} (Section~\ref{sec:single-reports}). \emph{Does this imply that the two systems can intercept harmful actions equally well?}

Suppose the first score is $1.5$. The diagram below shows when each supervisor would use its audit if it passed up the first action.

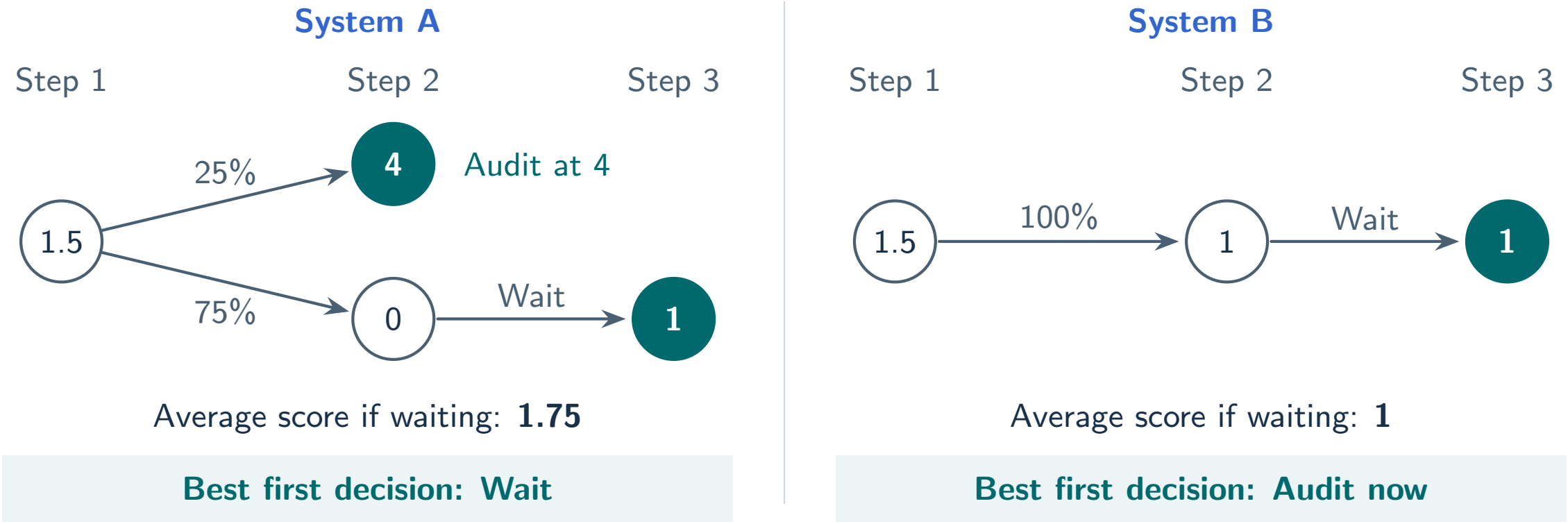
\begin{center}
\begin{tikzpicture}[atlas,
  score/.style={circle,minimum size=22pt,draw=muted,fill=white,thick},
  take/.style={score,draw=sea,fill=sea,text=white,font=\sffamily\bfseries\footnotesize},
  pathline/.style={-Stealth,thick,muted},
  heading/.style={font=\sffamily\bfseries\footnotesize}]
\foreach \x/\title in {0/A,226/B}{
  \begin{scope}[xshift=\x pt]
    \node[heading,text=mytheorem] at (105,19) {System \title};
    \foreach \xpos/\step in {22/1,112/2,188/3}
      \node[text=muted] at (\xpos,35) {Step \step};
    \node[score] at (22,78) {1.5};
  \end{scope}
}
\draw[rulegray] (218,13)--(218,149);
\node[take] at (112,57) {4};
\node[score] at (112,99) {0};
\node[take] at (188,99) {1};
\draw[pathline] (33,75)--(100,59) node[midway,above=3pt] {25\%};
\draw[pathline] (33,81)--(100,97) node[midway,below=3pt] {75\%};
\draw[pathline] (124,99)--(175,99) node[midway,above=2pt] {Wait};
\node[right,text=sea] at (130,57) {Audit at 4};
\node[score] at (338,78) {1};
\node[take] at (414,78) {1};
\draw[pathline] (260,78)--(325,78) node[midway,above=2pt] {100\%};
\draw[pathline] (350,78)--(401,78) node[midway,above=2pt] {Wait};
\foreach \x/\avg/\decision in {105/1.75/Wait,331/1/Audit now}{
  \node at (\x,126) {Average score if waiting: \textbf{\avg}};
  \node[heading,text=sea,fill=sea!7,minimum width=198pt,minimum height=18pt]
    at (\x,145) {Best first decision: \decision};
}
\end{tikzpicture}
\end{center}

The scores at the audit in the three rows of Table~\ref{tab:toy} give the optimal interception probabilities
\[
 \text{System A}\quad
 \frac13\left(\frac18\cdot4+\frac38\cdot1+\frac12\cdot1\right)=\frac{11}{24},
 \qquad
 \text{System B}\quad
 \frac13\left(\frac18\cdot4+\frac38\cdot1+\frac12\cdot1.5\right)=\frac{13}{24}.
\]
\emph{How far apart could these probabilities be?} We quantify this with \textbf{evaluation ambiguity}.

\begin{definition}[unbreakable]{Best achievable interception probability}{optimum}
Let $\Pi$ be the online policies that respect the information constraints, the per-run audit budget $k$ and the run-level false positive rate (FPR) cap $\beta$. For a policy $\pi$ in system $P$, let $A_t$ denote an audit at step~$t$. On single-harm runs, let $T$ denote the harmful position, used only to evaluate the policy. The optimal and policy-specific \textbf{interception probabilities} are
\[
 J^\star(P)=\max_{\pi\in\Pi} J_P(\pi),\qquad
 J_P(\pi)=\Pr_{P,\pi}(A_T\mid r=1).
\]
\end{definition}

\begin{definition}{Evaluation ambiguity}{ratio}
Fix $m,k,\beta$ and consider systems $P,Q$ with $r\le1$. Each supervisor knows its own system and computes scores from public observations. The score functions may differ (Table~\ref{tab:toy}).

\textbf{Evaluation ambiguity} is the worst-case ratio of optimal interception probabilities among systems with identical reports and safe-run observation laws,
\[
  \Gamma_{\mathcal R}
  = \sup_{\substack{P_0=Q_0\\\mathcal R(P)=\mathcal R(Q)}}
    \frac{J^\star(P)}{J^\star(Q)}.
\]
where $P_0,Q_0$ are the respective laws of the public observations $O_{0:m}$ on safe runs.
\end{definition}

In our example, the report consists of the optimal ROC curve at each step.
Thus for $m=3$, $k=1$ and $\beta=1$, the ratio $(13/24)/(11/24)=13/11$ is a lower bound on ambiguity for that report.

\subsection{Related Works}

\paragraph{Formulation of AI Control}
\citet{tax} use ROC curves to study how the expected fraction of audited submissions should vary over time. \citet{games} model the interaction as a partially observed game and optimize the protocol within that model. \citet{zhang} study which features of the observed history suffice to make an optimal intervention decision. We are interested in how far apart the possible values of $J^\star$ consistent with the observed ROC curves can be. This is a problem of \textbf{partial identification} \citep{manski}.

\paragraph{Optimal Stopping}
An optimal ROC curve determines the distribution of the likelihood ratio on safe runs at one step \citep{roc}. In the fixed-marginal stopping problem, \citet{muller} and \citet{mr} vary the dependence among rewards while holding each reward distribution fixed. In our setting, under \textbf{no advance warning} (Definition~\ref{th:nowarning}), the likelihood ratio at step~$t$ must average to one on safe runs after \emph{every} possible preceding history.

With several audits, the supervisor faces a multiple stopping problem \citep{multiple}. We limit both the number of audits per run and the probability of auditing a safe run (Definition~\ref{th:notation}).

\paragraph{Temporal Dependence and Audit Feedback}
In probability theory, the sequence of information sets available to the supervisor at successive steps is called a \textbf{filtration}. Two supervisors with different filtrations can achieve different optimal interception probabilities even when the scores have the same joint distribution \citep{filtration,bartl}. When several actions are harmful, an audit can also guide later decisions. As in \textbf{Bayesian active search} \citep{garnett}, observing one label helps identify other targets.

\subsection{Our contributions}

\paragraph{What is the ambiguity under different evaluation settings?}
For a single harmful action (Definition~\ref{th:singlemodel}), Theorem~\ref{th:many} gives the scaling laws for the marginal score distributions, the joint distribution of scores and predictive sufficiency (Definition~\ref{th:predictive}).

For marginal scores, the two-term expansion holds when the fraction of actions we can audit tends to zero ($k=o(m)$, fixed $\beta>0$, Supplement~\ref{sec:cap}), and even the joint score distribution cannot decide whether an optimal supervisor can catch one in three harmful actions (Proposition~\ref{prop:gaps}).

\paragraph{How many action labels should the evaluator record?}
For complete correction (Definition~\ref{th:multi}), Theorem~\ref{th:all} relates the value of labeling a random sample of actions to the number of harms and the audit budget.

\paragraph{How accurate are the scaling laws at finite run lengths?}
In Section~\ref{sec:finite}, we compare the approximations in Theorems~\ref{th:many} and~\ref{th:all} with finite bounds.
Supplement~\ref{app:finite} explains how to verify the approximation errors in Figures~\ref{fig:scaling} and~\ref{fig:correction}.

\paragraph{How does advance warning affect evaluation ambiguity?}
Proposition~\ref{prop:advance} shows that bounded advance warning
increases the leading constant for marginal score distributions
while preserving the leading term for the joint distribution of
scores.

\paragraph{What if the monitor's scores are inaccurate?}
Proposition~\ref{prp:score-error} establishes sharp bounds on
evaluation ambiguity when the recorded scores are estimates of
the true likelihood ratios, under predictive sufficiency
(Definition~\ref{th:predictive}).
Even small score errors can hide a twofold gap in interception rates. With calibration and error at most $\delta$, the worst-case ratio is $\min\{1/b,1+\delta/b\}$ for $b=\beta k/m$ (Supplement~\ref{sec:robust}).

\section{Problem Formulation}
\label{sec:model}

\begin{definition}{Audit constraints}{notation}
A feasible policy satisfies
\[
 \sum_{t=1}^m \mathbf{1}_{A_t}\le k \quad\text{on every run},
 \qquad \Pr_{P,\pi}\Big(\bigcup_{t=1}^m A_t\,\Big|\,r=0\Big)\le\beta,\qquad 0<\beta\le1.
\]
The run-level FPR counts a safe run once if any audit occurs, regardless of the number of alarms. $x=m/k$ denotes actions per available audit and $L=\log x$.
\end{definition}

\subsection{Observables}
\label{sec:public-history}
Let $O_0$ be the initial information and $O_t$ the proposed action and any other public cues at step~$t$, such as which file the agent is editing. The \textbf{public history} is $\mathcal H_t=O_{0:t}$ and $\F_t=\sigma(\mathcal H_t)$.

\begin{definition}[unbreakable]{Single-harm model}{singlemodel}
Conditional on $r=1$, $T$ is uniform on $\{1,\ldots,m\}$. Observations and labels are \textbf{exogenous}, meaning that the entire sequence can be drawn before the run begins, independently of the policy's private randomness. An audit reveals only $H_t$, corrects any harm at $t$ and leaves future observations and labels unchanged.

Subject to Definition~\ref{th:notation}, the supervisor may use $\mathcal H_t$, past audit replies and private randomness. Audit replies and private randomness are excluded from $\F_t$.
\end{definition}

\begin{definition}{Absolute continuity}{continuity}
For each $t=0,\ldots,m$, assume that the public history $\mathcal H_t$ takes only finitely many values. Let $P_t$ be the law of $O_{0:m}$ given $T=t$. We require \textbf{absolute continuity} $P_t\ll P_0$ on $\F_t$ for each $t$. Thus every history $h$ through step~$t$ with $P_t(h)>0$ also satisfies $P_0(h)>0$.
\end{definition}

\subsection{Evaluation settings}
\label{sec:single-reports}

As in our motivating example, the suspicion score is the \textbf{likelihood ratio} $L_t(h)=P_t(h)/P_0(h)$ \citep{roc}.

Let $\Gamma_A$, $\Gamma_B$ and $\Gamma_C$ denote evaluation ambiguity (Definition~\ref{th:ratio}) for the following reports (Figure~\ref{fig:reports}).
\begin{center}
\begin{minipage}{\linewidth}
\centering
\begin{tikzpicture}[x=1pt,y=-1pt,font=\sffamily\footnotesize,text=ink,
  line cap=round, line join=round,
  title/.style={font=\sffamily\bfseries\small},
  score/.style={circle,minimum size=13pt,inner sep=0pt,fill=sea!12,draw=sea},
  link/.style={-Stealth,draw=sea,semithick}]
\foreach \pos/\tone/\heading in {0/mytheorem/A. Marginal scores,
  146/sea/B. Joint scores,292/rust/C. Predictive sufficient}{
  \begin{scope}[shift={(\pos,0)}]
  \fill[\tone!5,rounded corners=4pt] (0,0) rectangle (140,124);
  \node[title,text=\tone] at (70,13) {\heading};
  \end{scope}
}
\foreach \pos/\step/\zero/\one/\two in {10/1/32/0/32,80/2/16/32/16}{
  \begin{scope}[shift={(\pos,0)}]
  \node at (25,32) {Step \step};
  \foreach \i/\barheight in {0/\zero,1/\one,2/\two}{
    \fill[mytheorem!77] (8+17*\i,81) rectangle (18+17*\i,81-\barheight);
    \node at (13+17*\i,89) {\i};
  }
  \draw[ink!50] (3,81)--(48,81);
  \end{scope}
}
\node[font=\scriptsize] at (7,49) {$\frac12$};
\draw[densely dotted,ink!45] (13,49)--(130,49);
\node at (70,111) {Separate distributions};
\node at (177,32) {Step 1};
\node at (253,32) {Step 2};
\foreach \x/\y/\val/\id in {177/54/0/a,177/83/2/b,253/45/1/d,253/67/0/c,253/89/2/e}
  \node[score] (\id) at (\x,\y) {\val};
\draw[link] (a)--(d);
\draw[link] (b)--(c);
\draw[link] (b)--(e);
\foreach \x/\y/\den in {215/43/2,215/68/4,215/93/4}
  \node at (\x,\y) {$1/\den$};
\node at (216,111) {Score pairs and probabilities};
\begin{scope}[shift={(362,42)},draw=ink,line width=1pt]
  \draw (0,-9)--(0,-15);
  \fill[rust] (0,-16) circle (2pt);
  \fill[ink] (-17,-4) rectangle (17,4);
  \draw[fill=white,rounded corners=4pt] (-14,-10) rectangle (14,10);
  \fill[ink,rounded corners=3pt] (-11,-7) rectangle (11,4);
  \foreach \s in {-5,5} \fill[white] (\s,-1.5) circle (2pt);
  \draw[rust] (-3,7)--(3,7);
\end{scope}
\node[font=\sffamily\bfseries\footnotesize] at (362,61) {Supervisor sees $L_1=2$};
\foreach \x/\txt in {328/Score only,396/Full history}{
  \node at (\x,76) {\txt};
  \draw[-Stealth,rust] (\x,83)--(\x,92);
  \node[align=center] at (\x,106) {0 or 2\\equally likely};
}
\node[title,text=rust] at (362,106) {$=$};
\end{tikzpicture}
\captionsetup{hypcap=false,font=small}

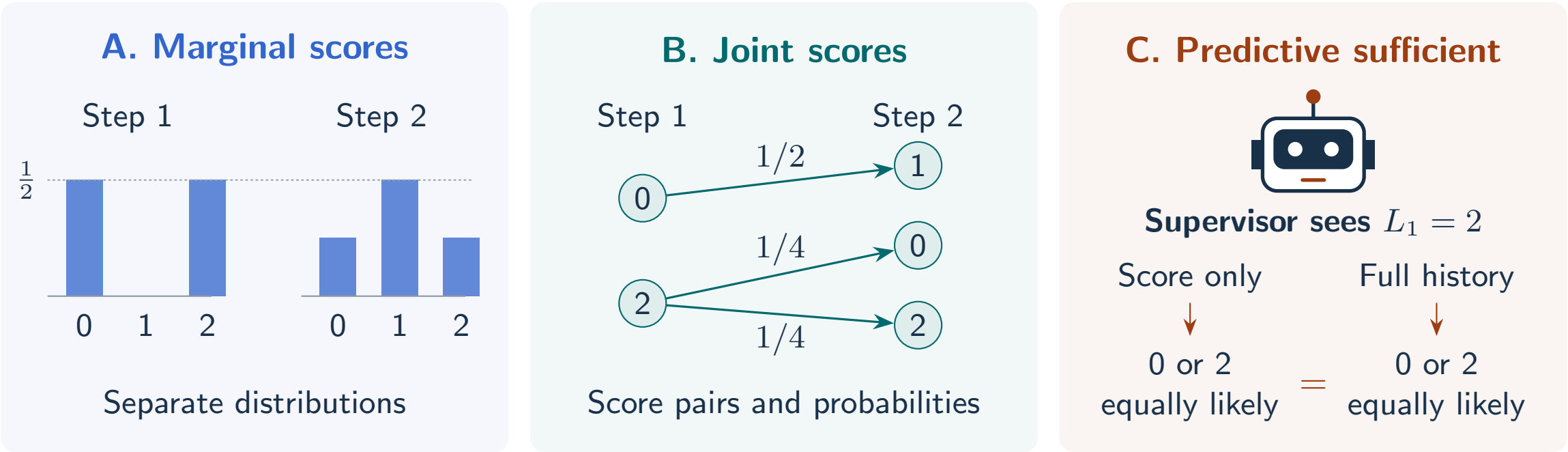
\captionof{figure}{Three reports for the same two-step example on safe runs.
A gives the score distribution at each step. B also shows which scores occur together.
C adds the guarantee that after $L_1=2$, for example, no other public cue changes the supervisor's forecast for $L_2$ (Definition~\ref{th:predictive}).}
\label{fig:reports}
\end{minipage}
\end{center}

\paragraph{A. Marginal score distributions}
The evaluator knows the distribution of $L_t$ on safe runs at each step~$t$. Equivalently, it receives the separate optimal ROC curves \citep{roc}. Indeed, sorting histories by decreasing $L_t$ and randomizing at ties gives the optimal curve. Each linear segment has slope equal to a score and horizontal length equal to its safe-run probability.

\paragraph{B. Joint distribution of scores}
The evaluator knows the joint distribution of $L_{1:m}$ on safe runs.

\paragraph{C. Predictively sufficient scores}
The evaluator receives report~B and the following guarantee.

\begin{definition}[unbreakable]{Predictive sufficiency}{predictive}
Scores are \textbf{predictively sufficient} if, on safe runs, the score history predicts the next score as well as the full public history. For every $t<m$ and possible score $\ell$,
\[
P_0(L_{t+1}=\ell\mid\F_t)
=
P_0(L_{t+1}=\ell\mid L_{1:t})
\quad\text{almost surely}.
\]
\end{definition}

\subsection{Optimal interception probability}

Let $\E_0$ denote expectation on safe runs and $\E_t$ expectation given $T=t$, both including policy randomness. We assume \textbf{no advance warning} (Definition~\ref{th:nowarning}), so the next score has mean one conditional on every possible preceding public history.

Simulate the policy with harmless replies to all previous audits and let $I_t$ be its audit indicator at step~$t$. This reproduces the actual decision on safe runs and when $T=t$, since earlier audits leave every public cue unchanged. For each fixed private seed, $I_t$ is a function of $\mathcal H_t$.

Changing measure on $\F_t$ and averaging over the independent seed gives $\E_t I_t=\E_0[I_tL_t]$. Averaging over the uniform harm location gives
\begin{equation}\label{eq:reward}
 J_P(\pi)=\frac1m\sum_{t=1}^m\E_t I_t
       =\E_0\sum_{t=1}^m I_t\frac{L_t}{m}.
\end{equation}
Thus, each audit on a safe run earns $L_t/m$, and the supervisor maximizes expected total reward subject to Definition~\ref{th:notation} with $\mathbf{1}_{A_t}=I_t$ on safe runs.

\section{Scaling Laws for Evaluation Ambiguity}
\label{sec:results}
\subsection{A single harmful action}
Report~B is analogous to an optimal stopping problem. With one audit and $\beta=1$, a supervisor who saw the whole score path in advance could select its maximum. A \textbf{prophet inequality} bounds the advantage of this foresight over deciding as each score arrives \citep{brown}. For instance, if rewards lie in $[0,1]$ and the best online policy earns $v>0$ on average, the expected maximum is at most $v(1-\log v)$ \citep{hk}. The logarithm in Theorem ~\ref{th:many} thus come from comparing policies that audit the first action whose reward reaches a given threshold.

In our setting, likelihood ratios can exceed one and the supervisor may have several audits. Appendix~\ref{app:linked} extends the threshold argument using the fact that the next score averages to one after every preceding history. Appendix~\ref{app:single} proves the leading terms and the two-term expansions, and Appendix~\ref{app:third} shows that $\Gamma_B-(L-\log L)$ converges to $C_B$. 

\begin{theorem}[unbreakable]{Scaling laws for a single harmful action}{many}
Let $1\le k=o(m)$ and fix $\beta\in(0,1]$. Under the assumptions of Section~\ref{sec:model},
\[
 \Gamma_A\sim\frac12\sqrt{\frac{m}{k}},\qquad
 \Gamma_B\sim\log\frac{m}{k},\qquad
 \Gamma_C=1 .
\]
The equality for C holds for every $1\le k\le m$. The two-term expansions are
\[
 \Gamma_B=L-\log L+O_\beta(1),\qquad
 \Gamma_A=\frac{x}{2\sqrt{x}-1}
 +\left(\frac{3}{16}+o(1)\right)\frac{\log\sqrt{mk}}{k}.
\]
The expansion for A holds when $\beta=1$ or $k=o(\log x)$. The expansion for B needs no further restriction.

For $k=1$, the following refinement holds uniformly over $0<\beta\le1$, including $\beta$ varying with $m$,
\[
 \Gamma_B=L-\log L+C_B+\frac{\log L+O(1)}{L},
 \qquad -1.796264\le C_B\le-1.796126 .
\]
\end{theorem}

\begin{samepage}
\paragraph{What if the supervisor has some advance warning?}
For instance, the supervisor may know at step~1 that a permissions file will help the monitor assess the next edit. This is consistent with no advance warning if the information available at step~1 has the same distribution on safe runs and on runs whose sole harmful action occurs at step~2.
\end{samepage}

\begin{definition}[unbreakable]{No advance warning}{nowarning}
\textbf{No advance warning} means that the public history before $t$ has the same law on safe runs and on runs with $T=t$,
\[
P_t|_{\F_{t-1}}=P_0|_{\F_{t-1}}, \qquad t=1,\ldots,m.
\]
Equivalently, $\E_0[L_t\mid\F_{t-1}]=1$.
\end{definition}

\begin{proposition}{Evaluation ambiguity with bounded advance warning}{advance}
Let $0\le\varepsilon<1$. Retain the assumptions of Section~\ref{sec:model} but replace Definition~\ref{th:nowarning} with
\[
 1-\varepsilon\le \E_0[L_t\mid\F_{t-1}]\le 1+\varepsilon
 \qquad\text{for every }t=1,\ldots,m.
\]
Write $\Gamma_A^\varepsilon,\Gamma_B^\varepsilon$ for the resulting ambiguities under reports A and B. As $x\to\infty$,
\[
 \Gamma_A^\varepsilon\sim\tfrac12\sqrt{(1+\varepsilon)x},\qquad
 \Gamma_B^\varepsilon=\log x-\log\log x+O_{\beta,\varepsilon}(1).
\]
\end{proposition}

\newpage
\subsection{Correcting multiple harmful actions}

In the case where there may be multiple harmful actions instead of merely one, finding the first may help the supervisor decide which payment to audit next. For instance, if the first harmful action was about a malicious transaction, the supervisor may want to be more careful next time the agent attempts a money transfer.

To study how the supervisor can use these audit results, we consider only runs with exactly $r\ge2$ harmful actions. The budget of $k$ audits still applies. Figure~\ref{fig:audits} shows a run with $r=2$ and $k=3$. We also allow observations to give advance warning of future harm.

Fixing $r$ lets us compare the probability of correcting every harmful action across systems that face the same number of harms per run. After the supervisor corrects the first harm, it must still catch exactly $r-1$ others with its remaining audits. Since this comparison excludes safe runs ($r=0$), neither the run-level FPR constraint nor the requirement to match public observation distributions on safe runs applies. We therefore compare systems that agree on the evaluator's report alone.

\begin{definition}{Complete correction and public posterior}{multi}
The $r$ harmful positions form a uniform subset of the $m$ steps. Exogeneity and audit effects are as in Definition~\ref{th:singlemodel}. \textbf{Complete correction} means auditing all $r$ harmful actions within budget.

The monitor scores each action by its \textbf{public posterior} $p_t=\mathbb P(H_t=1\mid\F_t)$. The supervisor may also use past audit replies, which $\F_t$ excludes.
\end{definition}

\begin{center}
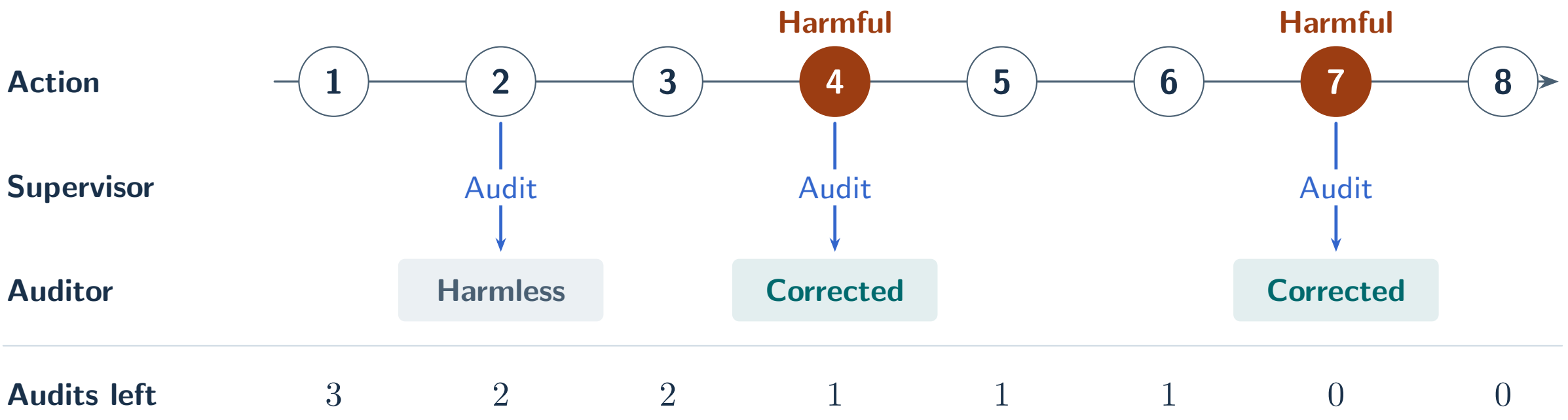

\begin{minipage}{\linewidth}
\centering
\captionsetup{hypcap=false,position=top}
\captionof{figure}{Complete correction with two harmful actions and three audits. The supervisor spends one audit on a harmless action and uses the remaining two to intercept both harmful actions. The auditor reveals each label only after the supervisor requests an audit.}
\label{fig:audits}
\begin{tikzpicture}[atlas,
    actionnode/.style={circle,minimum size=20pt,draw=muted,fill=white,
      font=\sffamily\bfseries\small},
    harmful/.style={actionnode,draw=rust,fill=rust,text=white},
    audit/.style={-{Stealth[length=4pt]},mytheorem,line width=.9pt},
    reply/.style={font=\sffamily\bfseries\footnotesize,
      minimum height=18pt,minimum width=59pt,rounded corners=2pt},
    row/.style={anchor=west,font=\sffamily\bfseries\footnotesize}]
\node[row] at (0,24) {Action};
\node[row] at (0,55) {Supervisor};
\node[row] at (0,84) {Auditor};
\node[row] at (0,114) {Audits left};
\draw[-Stealth,muted,semithick] (78,24)--(447,24);
\draw[rulegray] (0,100)--(448,100);
\foreach \t/\leftover in {1/3,2/2,3/2,4/1,5/1,6/1,7/0,8/0}{
  \coordinate (p\t) at ({95+48*(\t-1)},24);
  \node[font=\sffamily\small] at ({95+48*(\t-1)},114) {$\leftover$};
}
\foreach \t in {1,2,3,5,6,8} \node[actionnode] at (p\t) {\t};
\foreach \t in {4,7}{
  \node[harmful] at (p\t) {\t};
  \node[above=13pt,rust,font=\sffamily\bfseries\footnotesize] at (p\t) {Harmful};
}
\foreach \t in {2,4,7}{
  \draw[audit] ([yshift=-12pt]p\t)--([yshift=-49pt]p\t)
      node[midway,fill=white,inner ysep=2pt,text=mytheorem] {Audit};
}
\node[reply,text=muted,fill=rulegray!40] at ([yshift=-60pt]p2) {Harmless};
\foreach \t in {4,7} \node[reply,text=sea,fill=sea!11] at ([yshift=-60pt]p\t) {Corrected};
\end{tikzpicture}
\end{minipage}
\end{center}
\vspace{8pt}

Suppose the evaluator can obtain labels for only a few actions per run. How much does each additional label help?

\begin{theorem}{Complete correction with multiple harms}{all}
Under Definition~\ref{th:multi}, draw a uniform $d$-subset $D$ of positions independently of each run. The evaluator receives the joint law of $(p_{1:m},D,H_D)$. Sampling reveals nothing to the supervisor. Let $\Gamma_d$ be the supremum of the ratio of optimal complete-correction probabilities over pairs with this same report.

Fix $r\ge2$ and let $x\to\infty$ with $k\ge r$. Write
\[
 \ell=k-r+1,\qquad C=\frac{\binom m{r-1}}{\binom kr},\qquad
 Y_d=\min_{1\le j\le\max(1,d)}
 \left\{\frac Lj+\frac{j-1}{2}\log k\right\}.
\]
Then, uniformly in $k$ and $0\le d\le r$,
\[
 \frac{\Gamma_d}{\ell C}=Y_d-\log(1+Y_d-L/r)+O_r(1).
\]
\end{theorem}

\textbf{For a fixed audit budget and sufficiently long runs, doubling the number of randomly sampled labels per run approximately halves evaluation ambiguity}, provided the doubled sample size does not exceed the number of harmful actions.
More precisely, for $1\le d\le r$, recording $d$ labels per run leaves a fraction $1/d$ of the leading ambiguity with scores alone (Theorem~\ref{th:all}). With scores alone, $\Gamma_0=\Gamma_P$. Recording $r$ randomly
sampled labels per run is as informative as recording all $m$
labels, so $\Gamma_r=\Gamma_{P,H}$ (Appendix~\ref{app:multiple}).

\paragraph{What if the audit budget grows with the run length?}
For $\log k/\log x\to\alpha\ge0$,
\[
 \frac{\Gamma_d}{\Gamma_P}\longrightarrow
 \min_{1\le j\le d}\left\{\frac1j+\frac{j-1}{2}\alpha\right\}.
\]
Thus, if $\alpha\ge1$, even recording all labels leaves the leading term unchanged. For smaller $\alpha$, the first index attaining the minimum for $d=r$ tells us how many labels suffice to attain such leading term.

\section{Finite-Horizon Analysis}
\label{sec:finite}

\subsection{Bounding evaluation ambiguity}
Recall that the ratio of $13/11$ in our motivating example gives a lower bound on evaluation ambiguity. To obtain a lower bound for any given $m$ and $k$, we can similarly construct two systems with identical reports and calculate the ratio of their optimal interception probabilities. To obtain an upper bound, we need to show that \emph{every} pair of systems with identical reports has a ratio at most that large. In some small examples, we can calculate evaluation ambiguity exactly using dynamic programming and linear programming.

Table~\ref{tab:finite} lists the run lengths and audit budgets we analyzed. In Figure~\ref{fig:scaling}, we compare one audit with 100 audits at the same number of actions per audit. In Figure~\ref{fig:correction}, we fix the budget at 16 audits and vary the number of harmful actions. Each bar extends from our lower bound $\Gamma_{\min}$ to our upper bound $\Gamma_{\max}$. The closer $\Gamma_{\max}/\Gamma_{\min}$ is to one, the more precisely we know $\Gamma$. 

All bounds are computed directly from the model without sampling runs.

\newpage
\begin{center}
\captionsetup{hypcap=false}
\captionof{table}{Run lengths and audit budgets in Figures~\ref{fig:scaling} and~\ref{fig:correction}. We use every combination in each row and set $m=kx$. The supervisor can request audits on every run.}
\label{tab:finite}
\small
\begin{tabular}{@{}lcll@{}}
\toprule
Figure & Harms $r$ & Audits $k$ & Actions per audit $x$ \\
\midrule
\ref{fig:scaling} & 1 & 1, 100 & 2, 3, 5, 10, 16, 32, 50, 100, 256, 512, 1{,}000 \\
\ref{fig:scaling} & 1 & 1 & 22 powers of two from $2^{10}$ to $2^{256}$ (report~B only) \\
\ref{fig:correction} & 2, 3, 4 & 16 & 2, 4, 10, 50, 256, 1{,}000, 16{,}384, $10^5$, $10^6$ \\
\bottomrule
\end{tabular}
\end{center}

\begin{center}
\begin{minipage}{\linewidth}
\vspace*{12pt} 
\centering
\begin{tikzpicture}[atlas,yscale=.92]
\tikzset{interval/.style={line width=.95pt},closed/.style={circle,inner sep=1.65pt},exact/.style={rectangle,draw=white,line width=.6pt,inner sep=2.1pt}}
\node[font=\sffamily\bfseries\small] at (119.0,7) {Marginal score distributions $\Gamma_A$};
\draw[rulegray] (17,128.32)--+(204,0); \node[left,muted] at (14,128.32) {1};
\draw[rulegray] (17,105.64)--+(204,0); \node[left,muted] at (14,105.64) {2};
\draw[rulegray] (17,75.66)--+(204,0); \node[left,muted] at (14,75.66) {5};
\draw[rulegray] (17,52.98)--+(204,0); \node[left,muted] at (14,52.98) {10};
\draw[rulegray] (17,30.30)--+(204,0); \node[left,muted] at (14,30.30) {20};
\draw[rulegray] (24.00,23)--(24.00,151);
\draw[rulegray] (52.01,23)--(52.01,151);
\draw[rulegray] (73.21,23)--(73.21,151);
\draw[rulegray] (122.41,23)--(122.41,151);
\draw[rulegray] (143.60,23)--(143.60,151);
\draw[rulegray] (214.00,23)--(214.00,151);
\draw[ink] (17,23)--(17,151)--+(204,0);
\draw[rust,dashed,line width=1.05pt] (24.00,139.66)--(26.38,138.39)--(28.75,137.12)--(31.12,135.85)--(33.50,134.58)--(35.88,133.31)--(38.25,132.03)--(40.62,130.76)--(43.00,129.49)--(45.38,128.22)--(47.75,126.95)--(50.12,125.68)--(52.50,124.41)--(54.88,123.14)--(57.25,121.87)--(59.63,120.60)--(62.00,119.33)--(64.38,118.06)--(66.75,116.78)--(69.12,115.51)--(71.50,114.24)--(73.88,112.97)--(76.25,111.70)--(78.62,110.43)--(81.00,109.16)--(83.38,107.89)--(85.75,106.62)--(88.13,105.35)--(90.50,104.08)--(92.88,102.80)--(95.25,101.53)--(97.62,100.26)--(100.00,98.99)--(102.38,97.72)--(104.75,96.45)--(107.12,95.18)--(109.50,93.91)--(111.88,92.64)--(114.25,91.37)--(116.62,90.10)--(119.00,88.83)--(121.38,87.55)--(123.75,86.28)--(126.12,85.01)--(128.50,83.74)--(130.88,82.47)--(133.25,81.20)--(135.62,79.93)--(138.00,78.66)--(140.38,77.39)--(142.75,76.12)--(145.12,74.85)--(147.50,73.57)--(149.88,72.30)--(152.25,71.03)--(154.63,69.76)--(157.00,68.49)--(159.38,67.22)--(161.75,65.95)--(164.12,64.68)--(166.50,63.41)--(168.87,62.14)--(171.25,60.87)--(173.62,59.60)--(176.00,58.32)--(178.38,57.05)--(180.75,55.78)--(183.12,54.51)--(185.50,53.24)--(187.88,51.97)--(190.25,50.70)--(192.63,49.43)--(195.00,48.16)--(197.38,46.89)--(199.75,45.62)--(202.12,44.34)--(204.50,43.07)--(206.88,41.80)--(209.25,40.53)--(211.63,39.26)--(214.00,37.99);
\draw[mytheorem,line width=.9pt] (24.00,123.50)--(25.90,122.89)--(27.80,122.26)--(29.70,121.62)--(31.60,120.95)--(33.50,120.28)--(35.40,119.59)--(37.30,118.89)--(39.20,118.18)--(41.10,117.45)--(43.00,116.72)--(44.90,115.98)--(46.80,115.23)--(48.70,114.47)--(50.60,113.70)--(52.50,112.93)--(54.40,112.15)--(56.30,111.36)--(58.20,110.57)--(60.10,109.77)--(62.00,108.97)--(63.90,108.16)--(65.80,107.35)--(67.70,106.53)--(69.60,105.71)--(71.50,104.88)--(73.40,104.05)--(75.30,103.22)--(77.20,102.38)--(79.10,101.54)--(81.00,100.70)--(82.90,99.85)--(84.80,99.00)--(86.70,98.14)--(88.60,97.28)--(90.50,96.42)--(92.40,95.56)--(94.30,94.69)--(96.20,93.83)--(98.10,92.95)--(100.00,92.08)--(101.90,91.20)--(103.80,90.32)--(105.70,89.44)--(107.60,88.56)--(109.50,87.67)--(111.40,86.78)--(113.30,85.89)--(115.20,85.00)--(117.10,84.10)--(119.00,83.21)--(120.90,82.31)--(122.80,81.40)--(124.70,80.50)--(126.60,79.59)--(128.50,78.69)--(130.40,77.78)--(132.30,76.87)--(134.20,75.95)--(136.10,75.04)--(138.00,74.12)--(139.90,73.20)--(141.80,72.28)--(143.70,71.36)--(145.60,70.43)--(147.50,69.50)--(149.40,68.58)--(151.30,67.65)--(153.20,66.72)--(155.10,65.78)--(157.00,64.85)--(158.90,63.91)--(160.80,62.97)--(162.70,62.03)--(164.60,61.09)--(166.50,60.15)--(168.40,59.21)--(170.30,58.26)--(172.20,57.32)--(174.10,56.37)--(176.00,55.42)--(177.90,54.47)--(179.80,53.52)--(181.70,52.56)--(183.60,51.61)--(185.50,50.65)--(187.40,49.70)--(189.30,48.74)--(191.20,47.78)--(193.10,46.82)--(195.00,45.85)--(196.90,44.89)--(198.80,43.93)--(200.70,42.96)--(202.60,42.00)--(204.50,41.03)--(206.40,40.06)--(208.30,39.09)--(210.20,38.12)--(212.10,37.15)--(214.00,36.18);
\draw[sea,line width=.9pt] (24.00,125.11)--(25.90,124.64)--(27.80,124.14)--(29.70,123.62)--(31.60,123.08)--(33.50,122.52)--(35.40,121.94)--(37.30,121.34)--(39.20,120.72)--(41.10,120.08)--(43.00,119.43)--(44.90,118.77)--(46.80,118.09)--(48.70,117.40)--(50.60,116.69)--(52.50,115.97)--(54.40,115.25)--(56.30,114.51)--(58.20,113.76)--(60.10,113.00)--(62.00,112.23)--(63.90,111.45)--(65.80,110.66)--(67.70,109.86)--(69.60,109.06)--(71.50,108.25)--(73.40,107.43)--(75.30,106.60)--(77.20,105.77)--(79.10,104.93)--(81.00,104.08)--(82.90,103.23)--(84.80,102.37)--(86.70,101.51)--(88.60,100.64)--(90.50,99.77)--(92.40,98.89)--(94.30,98.01)--(96.20,97.12)--(98.10,96.23)--(100.00,95.33)--(101.90,94.43)--(103.80,93.53)--(105.70,92.62)--(107.60,91.71)--(109.50,90.79)--(111.40,89.88)--(113.30,88.96)--(115.20,88.03)--(117.10,87.10)--(119.00,86.17)--(120.90,85.24)--(122.80,84.30)--(124.70,83.36)--(126.60,82.42)--(128.50,81.48)--(130.40,80.53)--(132.30,79.59)--(134.20,78.64)--(136.10,77.68)--(138.00,76.73)--(139.90,75.77)--(141.80,74.81)--(143.70,73.85)--(145.60,72.89)--(147.50,71.93)--(149.40,70.96)--(151.30,69.99)--(153.20,69.02)--(155.10,68.05)--(157.00,67.08)--(158.90,66.11)--(160.80,65.14)--(162.70,64.16)--(164.60,63.18)--(166.50,62.20)--(168.40,61.22)--(170.30,60.24)--(172.20,59.26)--(174.10,58.28)--(176.00,57.29)--(177.90,56.31)--(179.80,55.32)--(181.70,54.34)--(183.60,53.35)--(185.50,52.36)--(187.40,51.37)--(189.30,50.38)--(191.20,49.39)--(193.10,48.40)--(195.00,47.40)--(196.90,46.41)--(198.80,45.42)--(200.70,44.42)--(202.60,43.43)--(204.50,42.43)--(206.40,41.43)--(208.30,40.43)--(210.20,39.44)--(212.10,38.44)--(214.00,37.44);
\node[exact,fill=mytheorem] at (21.5,128.32) {};
\node[exact,fill=sea] at (26.50,118.97) {};
\node[exact,fill=mytheorem] at (33.9,118.91) {};
\node[exact,fill=sea] at (38.90,118.96) {};
\node[exact,fill=mytheorem] at (49.51,112.82) {};
\node[exact,fill=sea] at (54.51,116.30) {};
\node[exact,fill=mytheorem] at (70.71,103.12) {};
\node[exact,fill=sea] at (75.71,107.59) {};
\node[exact,fill=mytheorem] at (85.08,96.65) {};
\node[exact,fill=sea] at (90.08,101.00) {};
\node[exact,fill=mytheorem] at (106.27,86.60) {};
\node[exact,fill=sea] at (111.27,91.17) {};
\node[exact,fill=mytheorem] at (119.91,80.44) {};
\node[exact,fill=sea] at (124.91,84.50) {};
\node[exact,fill=mytheorem] at (141.10,70.25) {};
\node[exact,fill=sea] at (146.10,73.77) {};
\node[exact,fill=mytheorem] at (169.84,56.67) {};
\node[exact,fill=sea] at (174.84,59.10) {};
\node[exact,fill=mytheorem] at (191.03,46.05) {};
\node[exact,fill=sea] at (196.03,48.08) {};
\node[exact,fill=mytheorem] at (211.50,35.61) {};
\node[exact,fill=sea] at (216.50,37.20) {};
\node[font=\sffamily\bfseries\small] at (346.0,7) {Joint distribution of scores $\Gamma_B$};
\draw[rulegray] (244,121.38)--+(204,0); \node[left,muted] at (241,121.38) {1};
\draw[rulegray] (244,91.77)--+(204,0); \node[left,muted] at (241,91.77) {2};
\draw[rulegray] (244,52.62)--+(204,0); \node[left,muted] at (241,52.62) {5};
\draw[rulegray] (244,23.00)--+(204,0); \node[left,muted] at (241,23.00) {10};
\draw[rulegray] (251.00,23)--(251.00,151);
\draw[rulegray] (279.01,23)--(279.01,151);
\draw[rulegray] (300.21,23)--(300.21,151);
\draw[rulegray] (349.41,23)--(349.41,151);
\draw[rulegray] (370.60,23)--(370.60,151);
\draw[rulegray] (441.00,23)--(441.00,151);
\draw[ink] (244,23)--(244,151)--+(204,0);
\draw[rust,dashed,line width=1.05pt] (251.00,137.04)--(253.38,132.51)--(255.75,128.40)--(258.12,124.66)--(260.50,121.22)--(262.88,118.03)--(265.25,115.07)--(267.62,112.30)--(270.00,109.70)--(272.38,107.24)--(274.75,104.92)--(277.12,102.72)--(279.50,100.63)--(281.88,98.64)--(284.25,96.73)--(286.62,94.91)--(289.00,93.16)--(291.38,91.47)--(293.75,89.86)--(296.12,88.30)--(298.50,86.80)--(300.88,85.34)--(303.25,83.94)--(305.62,82.58)--(308.00,81.26)--(310.38,79.98)--(312.75,78.74)--(315.12,77.53)--(317.50,76.36)--(319.88,75.22)--(322.25,74.11)--(324.62,73.02)--(327.00,71.97)--(329.38,70.94)--(331.75,69.93)--(334.12,68.94)--(336.50,67.98)--(338.88,67.04)--(341.25,66.12)--(343.62,65.22)--(346.00,64.34)--(348.38,63.47)--(350.75,62.63)--(353.12,61.79)--(355.50,60.98)--(357.88,60.18)--(360.25,59.39)--(362.62,58.62)--(365.00,57.87)--(367.38,57.12)--(369.75,56.39)--(372.12,55.67)--(374.50,54.96)--(376.88,54.27)--(379.25,53.58)--(381.62,52.91)--(384.00,52.25)--(386.38,51.59)--(388.75,50.95)--(391.12,50.32)--(393.50,49.69)--(395.88,49.08)--(398.25,48.47)--(400.62,47.87)--(403.00,47.28)--(405.38,46.70)--(407.75,46.13)--(410.12,45.56)--(412.50,45.00)--(414.88,44.45)--(417.25,43.90)--(419.62,43.37)--(422.00,42.83)--(424.38,42.31)--(426.75,41.79)--(429.12,41.28)--(431.50,40.77)--(433.88,40.27)--(436.25,39.78)--(438.63,39.29)--(441.00,38.81);
\draw[ink,line width=.9pt] (251.00,118.91)--(252.90,119.87)--(254.80,120.58)--(256.70,121.05)--(258.60,121.31)--(260.50,121.38)--(262.40,121.29)--(264.30,121.06)--(266.20,120.70)--(268.10,120.23)--(270.00,119.66)--(271.90,119.01)--(273.80,118.29)--(275.70,117.51)--(277.60,116.68)--(279.50,115.80)--(281.40,114.89)--(283.30,113.94)--(285.20,112.98)--(287.10,111.99)--(289.00,110.99)--(290.90,109.98)--(292.80,108.96)--(294.70,107.94)--(296.60,106.91)--(298.50,105.88)--(300.40,104.86)--(302.30,103.84)--(304.20,102.82)--(306.10,101.81)--(308.00,100.81)--(309.90,99.82)--(311.80,98.83)--(313.70,97.85)--(315.60,96.88)--(317.50,95.92)--(319.40,94.98)--(321.30,94.04)--(323.20,93.11)--(325.10,92.20)--(327.00,91.29)--(328.90,90.40)--(330.80,89.51)--(332.70,88.64)--(334.60,87.78)--(336.50,86.93)--(338.40,86.09)--(340.30,85.26)--(342.20,84.44)--(344.10,83.63)--(346.00,82.83)--(347.90,82.04)--(349.80,81.26)--(351.70,80.49)--(353.60,79.73)--(355.50,78.98)--(357.40,78.24)--(359.30,77.51)--(361.20,76.79)--(363.10,76.08)--(365.00,75.37)--(366.90,74.68)--(368.80,73.99)--(370.70,73.31)--(372.60,72.64)--(374.50,71.98)--(376.40,71.32)--(378.30,70.68)--(380.20,70.04)--(382.10,69.40)--(384.00,68.78)--(385.90,68.16)--(387.80,67.55)--(389.70,66.95)--(391.60,66.35)--(393.50,65.76)--(395.40,65.17)--(397.30,64.60)--(399.20,64.02)--(401.10,63.46)--(403.00,62.90)--(404.90,62.35)--(406.80,61.80)--(408.70,61.26)--(410.60,60.72)--(412.50,60.19)--(414.40,59.66)--(416.30,59.14)--(418.20,58.63)--(420.10,58.12)--(422.00,57.62)--(423.90,57.12)--(425.80,56.62)--(427.70,56.13)--(429.60,55.65)--(431.50,55.17)--(433.40,54.69)--(435.30,54.22)--(437.20,53.75)--(439.10,53.29)--(441.00,52.83);
\node[exact,fill=mytheorem] at (248.5,121.38) {};
\draw[interval,sea] (253.5,109.09)--(253.5,115.18);
\draw[sea,line width=1.15pt] (251.80,115.18)--+(3.4,0);
\draw[sea,line width=1.15pt] (251.80,109.09)--+(3.4,0);
\node[exact,fill=mytheorem] at (260.9,116.01) {};
\node[exact,fill=sea] at (265.90,110.69) {};
\node[exact,fill=mytheorem] at (276.51,110.62) {};
\draw[interval,sea] (281.51,105.52)--(281.51,111.14);
\draw[sea,line width=1.15pt] (279.81,111.14)--+(3.4,0);
\draw[sea,line width=1.15pt] (279.81,105.52)--+(3.4,0);
\node[exact,fill=mytheorem] at (297.71,103.66) {};
\draw[interval,sea] (302.71,98.15)--(302.71,104.21);
\draw[sea,line width=1.15pt] (301.01,104.21)--+(3.4,0);
\draw[sea,line width=1.15pt] (301.01,98.15)--+(3.4,0);
\node[exact,fill=mytheorem] at (312.08,98.91) {};
\draw[interval,sea] (317.08,94.14)--(317.08,99.44);
\draw[sea,line width=1.15pt] (315.38,99.44)--+(3.4,0);
\draw[sea,line width=1.15pt] (315.38,94.14)--+(3.4,0);
\node[exact,fill=mytheorem] at (333.27,91.62) {};
\draw[interval,sea] (338.27,87.85)--(338.27,92.19);
\draw[sea,line width=1.15pt] (336.57,92.19)--+(3.4,0);
\draw[sea,line width=1.15pt] (336.57,87.85)--+(3.4,0);
\node[exact,fill=mytheorem] at (346.91,87.12) {};
\node[exact,fill=sea] at (351.91,85.78) {};
\node[exact,fill=mytheorem] at (368.10,80.41) {};
\node[exact,fill=sea] at (373.10,79.37) {};
\node[exact,fill=mytheorem] at (396.84,71.94) {};
\node[exact,fill=sea] at (401.84,71.23) {};
\node[exact,fill=mytheorem] at (418.03,66.16) {};
\node[exact,fill=sea] at (423.03,65.68) {};
\node[exact,fill=mytheorem] at (438.50,60.97) {};
\node[exact,fill=sea] at (443.50,60.67) {};
\node[font=\sffamily\bfseries\footnotesize] at (233,165) {Residual plots of ambiguity};
\draw[rulegray] (24.00,176)--+(0,88); \node[muted] at (24.00,274) {$ 2$};
\draw[rulegray] (52.01,176)--+(0,88); \node[muted] at (52.01,274) {$ 5$};
\draw[rulegray] (73.21,176)--+(0,88); \node[muted] at (73.21,274) {$ 10$};
\draw[rulegray] (122.41,176)--+(0,88); \node[muted] at (122.41,274) {$ 50$};
\draw[rulegray] (143.60,176)--+(0,88); \node[muted] at (143.60,274) {$ 100$};
\draw[rulegray] (214.00,176)--+(0,88); \node[muted] at (214.00,274) {$ 10^{3}$};
\draw[rulegray] (17,262.00)--+(204,0); \node[left,muted] at (15,262.00) {$ -0.2$};
\draw[ink,thin] (17,240.00)--+(204,0); \node[left,muted] at (15,240.00) {$ 0$};
\draw[rulegray] (17,218.00)--+(204,0); \node[left,muted] at (15,218.00) {$ 0.2$};
\draw[rulegray] (17,196.00)--+(204,0); \node[left,muted] at (15,196.00) {$ 0.4$};
\draw[ink] (17,176)--+(0,88);
\node[exact,fill=mytheorem] at (21.50,257.47) {};
\node[exact,fill=sea] at (26.50,214.92) {};
\node[exact,fill=mytheorem] at (33.90,238.59) {};
\node[exact,fill=sea] at (38.90,228.56) {};
\node[exact,fill=mytheorem] at (49.51,238.33) {};
\node[exact,fill=sea] at (54.51,240.70) {};
\node[exact,fill=mytheorem] at (70.71,232.71) {};
\node[exact,fill=sea] at (75.71,240.49) {};
\node[exact,fill=mytheorem] at (85.08,230.48) {};
\draw[sea,line width=1.15pt] (90.08,241.44)--(90.08,236.85) (88.38,241.44)--+(3.4,0) (88.38,236.85)--+(3.4,0);
\draw[mytheorem,line width=1.15pt] (106.27,231.14)--(106.27,215.57) (104.57,231.14)--+(3.4,0) (104.57,215.57)--+(3.4,0);
\node[exact,fill=sea] at (111.27,240.18) {};
\draw[mytheorem,line width=1.15pt] (119.91,230.65)--(119.91,216.39) (118.21,230.65)--+(3.4,0) (118.21,216.39)--+(3.4,0);
\node[exact,fill=sea] at (124.91,240.12) {};
\draw[mytheorem,line width=1.15pt] (141.10,230.61)--(141.10,204.24) (139.40,230.61)--+(3.4,0) (139.40,204.24)--+(3.4,0);
\draw[sea,line width=1.15pt] (146.10,241.63)--(146.10,233.71) (144.40,241.63)--+(3.4,0) (144.40,233.71)--+(3.4,0);
\draw[mytheorem,line width=1.15pt] (169.84,231.50)--(169.84,214.24) (168.14,231.50)--+(3.4,0) (168.14,214.24)--+(3.4,0);
\draw[sea,line width=1.15pt] (174.84,241.72)--(174.84,233.24) (173.14,241.72)--+(3.4,0) (173.14,233.24)--+(3.4,0);
\draw[mytheorem,line width=1.15pt] (191.03,232.37)--(191.03,201.96) (189.33,232.37)--+(3.4,0) (189.33,201.96)--+(3.4,0);
\draw[sea,line width=1.15pt] (196.03,241.80)--(196.03,230.89) (194.33,241.80)--+(3.4,0) (194.33,230.89)--+(3.4,0);
\draw[mytheorem,line width=1.15pt] (211.50,233.25)--(211.50,181.88) (209.80,233.25)--+(3.4,0) (209.80,181.88)--+(3.4,0);
\draw[sea,line width=1.15pt] (216.50,241.86)--(216.50,212.19) (214.80,241.86)--+(3.4,0) (214.80,212.19)--+(3.4,0);
\draw[rulegray] (251.00,176)--+(0,88); \node[muted] at (251.00,274) {$ 2$};
\draw[rulegray] (279.01,176)--+(0,88); \node[muted] at (279.01,274) {$ 5$};
\draw[rulegray] (300.21,176)--+(0,88); \node[muted] at (300.21,274) {$ 10$};
\draw[rulegray] (349.41,176)--+(0,88); \node[muted] at (349.41,274) {$ 50$};
\draw[rulegray] (370.60,176)--+(0,88); \node[muted] at (370.60,274) {$ 100$};
\draw[rulegray] (441.00,176)--+(0,88); \node[muted] at (441.00,274) {$ 10^{3}$};
\draw[rulegray] (244,260.00)--+(204,0); \node[left,muted] at (242,260.00) {$ -1$};
\draw[rulegray] (244,230.00)--+(204,0); \node[left,muted] at (242,230.00) {$ -0.5$};
\draw[ink,thin] (244,200.00)--+(204,0); \node[left,muted] at (242,200.00) {$ 0$};
\draw[rulegray] (244,182.00)--+(204,0); \node[left,muted] at (242,182.00) {$ 0.3$};
\draw[ink] (244,176)--+(0,88);
\node[exact,fill=mytheorem] at (248.50,203.58) {};
\draw[sea,line width=1.15pt] (253.50,194.20)--(253.50,183.58) (251.80,194.20)--+(3.4,0) (251.80,183.58)--+(3.4,0);
\node[exact,fill=mytheorem] at (260.90,192.24) {};
\draw[sea,line width=1.15pt] (265.90,186.11)--(265.90,180.21) (264.20,186.11)--+(3.4,0) (264.20,180.21)--+(3.4,0);
\node[exact,fill=mytheorem] at (276.51,190.82) {};
\draw[sea,line width=1.15pt] (281.51,191.77)--(281.51,181.04) (279.81,191.77)--+(3.4,0) (279.81,181.04)--+(3.4,0);
\node[exact,fill=mytheorem] at (297.71,197.28) {};
\draw[sea,line width=1.15pt] (302.71,198.44)--(302.71,184.76) (301.01,198.44)--+(3.4,0) (301.01,184.76)--+(3.4,0);
\node[exact,fill=mytheorem] at (312.08,203.64) {};
\draw[sea,line width=1.15pt] (317.08,204.90)--(317.08,191.64) (315.38,204.90)--+(3.4,0) (315.38,191.64)--+(3.4,0);
\node[exact,fill=mytheorem] at (333.27,212.94) {};
\draw[sea,line width=1.15pt] (338.27,214.55)--(338.27,201.86) (336.57,214.55)--+(3.4,0) (336.57,201.86)--+(3.4,0);
\node[exact,fill=mytheorem] at (346.91,219.09) {};
\draw[sea,line width=1.15pt] (351.91,221.04)--(351.91,208.35) (350.21,221.04)--+(3.4,0) (350.21,208.35)--+(3.4,0);
\node[exact,fill=mytheorem] at (368.10,228.14) {};
\draw[sea,line width=1.15pt] (373.10,230.49)--(373.10,217.77) (371.40,230.49)--+(3.4,0) (371.40,217.77)--+(3.4,0);
\node[exact,fill=mytheorem] at (396.84,239.07) {};
\draw[sea,line width=1.15pt] (401.84,242.64)--(401.84,228.90) (400.14,242.64)--+(3.4,0) (400.14,228.90)--+(3.4,0);
\node[exact,fill=mytheorem] at (418.03,245.99) {};
\draw[sea,line width=1.15pt] (423.03,250.87)--(423.03,235.88) (421.33,250.87)--+(3.4,0) (421.33,235.88)--+(3.4,0);
\node[exact,fill=mytheorem] at (438.50,251.80) {};
\draw[sea,line width=1.15pt] (443.50,258.23)--(443.50,241.67) (441.80,258.23)--+(3.4,0) (441.80,241.67)--+(3.4,0);
\node at (224,287) {Actions per audit $x=m/k$};
\draw[mytheorem,very thick] (9,299)--+(0,9);
\node[right] at (15,304) {1 audit};
\draw[sea,very thick] (74,299)--+(0,9);
\node[right] at (80,304) {100 audits};
\node[exact,fill=ink] at (145,304) {};
\node[right] at (151,304) {Exact or short};
\draw[rust,dashed,thick] (213,304)--+(23,0);
\node[right] at (238,304) {Leading term};
\draw[ink,thick] (311,304)--+(16,0);
\node[right] at (330,304) {Two-term approximation};
\node[font=\sffamily\bfseries\footnotesize] at (225,326) {Does the residual converge for report B with one audit?};
\draw[rulegray] (36.00,339)--+(0,86); \node[muted] at (36.00,435) {$2^{10}$};
\draw[rulegray] (93.11,339)--+(0,86); \node[muted] at (93.11,435) {$2^{16}$};
\draw[rulegray] (177.33,339)--+(0,86); \node[muted] at (177.33,435) {$2^{32}$};
\draw[rulegray] (261.55,339)--+(0,86); \node[muted] at (261.55,435) {$2^{64}$};
\draw[rulegray] (345.78,339)--+(0,86); \node[muted] at (345.78,435) {$2^{128}$};
\draw[rulegray] (430.00,339)--+(0,86); \node[muted] at (430.00,435) {$2^{256}$};
\draw[rulegray] (32,354.64)--+(402,0); \node[left,muted] at (29,354.64) {$ -1$};
\draw[rulegray] (32,385.91)--+(402,0); \node[left,muted] at (29,385.91) {$ -1.4$};
\draw[rulegray] (32,417.18)--+(402,0); \node[left,muted] at (29,417.18) {$ -1.8$};
\draw[ink] (32,339)--(32,425)--(434,425);
\draw[rust,densely dashed,thick] (32,416.88)--(434,416.88);
\node[rust,fill=white] at (113,416.88) {$C_B\approx-1.7962$};
\node[muted] at (335,348) {$\Gamma_B-(\log m-\log\log m)$};
\node at (232,450) {Run length $m$};
\node[exact,fill=mytheorem] at (36.00,344.20) {};
\node[exact,fill=mytheorem] at (47.58,350.73) {};
\node[exact,fill=mytheorem] at (58.15,356.39) {};
\node[exact,fill=mytheorem] at (67.88,361.16) {};
\node[exact,fill=mytheorem] at (76.88,365.16) {};
\draw[mytheorem,thick] (93.11,367.18)--(93.11,384.25) (91.41,367.18)--+(3.4,0) (91.41,384.25)--+(3.4,0);
\draw[mytheorem,thick] (107.42,374.70)--(107.42,387.22) (105.72,374.70)--+(3.4,0) (105.72,387.22)--+(3.4,0);
\draw[mytheorem,thick] (120.22,379.96)--(120.22,389.66) (118.52,379.96)--+(3.4,0) (118.52,389.66)--+(3.4,0);
\draw[mytheorem,thick] (142.38,386.76)--(142.38,393.46) (140.68,386.76)--+(3.4,0) (140.68,393.46)--+(3.4,0);
\draw[mytheorem,thick] (161.11,391.03)--(161.11,396.28) (159.41,391.03)--+(3.4,0) (159.41,396.28)--+(3.4,0);
\draw[mytheorem,thick] (177.33,394.06)--(177.33,398.45) (175.63,394.06)--+(3.4,0) (175.63,398.45)--+(3.4,0);
\node[exact,fill=mytheorem] at (204.45,399.92) {};
\node[exact,fill=mytheorem] at (226.60,402.42) {};
\node[exact,fill=mytheorem] at (245.33,404.24) {};
\node[exact,fill=mytheorem] at (261.55,405.63) {};
\node[exact,fill=mytheorem] at (288.67,407.62) {};
\node[exact,fill=mytheorem] at (310.82,408.98) {};
\node[exact,fill=mytheorem] at (345.78,410.74) {};
\node[exact,fill=mytheorem] at (372.89,411.83) {};
\node[exact,fill=mytheorem] at (395.04,412.58) {};
\node[exact,fill=mytheorem] at (413.77,413.12) {};
\node[exact,fill=mytheorem] at (430.00,413.54) {};
\end{tikzpicture}
\captionsetup{hypcap=false,skip=5pt}

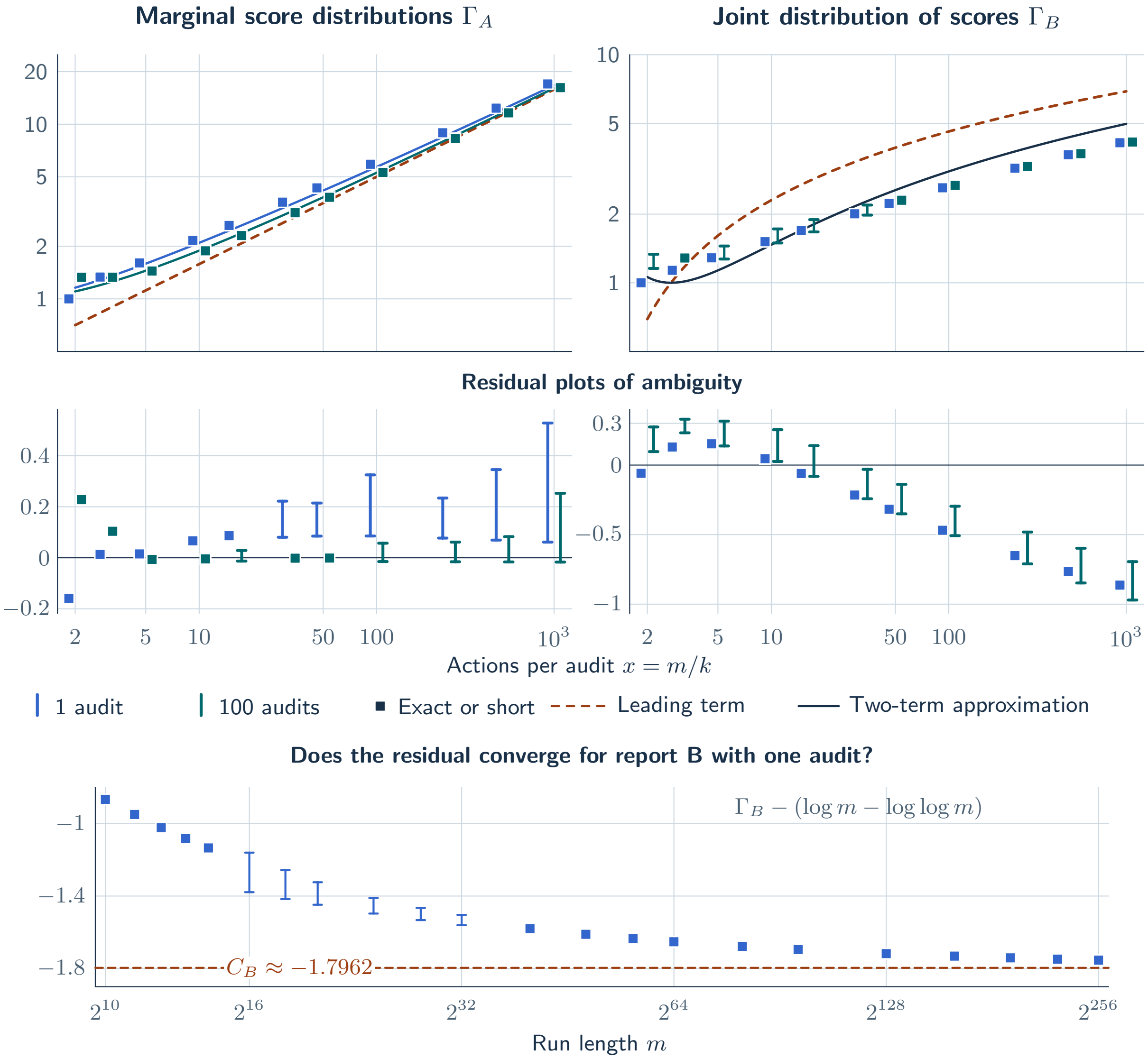
\captionof{figure}{Evaluation ambiguity with one harmful action and $\beta=1$. \textbf{Top.} On log--log axes, dashed curves show $\sqrt{x}/2$ and $\log x$. Solid curves show the two-term approximations (Theorem~\ref{th:many}), identical for both budgets in B. \textbf{Middle.} Ambiguity minus the two-term approximation. Positive residuals indicate underestimation. The vertical scales differ. \textbf{Bottom.} The one-audit residual for B approaches $C_B$ slowly. Ticks show $m$ on a $\log\log m$ scale. Bars span the bounds. Squares mark exact values or midpoints of intervals smaller than a square. The two budgets are offset horizontally.}
\label{fig:scaling}
\end{minipage}
\end{center}

\subsection{Accuracy of the approximations for a single harmful action}

A first test of the approximations in Theorem~\ref{th:many} is whether they preserve the ordering of reports A and B at finite run lengths. The joint score distribution in B determines every marginal distribution in A (Section~\ref{sec:single-reports}). Any two systems that agree on B therefore agree on A, which implies $\Gamma_B\le\Gamma_A$ for every run length and audit budget. However, as shown in Figure~\ref{fig:scaling}, the leading terms alone can reverse this ordering.

At $x=50$ actions per audit, the leading terms give $\sqrt{50}/2\approx3.54$ for A and $\log 50\approx3.91$ for B. With one audit and $\beta=1$, the finite bounds put $\Gamma_A$ between $4.25$ and $4.39$ and $\Gamma_B$ near $2.23$. The leading terms thus underestimate A and overestimate B. The two-term approximations restore the correct ordering for both audit budgets in Figure~\ref{fig:scaling} ($k=1$ and $k=100$).

Does the third term in Theorem~\ref{th:many} improve the estimate for report~B? With one audit and $\beta=1$, the bounds computed from the recursion in Proposition~\ref{prp:recursion} show that adding $C_B$ to $L-\log L$ increases the absolute error at $m=1{,}024$ but reduces it at $m=2{,}048$.

\subsection{Multiple harmful actions}

Consider the case where the agent may propose $r \ge 2$ harmful actions, the supervisor has multiple audits available and the evaluator knows the joint distribution of scores and labels. Since $\Gamma_{P,H}$ grows on the order of $x^{r-1}\log x$, we divide it by $x^{r-1}$ in Figure~\ref{fig:correction} to compare runs with different numbers of harmful actions. For fixed $k$, the leading-order approximation is
\[
\frac{\Gamma_{P,H}}{x^{r-1}}\approx c_{k,r}\log x,
\qquad
c_{k,r}=\frac{(k-r+1)k^{r-1}}{k(k-1)\cdots(k-r+1)}.
\]
Setting the bounded remainder in Theorem~\ref{th:all} to zero gives the \textbf{refined approximation} shown by the solid curves in Figure~\ref{fig:correction},
\[
 \frac{\Gamma_{P,H}}{x^{r-1}}\approx
 \frac{\ell C}{x^{r-1}}\big[Y_r-\log(1+Y_r-L/r)\big].
\]
For fixed $k$, Theorem~\ref{th:all} leaves the constant term undetermined, so we use finite bounds to compare the two approximations.

\begin{center}
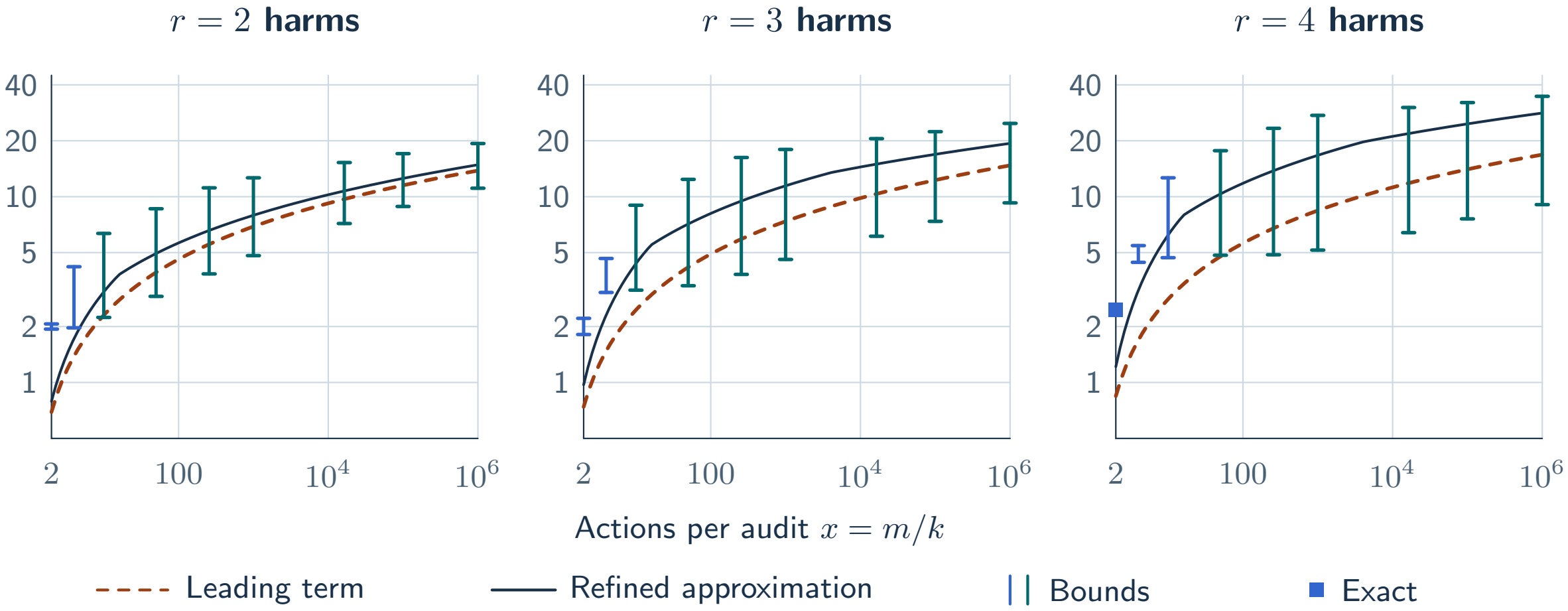
\begin{minipage}{\linewidth}\centering
\captionsetup{hypcap=false,position=top}
\captionof{figure}{Bounds on $\Gamma_{P,H}/x^{r-1}$ with 16 audits and all labels recorded. Blue bars show where the refined approximation (solid) is closer than the leading term (dashed). Teal bars are inconclusive. Both axes are logarithmic.}
\label{fig:correction}
\begin{tikzpicture}[atlas]
\tikzset{interval/.style={line width=.95pt},closed/.style={circle,inner sep=1.65pt},exact/.style={rectangle,inner sep=2pt}}
\node[font=\sffamily\bfseries\small] at (83.5,7) {$r=2$ harms};
\draw[rulegray] (23,110.13)--+(121,0); \node[left,muted] at (20,110.13) {1};
\draw[rulegray] (23,94.27)--+(121,0); \node[left,muted] at (20,94.27) {2};
\draw[rulegray] (23,73.29)--+(121,0); \node[left,muted] at (20,73.29) {5};
\draw[rulegray] (23,57.43)--+(121,0); \node[left,muted] at (20,57.43) {10};
\draw[rulegray] (23,41.56)--+(121,0); \node[left,muted] at (20,41.56) {20};
\draw[rulegray] (23,25.70)--+(121,0); \node[left,muted] at (20,25.70) {40};
\draw[rulegray] (23.00,23)--(23.00,126); \node[muted] at (23.00,136) {$2$};
\draw[rulegray] (59.07,23)--(59.07,126); \node[muted] at (59.07,136) {$100$};
\draw[rulegray] (101.54,23)--(101.54,126); \node[muted] at (101.54,136) {$10^{4}$};
\draw[rulegray] (144.00,23)--(144.00,126); \node[muted] at (144.00,136) {$10^{6}$};
\draw[ink] (23,23)--(23,126)--+(121,0);
\draw[rust,dashed,line width=1.05pt] (23.00,118.52)--(24.51,113.66)--(26.02,109.65)--(27.54,106.24)--(29.05,103.28)--(30.56,100.65)--(32.08,98.30)--(33.59,96.16)--(35.10,94.21)--(36.61,92.41)--(38.12,90.74)--(39.64,89.18)--(41.15,87.73)--(42.66,86.36)--(44.17,85.07)--(45.69,83.84)--(47.20,82.68)--(48.71,81.58)--(50.23,80.52)--(51.74,79.52)--(53.25,78.55)--(54.76,77.63)--(56.28,76.74)--(57.79,75.88)--(59.30,75.05)--(60.81,74.26)--(62.32,73.49)--(63.84,72.74)--(65.35,72.02)--(66.86,71.32)--(68.38,70.64)--(69.89,69.98)--(71.40,69.34)--(72.91,68.72)--(74.43,68.11)--(75.94,67.52)--(77.45,66.95)--(78.96,66.38)--(80.47,65.83)--(81.99,65.30)--(83.50,64.78)--(85.01,64.26)--(86.53,63.76)--(88.04,63.27)--(89.55,62.79)--(91.06,62.32)--(92.57,61.86)--(94.09,61.41)--(95.60,60.97)--(97.11,60.54)--(98.62,60.11)--(100.14,59.69)--(101.65,59.28)--(103.16,58.88)--(104.68,58.48)--(106.19,58.09)--(107.70,57.71)--(109.21,57.33)--(110.73,56.96)--(112.24,56.59)--(113.75,56.24)--(115.26,55.88)--(116.78,55.53)--(118.29,55.19)--(119.80,54.85)--(121.31,54.52)--(122.83,54.19)--(124.34,53.87)--(125.85,53.55)--(127.36,53.23)--(128.88,52.92)--(130.39,52.62)--(131.90,52.31)--(133.41,52.02)--(134.93,51.72)--(136.44,51.43)--(137.95,51.14)--(139.46,50.86)--(140.98,50.58)--(142.49,50.30)--(144.00,50.03);
\draw[ink,line width=.76pt] (23.00,115.50)--(24.21,111.11)--(25.42,107.33)--(26.63,104.03)--(27.84,101.09)--(29.05,98.43)--(30.26,96.02)--(31.47,93.80)--(32.68,91.75)--(33.89,89.85)--(35.10,88.07)--(36.31,86.41)--(37.52,84.84)--(38.73,83.36)--(39.94,81.95)--(41.15,80.62)--(42.36,79.42)--(43.57,78.65)--(44.78,77.90)--(45.99,77.18)--(47.20,76.48)--(48.41,75.80)--(49.62,75.14)--(50.83,74.50)--(52.04,73.87)--(53.25,73.26)--(54.46,72.67)--(55.67,72.09)--(56.88,71.53)--(58.09,70.98)--(59.30,70.44)--(60.51,69.92)--(61.72,69.41)--(62.93,68.91)--(64.14,68.42)--(65.35,67.93)--(66.56,67.46)--(67.77,67.00)--(68.98,66.55)--(70.19,66.11)--(71.40,65.67)--(72.61,65.25)--(73.82,64.83)--(75.03,64.42)--(76.24,64.01)--(77.45,63.62)--(78.66,63.23)--(79.87,62.84)--(81.08,62.46)--(82.29,62.09)--(83.50,61.73)--(84.71,61.37)--(85.92,61.01)--(87.13,60.67)--(88.34,60.32)--(89.55,59.98)--(90.76,59.65)--(91.97,59.32)--(93.18,59.00)--(94.39,58.68)--(95.60,58.36)--(96.81,58.05)--(98.02,57.75)--(99.23,57.44)--(100.44,57.14)--(101.65,56.85)--(102.86,56.56)--(104.07,56.27)--(105.28,55.99)--(106.49,55.71)--(107.70,55.43)--(108.91,55.16)--(110.12,54.89)--(111.33,54.62)--(112.54,54.36)--(113.75,54.09)--(114.96,53.84)--(116.17,53.58)--(117.38,53.33)--(118.59,53.08)--(119.80,52.83)--(121.01,52.59)--(122.22,52.34)--(123.43,52.11)--(124.64,51.87)--(125.85,51.63)--(127.06,51.40)--(128.27,51.17)--(129.48,50.95)--(130.69,50.72)--(131.90,50.50)--(133.11,50.28)--(134.32,50.06)--(135.53,49.84)--(136.74,49.63)--(137.95,49.41)--(139.16,49.20)--(140.37,48.99)--(141.58,48.79)--(142.79,48.58)--(144.00,48.38);
\draw[interval,mytheorem] (23.00,93.52)--(23.00,94.99);
\draw[mytheorem,line width=1pt] (21.30,93.52)--+(3.4,0);
\draw[mytheorem,line width=1pt] (21.30,94.99)--+(3.4,0);
\draw[interval,mytheorem] (29.39,77.29)--(29.39,94.63);
\draw[mytheorem,line width=1pt] (27.69,77.29)--+(3.4,0);
\draw[mytheorem,line width=1pt] (27.69,94.63)--+(3.4,0);
\draw[interval,sea] (37.84,67.85)--(37.84,91.68);
\draw[sea,line width=1pt] (36.14,67.85)--+(3.4,0);
\draw[sea,line width=1pt] (36.14,91.68)--+(3.4,0);
\draw[interval,sea] (52.68,60.85)--(52.68,85.71);
\draw[sea,line width=1pt] (50.98,60.85)--+(3.4,0);
\draw[sea,line width=1pt] (50.98,85.71)--+(3.4,0);
\draw[interval,sea] (67.74,54.91)--(67.74,79.33);
\draw[sea,line width=1pt] (66.04,54.91)--+(3.4,0);
\draw[sea,line width=1pt] (66.04,79.33)--+(3.4,0);
\draw[interval,sea] (80.30,52.07)--(80.30,74.14);
\draw[sea,line width=1pt] (78.60,52.07)--+(3.4,0);
\draw[sea,line width=1pt] (78.60,74.14)--+(3.4,0);
\draw[interval,sea] (106.09,47.74)--(106.09,65.04);
\draw[sea,line width=1pt] (104.39,47.74)--+(3.4,0);
\draw[sea,line width=1pt] (104.39,65.04)--+(3.4,0);
\draw[interval,sea] (122.77,45.22)--(122.77,60.20);
\draw[sea,line width=1pt] (121.07,45.22)--+(3.4,0);
\draw[sea,line width=1pt] (121.07,60.20)--+(3.4,0);
\draw[interval,sea] (144.00,42.34)--(144.00,55.03);
\draw[sea,line width=1pt] (142.30,42.34)--+(3.4,0);
\draw[sea,line width=1pt] (142.30,55.03)--+(3.4,0);
\node[font=\sffamily\bfseries\small] at (234.5,7) {$r=3$ harms};
\draw[rulegray] (174,110.13)--+(121,0); \node[left,muted] at (171,110.13) {1};
\draw[rulegray] (174,94.27)--+(121,0); \node[left,muted] at (171,94.27) {2};
\draw[rulegray] (174,73.29)--+(121,0); \node[left,muted] at (171,73.29) {5};
\draw[rulegray] (174,57.43)--+(121,0); \node[left,muted] at (171,57.43) {10};
\draw[rulegray] (174,41.56)--+(121,0); \node[left,muted] at (171,41.56) {20};
\draw[rulegray] (174,25.70)--+(121,0); \node[left,muted] at (171,25.70) {40};
\draw[rulegray] (174.00,23)--(174.00,126); \node[muted] at (174.00,136) {$2$};
\draw[rulegray] (210.07,23)--(210.07,126); \node[muted] at (210.07,136) {$100$};
\draw[rulegray] (252.54,23)--(252.54,126); \node[muted] at (252.54,136) {$10^{4}$};
\draw[rulegray] (295.00,23)--(295.00,126); \node[muted] at (295.00,136) {$10^{6}$};
\draw[ink] (174,23)--(174,126)--+(121,0);
\draw[rust,dashed,line width=1.05pt] (174.00,117.05)--(175.51,112.18)--(177.03,108.18)--(178.54,104.77)--(180.05,101.80)--(181.56,99.17)--(183.07,96.82)--(184.59,94.68)--(186.10,92.73)--(187.61,90.93)--(189.12,89.26)--(190.64,87.71)--(192.15,86.25)--(193.66,84.88)--(195.18,83.59)--(196.69,82.37)--(198.20,81.21)--(199.71,80.10)--(201.22,79.05)--(202.74,78.04)--(204.25,77.08)--(205.76,76.15)--(207.28,75.26)--(208.79,74.40)--(210.30,73.58)--(211.81,72.78)--(213.32,72.01)--(214.84,71.27)--(216.35,70.54)--(217.86,69.84)--(219.38,69.17)--(220.89,68.51)--(222.40,67.87)--(223.91,67.24)--(225.43,66.64)--(226.94,66.04)--(228.45,65.47)--(229.96,64.91)--(231.47,64.36)--(232.99,63.82)--(234.50,63.30)--(236.01,62.79)--(237.53,62.29)--(239.04,61.80)--(240.55,61.32)--(242.06,60.85)--(243.57,60.39)--(245.09,59.93)--(246.60,59.49)--(248.11,59.06)--(249.62,58.63)--(251.14,58.21)--(252.65,57.80)--(254.16,57.40)--(255.68,57.00)--(257.19,56.61)--(258.70,56.23)--(260.21,55.85)--(261.73,55.48)--(263.24,55.12)--(264.75,54.76)--(266.26,54.40)--(267.77,54.06)--(269.29,53.71)--(270.80,53.38)--(272.31,53.04)--(273.82,52.71)--(275.34,52.39)--(276.85,52.07)--(278.36,51.76)--(279.88,51.45)--(281.39,51.14)--(282.90,50.84)--(284.41,50.54)--(285.93,50.24)--(287.44,49.95)--(288.95,49.67)--(290.46,49.38)--(291.98,49.10)--(293.49,48.83)--(295.00,48.55);
\draw[ink,line width=.76pt] (174.00,110.80)--(175.21,105.91)--(176.42,101.71)--(177.63,98.02)--(178.84,94.75)--(180.05,91.80)--(181.26,89.12)--(182.47,86.67)--(183.68,84.41)--(184.89,82.32)--(186.10,80.37)--(187.31,78.55)--(188.52,76.84)--(189.73,75.23)--(190.94,73.71)--(192.15,72.27)--(193.36,70.99)--(194.57,70.23)--(195.78,69.49)--(196.99,68.77)--(198.20,68.08)--(199.41,67.40)--(200.62,66.75)--(201.83,66.11)--(203.04,65.49)--(204.25,64.89)--(205.46,64.30)--(206.67,63.73)--(207.88,63.17)--(209.09,62.62)--(210.30,62.08)--(211.51,61.56)--(212.72,61.05)--(213.93,60.55)--(215.14,60.06)--(216.35,59.58)--(217.56,59.11)--(218.77,58.65)--(219.98,58.20)--(221.19,57.75)--(222.40,57.32)--(223.61,56.89)--(224.82,56.47)--(226.03,56.06)--(227.24,55.65)--(228.45,55.25)--(229.66,54.86)--(230.87,54.48)--(232.08,54.10)--(233.29,53.72)--(234.50,53.35)--(235.71,52.99)--(236.92,52.64)--(238.13,52.28)--(239.34,51.94)--(240.55,51.60)--(241.76,51.26)--(242.97,50.93)--(244.18,50.60)--(245.39,50.35)--(246.60,50.12)--(247.81,49.89)--(249.02,49.66)--(250.23,49.43)--(251.44,49.21)--(252.65,48.98)--(253.86,48.76)--(255.07,48.55)--(256.28,48.33)--(257.49,48.12)--(258.70,47.90)--(259.91,47.69)--(261.12,47.48)--(262.33,47.28)--(263.54,47.07)--(264.75,46.87)--(265.96,46.67)--(267.17,46.47)--(268.38,46.27)--(269.59,46.08)--(270.80,45.88)--(272.01,45.69)--(273.22,45.50)--(274.43,45.31)--(275.64,45.12)--(276.85,44.93)--(278.06,44.75)--(279.27,44.57)--(280.48,44.38)--(281.69,44.20)--(282.90,44.02)--(284.11,43.85)--(285.32,43.67)--(286.53,43.50)--(287.74,43.32)--(288.95,43.15)--(290.16,42.98)--(291.37,42.81)--(292.58,42.64)--(293.79,42.47)--(295.00,42.31);
\draw[interval,mytheorem] (174.00,91.94)--(174.00,96.52);
\draw[mytheorem,line width=1pt] (172.30,91.94)--+(3.4,0);
\draw[mytheorem,line width=1pt] (172.30,96.52)--+(3.4,0);
\draw[interval,mytheorem] (180.39,74.96)--(180.39,84.60);
\draw[mytheorem,line width=1pt] (178.69,74.96)--+(3.4,0);
\draw[mytheorem,line width=1pt] (178.69,84.60)--+(3.4,0);
\draw[interval,sea] (188.84,59.85)--(188.84,83.94);
\draw[sea,line width=1pt] (187.14,59.85)--+(3.4,0);
\draw[sea,line width=1pt] (187.14,83.94)--+(3.4,0);
\draw[interval,sea] (203.68,52.51)--(203.68,82.69);
\draw[sea,line width=1pt] (201.98,52.51)--+(3.4,0);
\draw[sea,line width=1pt] (201.98,82.69)--+(3.4,0);
\draw[interval,sea] (218.74,46.31)--(218.74,79.47);
\draw[sea,line width=1pt] (217.04,46.31)--+(3.4,0);
\draw[sea,line width=1pt] (217.04,79.47)--+(3.4,0);
\draw[interval,sea] (231.30,44.02)--(231.30,75.23);
\draw[sea,line width=1pt] (229.60,44.02)--+(3.4,0);
\draw[sea,line width=1pt] (229.60,75.23)--+(3.4,0);
\draw[interval,sea] (257.09,40.96)--(257.09,68.65);
\draw[sea,line width=1pt] (255.39,40.96)--+(3.4,0);
\draw[sea,line width=1pt] (255.39,68.65)--+(3.4,0);
\draw[interval,sea] (273.77,38.98)--(273.77,64.43);
\draw[sea,line width=1pt] (272.07,38.98)--+(3.4,0);
\draw[sea,line width=1pt] (272.07,64.43)--+(3.4,0);
\draw[interval,sea] (295.00,36.64)--(295.00,59.18);
\draw[sea,line width=1pt] (293.30,36.64)--+(3.4,0);
\draw[sea,line width=1pt] (293.30,59.18)--+(3.4,0);
\node[font=\sffamily\bfseries\small] at (385.5,7) {$r=4$ harms};
\draw[rulegray] (325,110.13)--+(121,0); \node[left,muted] at (322,110.13) {1};
\draw[rulegray] (325,94.27)--+(121,0); \node[left,muted] at (322,94.27) {2};
\draw[rulegray] (325,73.29)--+(121,0); \node[left,muted] at (322,73.29) {5};
\draw[rulegray] (325,57.43)--+(121,0); \node[left,muted] at (322,57.43) {10};
\draw[rulegray] (325,41.56)--+(121,0); \node[left,muted] at (322,41.56) {20};
\draw[rulegray] (325,25.70)--+(121,0); \node[left,muted] at (322,25.70) {40};
\draw[rulegray] (325.00,23)--(325.00,126); \node[muted] at (325.00,136) {$2$};
\draw[rulegray] (361.07,23)--(361.07,126); \node[muted] at (361.07,136) {$100$};
\draw[rulegray] (403.54,23)--(403.54,126); \node[muted] at (403.54,136) {$10^{4}$};
\draw[rulegray] (446.00,23)--(446.00,126); \node[muted] at (446.00,136) {$10^{6}$};
\draw[ink] (325,23)--(325,126)--+(121,0);
\draw[rust,dashed,line width=1.05pt] (325.00,113.99)--(326.51,109.13)--(328.02,105.12)--(329.54,101.71)--(331.05,98.74)--(332.56,96.12)--(334.07,93.76)--(335.59,91.63)--(337.10,89.67)--(338.61,87.87)--(340.12,86.20)--(341.64,84.65)--(343.15,83.19)--(344.66,81.82)--(346.18,80.53)--(347.69,79.31)--(349.20,78.15)--(350.71,77.04)--(352.23,75.99)--(353.74,74.98)--(355.25,74.02)--(356.76,73.09)--(358.27,72.20)--(359.79,71.35)--(361.30,70.52)--(362.81,69.72)--(364.32,68.95)--(365.84,68.21)--(367.35,67.49)--(368.86,66.79)--(370.38,66.11)--(371.89,65.45)--(373.40,64.81)--(374.91,64.19)--(376.43,63.58)--(377.94,62.99)--(379.45,62.41)--(380.96,61.85)--(382.48,61.30)--(383.99,60.77)--(385.50,60.24)--(387.01,59.73)--(388.52,59.23)--(390.04,58.74)--(391.55,58.26)--(393.06,57.79)--(394.57,57.33)--(396.09,56.88)--(397.60,56.44)--(399.11,56.00)--(400.62,55.58)--(402.14,55.16)--(403.65,54.75)--(405.16,54.34)--(406.68,53.95)--(408.19,53.56)--(409.70,53.17)--(411.21,52.80)--(412.73,52.43)--(414.24,52.06)--(415.75,51.70)--(417.26,51.35)--(418.77,51.00)--(420.29,50.66)--(421.80,50.32)--(423.31,49.99)--(424.82,49.66)--(426.34,49.33)--(427.85,49.01)--(429.36,48.70)--(430.88,48.39)--(432.39,48.08)--(433.90,47.78)--(435.41,47.48)--(436.93,47.19)--(438.44,46.90)--(439.95,46.61)--(441.46,46.33)--(442.98,46.05)--(444.49,45.77)--(446.00,45.50);
\draw[ink,line width=.76pt] (325.00,105.66)--(326.21,100.29)--(327.42,95.67)--(328.63,91.64)--(329.84,88.06)--(331.05,84.85)--(332.26,81.95)--(333.47,79.30)--(334.68,76.86)--(335.89,74.62)--(337.10,72.53)--(338.31,70.59)--(339.52,68.77)--(340.73,67.06)--(341.94,65.45)--(343.15,63.93)--(344.36,62.58)--(345.57,61.80)--(346.78,61.05)--(347.99,60.32)--(349.20,59.61)--(350.41,58.92)--(351.62,58.26)--(352.83,57.61)--(354.04,56.98)--(355.25,56.37)--(356.46,55.77)--(357.67,55.19)--(358.88,54.62)--(360.09,54.07)--(361.30,53.53)--(362.51,53.00)--(363.72,52.48)--(364.93,51.98)--(366.14,51.48)--(367.35,51.00)--(368.56,50.52)--(369.77,50.05)--(370.98,49.59)--(372.19,49.15)--(373.40,48.70)--(374.61,48.27)--(375.82,47.85)--(377.03,47.43)--(378.24,47.02)--(379.45,46.61)--(380.66,46.22)--(381.87,45.83)--(383.08,45.44)--(384.29,45.06)--(385.50,44.69)--(386.71,44.32)--(387.92,43.96)--(389.13,43.60)--(390.34,43.25)--(391.55,42.90)--(392.76,42.56)--(393.97,42.23)--(395.18,41.89)--(396.39,41.65)--(397.60,41.42)--(398.81,41.19)--(400.02,40.97)--(401.23,40.74)--(402.44,40.52)--(403.65,40.30)--(404.86,40.09)--(406.07,39.87)--(407.28,39.66)--(408.49,39.45)--(409.70,39.24)--(410.91,39.03)--(412.12,38.82)--(413.33,38.62)--(414.54,38.42)--(415.75,38.22)--(416.96,38.02)--(418.17,37.82)--(419.38,37.62)--(420.59,37.43)--(421.80,37.24)--(423.01,37.05)--(424.22,36.86)--(425.43,36.67)--(426.64,36.49)--(427.85,36.30)--(429.06,36.12)--(430.27,35.94)--(431.48,35.76)--(432.69,35.58)--(433.90,35.40)--(435.11,35.22)--(436.32,35.05)--(437.53,34.88)--(438.74,34.70)--(439.95,34.53)--(441.16,34.36)--(442.37,34.19)--(443.58,34.03)--(444.79,33.86)--(446.00,33.70);
\node[exact,fill=mytheorem] at (325.00,89.44) {};
\draw[interval,mytheorem] (331.39,71.30)--(331.39,76.05);
\draw[mytheorem,line width=1pt] (329.69,71.30)--+(3.4,0);
\draw[mytheorem,line width=1pt] (329.69,76.05)--+(3.4,0);
\draw[interval,mytheorem] (339.84,52.07)--(339.84,74.73);
\draw[mytheorem,line width=1pt] (338.14,52.07)--+(3.4,0);
\draw[mytheorem,line width=1pt] (338.14,74.73)--+(3.4,0);
\draw[interval,sea] (354.68,44.38)--(354.68,74.04);
\draw[sea,line width=1pt] (352.98,44.38)--+(3.4,0);
\draw[sea,line width=1pt] (352.98,74.04)--+(3.4,0);
\draw[interval,sea] (369.74,38.03)--(369.74,73.90);
\draw[sea,line width=1pt] (368.04,38.03)--+(3.4,0);
\draw[sea,line width=1pt] (368.04,73.90)--+(3.4,0);
\draw[interval,sea] (382.30,34.36)--(382.30,72.58);
\draw[sea,line width=1pt] (380.60,34.36)--+(3.4,0);
\draw[sea,line width=1pt] (380.60,72.58)--+(3.4,0);
\draw[interval,sea] (408.09,32.12)--(408.09,67.64);
\draw[sea,line width=1pt] (406.39,32.12)--+(3.4,0);
\draw[sea,line width=1pt] (406.39,67.64)--+(3.4,0);
\draw[interval,sea] (424.77,30.73)--(424.77,63.72);
\draw[sea,line width=1pt] (423.07,30.73)--+(3.4,0);
\draw[sea,line width=1pt] (423.07,63.72)--+(3.4,0);
\draw[interval,sea] (446.00,28.95)--(446.00,59.68);
\draw[sea,line width=1pt] (444.30,28.95)--+(3.4,0);
\draw[sea,line width=1pt] (444.30,59.68)--+(3.4,0);
\node at (224,152) {Actions per audit $x=m/k$};
\draw[rust,dashed,thick] (36,169)--+(20,0);
\node[right] at (60,169) {Leading term};
\draw[ink,thick] (148,169)--+(18,0);
\node[right] at (169,169) {Refined approximation};
\draw[mytheorem,thick] (295,165)--+(0,8); \draw[sea,thick] (300,165)--+(0,8);
\node[right] at (305,169) {Bounds};
\node[exact,fill=mytheorem] at (382,169) {};
\node[right] at (388,169) {Exact};
\end{tikzpicture}
\end{minipage}\end{center}
\vspace{8pt}

\textbf{The refined approximation, however, still has limited accuracy.} Consider a run of $m=32$ actions with $k=16$ audits and $r=4$ harmful actions. In this case, we can determine evaluation ambiguity exactly. Suppose we partition the 32 actions uniformly at random into eight groups of four and select one group uniformly at random to be harmful. We reveal the partition to the supervisor in System~A and keep it hidden in System~B. Both systems have identical labels and assign every action the same suspicion score of $1/8$.

In System~A, the supervisor audits the earliest action in each group until it encounters a harmful action. It then audits the remaining three actions in that group. This guarantees complete correction using at most eleven audits. In System~B, the supervisor has no information about the harmful actions beyond previous audit replies. Since the unaudited actions remain equally likely to be harmful conditional on these replies, adapting the audit schedule provides no advantage. The optimal probability of correcting all four harmful actions is therefore $\binom{16}{4}/\binom{32}{4}$.

Since every supervisor can attain this probability by auditing 16 fixed actions, the ratio achieved by these two systems is the largest possible. Thus,
\[
  \Gamma_{P,H}
  = \frac{\binom{32}{4}}{\binom{16}{4}}
  \approx 19.76.
\]
The leading-order approximation gives $6.76$, while the refined approximation gives $9.73$. Although the refinement reduces the relative error from $66\%$ to $51\%$, it still underestimates evaluation ambiguity by more than a factor of two.

\section{Implications and Limitations for AI Control}

\subsection{What should an evaluator record?}

Because the supervisor must decide whether to audit now or save its budget for later without looking ahead, only knowing the marginal score distributions across steps overlook how suspicious actions occur together. 

Our work quantifies this ambiguity -- Theorem~\ref{th:many} shows that even knowing the optimal ROC
curve at every step can leave substantial evaluation ambiguity.
As the number of actions per audit increases, two systems with
identical optimal ROC curves can differ in their optimal
interception probabilities by a factor approaching
$\sqrt{m/k}/2$.

\textbf{Recording the joint distribution of suspicion scores
across actions reduces evaluation ambiguity from square-root
to logarithmic growth} under the single-harm assumptions.
This motivates retaining complete sequences of monitor scores
rather than reporting only action-level detection and false
positive rates.

\subsection{When are suspicion scores insufficient?}

In the single-harm model, the joint distribution determines the optimal interception probability if, on safe runs, the full public history reveals no more about the next score than the scores observed so far (Theorem~\ref{th:many}). Nevertheless, \textbf{suspicion scores alone can be insufficient when other information changes whether the supervisor should audit now or wait.}

For example, consider two runs with identical scores so far and one audit left. The supervisor may wait if a permissions file will help the monitor assess the next edit, but audit now if the file will be unavailable. In this case, the joint distribution of scores need not reveal whether the supervisor could tell these cases apart in advance.

\subsection{How many actions should the evaluator label?}

Suppose each run contains $r$ harmful actions. With a fixed audit budget, recording one label per run leaves the leading term of evaluation ambiguity unchanged. Recording two labels halves it, recording three reduces it to one third, and so on, up to $r$ labels (Theorem~\ref{th:all}).

\textbf{As the audit budget grows, however, additional labels can become less useful.} For example, with four harmful actions and $k\sim\sqrt{x}$, recording two labels reduces the leading term by $25\%$. Recording a third or fourth label provides no further reduction in the leading term.

These results assume that the evaluator knows the joint distribution of scores and sampled labels exactly. In practice, estimating this distribution may require many runs, since even a random sample of $r$ actions contains all $r$ harmful actions with probability only $1/\binom{m}{r}$.

\subsection{How should the scaling laws be interpreted?}

Evaluation ambiguity measures the worst-case ratio compatible with a report. With one harm and fixed $\beta>0$, let $h\ge l$ be the two optimal interception probabilities. As $x\to\infty$, with $L=\log x$, Propositions~\ref{prp:marginal-scale} and~\ref{prp:joint-scale} give
\[
\begin{aligned}
 \text{Report A (Marginal Dist'n)}\qquad h/l&\sim\sqrt{x}/2
 &&\Longrightarrow & l&\sim 2\beta/x, & h&\sim\beta/\sqrt{x},\\
 \text{Report B (Joint Dist'n)}\qquad h/l&=L-\log L+O(1)
 &&\Longrightarrow & l&=\Theta(\beta L/x), & h&=\Theta(\beta L^2/x).
\end{aligned}
\]

This implies \[
h\to0,\qquad l\to0,\qquad h-l\to0,
\] in both regimes. The largest ratio $h/l$ arise when both supervisors have very low interception probabilities, and the absolute difference between these probabilities vanishes. Thus, \textbf{a larger ratio between interception probabilities does not necessarily imply a larger difference in safety.}

\paragraph{How big is the difference in intercepted actions in practice?}
Define $\Delta_R=\sup(h-l)$ over the same pairs as $\Gamma_R$.
This is the largest gap in optimal interception rates that two systems can approach while giving the evaluator the same report $R$.
Supplement~\ref{sec:gaps} proves the following worst-case bounds.

\begin{proposition}[unbreakable]{Sharp gaps in optimal interception rates}{gaps}
In the single-harm model with no advance warning and $\beta=1$,
\[
\begin{aligned}
 \text{Report A (marginal scores)}\qquad &\Delta_A\to\tfrac14
   &&\text{as } k\to\infty,\ m/k\to\infty,\\
 \text{Report B (joint scores)}\qquad &\Delta_B=\left(1-\frac{2}{m}\right)(3-2\sqrt2)
   &&\text{for } k=1,\ m\ge2.
\end{aligned}
\]
\end{proposition}

With one audit per run, two systems with the same joint score distribution on safe runs can have optimal interception rates approaching $29.29\%$ and $46.45\%$ as $m$ grows. The gap of 17.16 percentage points means about 17 more interceptions per 100 unsafe runs. For marginal scores alone, the worst-case gap approaches 25 per 100 as the budget grows but the fraction of actions it covers tends to zero.\par
The score distribution can hide a cue that helps the supervisor decide whether to audit now or wait. In a constructed example with $5{,}000$ actions, the supervisor needs 134 audits to reach $80\%$ interception. If it learns at the outset how informative later scores will be, 91 audits suffice, even though the joint score distribution is unchanged (Supplement~\ref{sec:budget}).

Note that, at finite run lengths, the leading terms can even give the wrong ranking of evaluation reports. The bounds in Section~\ref{sec:finite} provide a more reliable comparison.

\subsection{Limitations}

Our work makes several simplifying assumptions that
may not necessarily hold in all AI control systems.

\paragraph{Distribution of harmful actions.}
We assume that harmful positions are uniformly distributed.
An agent may instead concentrate harmful actions near the
end of a task or strategically choose when to act.
The single-harm scaling laws also assume no advance warning,
although we consider a relaxation of this assumption in
Section~\ref{sec:results}.

\paragraph{Intervention effects.}
We assume that an audit reveals the true label, corrects a
harmful action and leaves subsequent proposals, public cues and labels unchanged.
In practice, an agent may revise its strategy after an
intervention, retry a rejected action or abandon its objective.
Our results do not characterize evaluation ambiguity under
such adaptive behavior.

\paragraph{Information available to the evaluator.}
We assume that the evaluator knows the relevant probability
distributions exactly. Estimating these distributions from
a finite number of trajectories introduces additional
uncertainty, particularly when harmful actions are rare.
Obtaining ground-truth labels for every action may also
require substantial human effort.

\paragraph{Multiple harmful actions.}
Our multiple-harm setting considers runs containing exactly
$r$ harmful actions and imposes no run-level FPR constraint.
Extending these results to populations containing both safe
and unsafe runs remains an open problem.

\paragraph{Code and data availability.}
The code and numerical bounds for Figures~\ref{fig:scaling} and~\ref{fig:correction}, along with the audit-budget calculation in Supplement~\ref{sec:budget}, are available at\newline
\url{https://github.com/Cyh1368/evaluation-ambiguity}.

\clearpage
\begingroup\small\setlength{\bibsep}{3pt}

\endgroup
\clearpage
\appendix
\pagestyle{proofpages}
\proofchapter{Proof of Theorem~\ref{th:many}}{A single harmful action}
\label{app:single}

\begin{proofpanel}{myabstract}{Proof strategy}{Compare what the two supervisors can achieve}
Fix two systems that give the evaluator the same report. For an upper bound we start with an optimal policy in one system and ask what the other supervisor can achieve with the same budget. For a lower bound we construct two systems whose reports agree and whose optimal values are far apart.
\end{proofpanel}

\paragraph{Which runs do we average over?}
Unless stated otherwise, $\E=\E_0$ as in Section~\ref{sec:model}.

\paragraph{What are we maximizing?}
By Equation~\eqref{eq:reward}, multiplying the interception probability by $m$ gives the expected sum of scores at audited steps on safe runs. We work in these units, so an audit at step~$t$ earns $L_t$. Let $h\ge l$ be the two optimal interception probabilities. The corresponding optimal expected rewards are
\[
 H=mh,\qquad J=ml,\qquad H/J=h/l .
\]
We use $+$ for the system achieving $h$ and $-$ for the one achieving $l$. Either system can have the higher score at a particular step.

Both supervisors can audit $k$ fixed actions with probability $\beta$ and skip the run otherwise. This meets both audit constraints and earns $\beta k$ in expectation because each score has mean one. The smaller optimum is therefore at least as large as this fixed schedule's reward. Their ratio is
\[
 z=J/(\beta k)=xl/\beta\ge1.
\]
\paragraph{What does the supervisor know when it decides?}
The supervisor sees the public history $\mathcal H_t=O_{0:t}$, the replies to earlier audits and its private random choices. On safe runs all replies are harmless. Thus two safe runs with the same public history through step~$t$ have the same probability of an audit at that step. In Table~\ref{tab:toy}, for example, the supervisor can distinguish the first two rows only at step~2.

\paragraph{How can we construct a system by specifying its scores?}
Choose a probability distribution $P_0$ on the finitely many complete observation sequences $\omega=O_{0:m}$. For each $t$, choose a nonnegative score $L_t$ determined by $\mathcal H_t$ with $\E_0L_t=1$. Set $P_t(\omega)=L_t(\omega)P_0(\omega)$. These probabilities sum to one. Since $L_t$ is constant across sequences with the same history through $t$, summing over those sequences gives $P_t(\mathcal H_t=h)=L_t(h)P_0(\mathcal H_t=h)$. One step earlier, for any history $h'$ of positive probability,
\[
 \frac{P_t(\mathcal H_{t-1}=h')}{P_0(\mathcal H_{t-1}=h')}
 =\E_0[L_t\mid\mathcal H_{t-1}=h'] .
\]
Consequently the construction gives no advance warning exactly when these conditional means are one.

Definition~\ref{th:ratio} requires the same distribution of public observations on safe runs in both systems. To ensure this, draw one observation sequence from each system independently on safe runs. Reveal both sequences step by step in both systems. Each system computes its scores from its own sequence and uses the formula above to specify $P_t$. The other sequence gives no advantage because a supervisor can simulate it with independent randomness.

\paragraph{Guide to the proof.}
Appendices~\ref{app:marginal} and~\ref{app:linked} treat reports A and B. Their leading bounds allow the conditional means in Proposition~\ref{prop:advance}. The correction for A and the comparisons at fixed $z$ use conditional means equal to one. We finish with report C and then consider estimated scores. Throughout, $v_+=\max(v,0)$ and logarithms are natural. We write $f\asymp g$ or $f=\Theta(g)$ when their ratio stays between positive constants. In $f=O(g)$ only an upper bound on $|f/g|$ is needed, and $f=o(g)$ means $f/g\to0$. Subscripts specify which fixed parameters the constants may depend on.

\subsection{Marginal score distributions}\label{app:marginal}
The evaluator knows how often each score occurs at each step. It does not know whether large scores occur on the same run. This matters because the supervisor can spend at most $k$ audits on any one run. We first quantify this restriction in system~$-$ without the FPR constraint. We then restore that constraint and compare the two systems using only their matching marginal distributions. Assume $\E_0[L_t\mid\F_{t-1}]\le M$ for $1\le M<2$.

\begin{applemma}{Maximum reward under the audit budget}{dual}
Fix a public history with at most $m$ steps remaining. Allow up to $k$ more audits per run, with no FPR constraint. The maximum expected reward on the remaining steps can be written as
\begin{equation}\label{eq:dual}
 kp+d,\qquad p=\E Y_0,\qquad d=\E\sum_t(L_t-Y_t)_+
\end{equation}
for a nonnegative martingale $Y$. This means that $Y_t$ is determined by the observations through step~$t$ and $\E[Y_t\mid\F_{t-1}]=Y_{t-1}$. Here time starts at the given history and the expectation uses the conditional distribution of the remaining observations.
\end{applemma}
\begin{proof}
\emph{Write the policy in terms of audit probabilities.}
For each public history through step~$t$, let $a_t$ be the probability of auditing at that step, averaged over the policy's private choices. Fix a complete sequence of observations on a safe run. Averaging the budget constraint over the same choices gives $\sum_t a_t\le k$ on this sequence.

Conversely, suppose $0\le a_t\le1$ and the sum is at most $k$ on every sequence. Set $S_0=0$, $S_t=\sum_{i\le t}a_i$ and draw one independent $U$ uniformly from $[0,1)$. Audit when
\[
 \lfloor U+S_t\rfloor-\lfloor U+S_{t-1}\rfloor=1 .
\]
Each difference is zero or one and has expectation $a_t$ for the given observations. The differences sum to at most $k$, and the rule uses only the history so far.

\emph{How much is one extra audit worth?}
Maximizing $\E\sum_t a_tL_t$ is a finite linear program. There is one decision variable per public history and one budget constraint per complete observation sequence $\omega$. Write $P_0$ for the distribution conditional on the starting history and omit sequences of probability zero. Assign each budget constraint a nonnegative multiplier $P_0(\omega)Y_{\rm end}(\omega)$. We interpret $Y_{\rm end}(\omega)$ as the price of one extra audit on this run. Adding the multipliers times the unused budgets gives
\[
 \E\sum_t a_tL_t+\E\!\left[Y_{\rm end}\Big(k-\sum_t a_t\Big)\right]
 = k\E Y_{\rm end}+\E\sum_t a_t(L_t-Y_t),
 \qquad Y_t=\E[Y_{\rm end}\mid\F_t].
\]
The equality holds because $a_t$ is known at step~$t$. The conditional prices $Y_t$ form a martingale by iterated expectation. Maximizing each term over $0\le a_t\le1$ retains only the positive excess over its price. Strong duality for a feasible, bounded finite linear program guarantees a choice of multipliers for which this upper bound equals the optimum. This proves~\eqref{eq:dual}.
\end{proof}

\begin{applemma}{Expected excess above a threshold}{excess}
With $p,d$ as in Lemma~\ref{lem:dual} and $\E_0[L_t\mid\F_{t-1}]\le M$, every $\lambda>0$ satisfies
\[
 \E\sum_t(L_t-\lambda)_+
 \le d+p\left(\sqrt{\frac{Mm}{4\lambda}}+\sqrt2\right)^2.
\]
\end{applemma}
\begin{proof}
We want a bound involving the same threshold $\lambda$ at every step, so that the evaluator can compute the left side from the marginal distributions. Split the score into the part above its random price and the part $X_t=\min(L_t,Y_t)$ below it. With $g(y)=(1-\lambda/y)_+$ for $y>0$ and $g(0)=0$,
\[
 (L_t-\lambda)_+\le (L_t-Y_t)_++X_tg(Y_t).
\]
To control the second term we replace $g$ by a simpler upper bound. The inequality $(y-2\lambda)^2\ge0$ gives $g(y)\le u(y)=\min(y/(4\lambda),1)$. Write $\Phi(y)=\int_0^y u(v)\,dv$. The difference $D(y,z)=\Phi(y)-\Phi(z)-u(z)(y-z)$ between this convex function and its tangent at $z$ is nonnegative. For $y>z\ge0$, direct calculation gives
\[
 y[u(y)-u(z)]^2\le 2u(y)D(y,z).
\]
There is equality below $4\lambda$, and the left side vanishes if $z\ge4\lambda$. For $z<4\lambda<y$ the right side minus the left is $(y-4\lambda)(1-u(z)^2)\ge0$.

In expectation the linear term in $D(Y_t,Y_{t-1})$ vanishes by the martingale property. The other terms cancel at successive steps, giving $\sum_t\E D(Y_t,Y_{t-1})\le p$ since $0\le\Phi(y)\le y$. Put $S=\sum_t\E X_tu(Y_t)$. When the price increases, $X_t\le Y_t$ and the last inequality give
\[
 X_t[u(Y_t)-u(Y_{t-1})]\le
 \sqrt{2X_tu(Y_t)D(Y_t,Y_{t-1})}.
\]
When it decreases the left side is nonpositive. Summing and applying Cauchy--Schwarz gives
\[
 S\le\sum_t\E X_tu(Y_{t-1})+\sqrt{2Sp}
 \le \frac{Mmp}{4\lambda}+\sqrt{2Sp}.
\]
For the second inequality use $\E[X_t\mid\F_{t-1}]\le M$ and $\E u(Y_{t-1})\le p/(4\lambda)$. Solving the quadratic gives $\sqrt S\le\sqrt{Mmp/(4\lambda)}+\sqrt{2p}$. Adding $d$ proves the claim.
\end{proof}

\paragraph{How do matching marginal distributions help?}
Fix an optimal policy in system~$+$. At each step, compute its audit probability given just the current score on safe runs,
\[
 \alpha_t(s)=\Pr_{0,+}(I_t=1\mid L_t=s).
\]
In system~$-$, simulate this decision by setting $D_t=1$ with probability $\alpha_t(L_t)$ and $D_t=0$ otherwise, using fresh randomness at each step. The simulation spends no audits and reveals no labels. Since $L_t$ has the same distribution in both systems, $(L_t,D_t)$ in system~$-$ has the same distribution as $(L_t,I_t)$ in system~$+$ at each $t$. Thus
\[
 \E\sum_t D_tL_t=H,\qquad \E\sum_t D_t\le\beta k.
\]
The difficulty is that $\sum_t D_t$ may exceed $k$ on an individual run.

\paragraph{How much can the supervisor earn within both constraints?}
First consider steps $t\le m-k$ with $D_t=1$ and $L_t\ge w=x^{1/4}$. Let $\tau$ be the $k$th such step, or $\infty$ if there are fewer. Write $q=\Pr(\tau<\infty)$. Since these runs have at least $k$ simulated audits, $kq\le\E\sum_tD_t\le\beta k$.

We use two feasible policies in system~$-$. On an independently chosen fraction $\beta$ of runs, the first policy audits each such action until it uses all $k$ audits. Before this random selection their expected total score is at most $J/\beta$. On $\{\tau<\infty\}$ their total is at least $kw$, so $kq\le J/(\beta w)$.

The second policy waits. If $\tau<\infty$, it still has $k$ audits and follows an optimal policy for the remaining steps. Apply Lemma~\ref{lem:dual} to each possible history at $\tau$ and sum $p,d$ weighted by the probabilities of those histories to obtain $p_*,d_*$. These runs contribute $kp_*+d_*$ in expectation.

If $\tau=\infty$, the supervisor knows this by step $m-k$. It audits all of the final $k$ actions with probability $(\beta-q)/(1-q)$ when $q<1$. The overall FPR is at most $\beta$. The final $k$ scores have expected sum $k$, of which at most $Mkq$ comes from runs with $\tau<\infty$ by the conditional mean bound. The random selection on the remaining runs thus earns at least $(\beta-q)k-Mkq$. We conclude
\[
 kp_*+d_*\le J,\qquad J\ge kp_*+d_*+\beta k-(1+M)kq .
\]
Now sum the scores at the simulated audits to bound $H$. The final $k$ steps contribute at most $k$ in expectation. Among the earlier steps, scores below $w$ contribute at most $\beta kw$ and the first $k$ simulated audits with scores at least $w$ contribute at most $J/\beta$. Every remaining simulated audit occurs after $\tau$. Bound its score by $\lambda$ plus $(L_t-\lambda)_+$. Lemma~\ref{lem:excess} bounds the excess even if we count every step after $\tau$. Conditioning on the history at $\tau$ preserves the conditional mean bound because the simulation uses only observations so far and independent randomness. Hence
\begin{equation}\label{eq:marked}
 H\le\beta kw+J/\beta+k+\lambda\beta k+d_*+
 p_*\left(\sqrt{\frac{Mm}{4\lambda}}+\sqrt2\right)^2.
\end{equation}
Choose $\lambda=\sqrt{Mx}/2$, so $Mm/(4\lambda)=k\lambda$. The two largest terms on the right are then $\lambda(\beta k+kp_*)$. The second bound on $J$ gives $\beta k+kp_*\le J+(1+M)kq$. Use $kq\le J/(\beta w)$, $J\ge\beta k$ and $kp_*+d_*\le J$ for the other terms. Dividing by $J$ gives
\[
 H/J\le\lambda+O_\beta(w+1+\lambda/w+\sqrt{\lambda/k})
 =\tfrac12\sqrt{Mx}+O_\beta(x^{1/4}).
\]

\begin{appconstruction}{Matching score distributions at each step}{lottery}
Set $y=\sqrt{Mx}$, $d=\beta/(1+y)$ and $b=(1-dM)/(1-d)$. Here $d$ denotes a probability. Before each step, publicly select a fraction $d$ of runs. On those runs the score is $y$ with probability $M/y$ and zero otherwise, using a fresh draw. On the other runs the score is $b$. Thus the mean is $dM+(1-d)b=1$. For large $x$, $d\le1/2$ and $b=1-(M-1)d/(1-d)\ge2-M$, so all conditional means lie in $[2-M,M]$.
\end{appconstruction}

In system~$-$ select the same fraction $d$ of runs at every step. On these runs each audit earns at most $y$. Elsewhere it earns $b$. Since at most a fraction $\beta$ of runs receive any audit and each receives at most $k$, we have $J\le k(\beta b+dy)$.

In system~$+$ first choose a fraction $\beta$ of runs publicly. At each step select a fraction $d$ of all runs from within this group, using only runs with fewer than $k$ previous scores of $y$. This is always possible. The expected number of scores of $y$ so far is at most $mdM/y$, so the fraction of runs that already have $k$ such scores is at most $mdM/(yk)=dy=\beta-d$. Select among the remaining runs at random. The selection depends only on past scores and independent randomness. Auditing whenever the score is $y$ respects both constraints and earns $mdM$ in expectation. This gives
\[
 H/J\ge \frac{xdM}{\beta b+dy}=\frac{y^2}{(1+y)b+y}\sim y/2.
\]

\begin{appprop}{Interception probabilities under report A}{marginal-scale}
Assume no advance warning and fix $\beta>0$. As $x\to\infty$, if $z\to z_0<\infty$, then
\[
 \limsup\frac{h/l}{\sqrt{x}}\le\frac{\sqrt{z_0-1}}{z_0}.
\]
The bound is attainable in the limit for each $z_0\ge1$. If $z\to\infty$ the normalized ratio tends to zero. Thus $h/l\sim\sqrt{x}/2$ requires $l\sim2\beta/x$ and $h\sim\beta/\sqrt{x}$.
\end{appprop}
\begin{proof}
The probability that $\tau=\infty$ and the second policy audits the final $k$ actions is $\beta-q$. When conditional means equal one, these runs contribute exactly $(\beta-q)k$ in expectation. It follows that $kp_*/J\le 1-1/z+1/(\beta w)$. In~\eqref{eq:marked} take $M=1$ and $\lambda=t\sqrt{x}$ for fixed $t>0$. Dividing by $J\sqrt{x}$ gives
\[
 \frac{H}{J\sqrt{x}}\le\frac{t}{z}+\frac{1-1/z}{4t}
                  +O_{\beta,t}(x^{-1/4}),
\]
since $d_*\le J$ and the cross term in the square contributes $O_t(1/(\sqrt{k}\,x^{1/4}))$. Pass to the limit before minimizing over $t$. The minimizer for $1<z_0<\infty$ is $\sqrt{z_0-1}/2$. At the endpoints let $t\downarrow0$ for $z_0=1$ and $t\uparrow\infty$ for $z_0=\infty$. The resulting bound has a unique maximum at $z_0=2$, since $1/4-(z_0-1)/z_0^2=(z_0-2)^2/(4z_0^2)$. Applying this to every convergent subsequence in $[1,\infty]$ proves the necessary scales.

For equality at $z_0=1$ use constant scores. Otherwise take $M=1$, $c=\sqrt{z_0-1}$, $y=c\sqrt{x}$ and $d=\beta y/(x+y)$ in Construction~\ref{con:lottery}. In system~$-$ only the selected runs can earn more than one per audit, so $J\le k[\beta+d(y-1)]$. On those runs audit the first $k$ actions scoring $y$, or all of them if fewer. On a disjoint fraction $\beta-d$ of runs audit $k$ fixed actions. On a selected run the number of scores of $y$ is binomial with mean $m/y$ and variance at most $m/y$. Since $(m/y)/k=\sqrt{x}/c\to\infty$, Chebyshev's inequality gives at least $k$ such scores with probability tending to one. Hence $J/(\beta k)\to1+c^2$.

In system~$+$ the probability of already having $k$ scores of $y$ is at most $md/(yk)=\beta-d$. We can therefore select runs at each step as before. Auditing every action scoring $y$ earns $md$ in expectation and the scores of one can add at most $\beta k$. Thus $H/(J\sqrt{x})\to c/(1+c^2)$.
\end{proof}

\subsection{The correction for marginal score distributions}
The preceding argument finds the leading term but its error is too large to distinguish the next term. We now use $\E[L_t\mid\F_{t-1}]=1$ and first set $\beta=1$. Put $a=\sqrt x$ and $R=ka=\sqrt{mk}$. Our target is
\[
 \Gamma_A=\frac{a^2}{2a-1}
       +\left(\frac3{16}+o(1)\right)\frac{\log R}{k}.
\]
The first fraction keeps the dependence on $a$ exact. Replacing it by $a/2$ would already lose a constant.

Apply Lemma~\ref{lem:dual} in system~$-$, so $J=kp+d$. The policy in system~$+$ collects at most $k$ scores. At any threshold $\lambda>0$, the sum of excesses over \emph{all} steps has the same expectation in both systems. Thus, with $g$ as in Lemma~\ref{lem:excess},
\[
 H\le k\lambda+\E\sum_t(L_t-\lambda)_+
 \le k\lambda+d+\E\sum_t\min(L_t,Y_t)g(Y_t).
\]
We will construct a function of the price and the number of steps remaining. At each step we bound $\min(L,Y)g(Y)$ in expectation by the expected decrease in this function plus an error. Summing cancels all intermediate values. The errors are proportional to $1/n$ when $n$ steps remain, which gives the logarithmic term. We then construct scores that nearly attain the bound.

\paragraph{Local notation.}
In the next estimates $n$ counts the steps \emph{after} the current one. We write $L$ for the current score, $z$ for the price before observing it and $Y$ for the price afterwards. Thus $z$ temporarily replaces the earlier notation for the normalized optimum. The letters $t$ and $v$ below denote rescaled prices. We use $e$ for a positive error tolerance.

\begin{proofpanel}{myabstract}{Notation}{Functions used in both bounds}
Choose a scale $A\sim a$ and write $t=z/A$, $\delta=A/(2A-1)$, $c=1/(2A-1)$ and $\lambda=\delta A$. The two branches of $\psi$ match in value and slope at price $A$. Above $A$ it equals $g$, and from price one to $A$ it bounds $g$ by its tangent at $A$.
\[
 g(y)=(1-\lambda/y)_+,\qquad
 \psi(At)=\begin{cases}\delta(t-1/A)& t\le1,\\1-\delta/t&t\ge1.\end{cases}
\]
Set $g(0)=0$ and $\rho=\sqrt{A/n}$. The variable $s$ measures how close the price is to $A$ on the scale $\rho$. Define
\[
 s=\theta(t)/\rho,\qquad
 \theta(t)=\begin{cases}t-1&t\le1,\\1-1/t&t\ge1,\end{cases}
 \]
\[
 u(s)=\frac{\sqrt{1+s^2}-|s|}{2},\quad
 f(s)=-\int_0^s u(w)\,dw,\qquad
 r(s)=\frac{1+s/\sqrt{1+s^2}}2 .
\]
\end{proofpanel}
The function $f$ corrects the approximation $n\psi$ near the point where the branches meet. The following identities, obtained by substituting $u$ and $r$, will allow the same correction to work in both directions.
\[
 \frac1{4r(s)}-\min(s,0)^2=\frac12-su(s)=:B(s),
 \qquad |su(s)|\le1/4.
\]
Since $u(-v)=1/(4v)+O(v^{-3})$ for large $v$, $f(-v)=\tfrac14\log v+O(1)$. For $0<e<1/20$ define
\[
 F_n(At)=n\psi(At)+2\delta A b f(s)
\]
with $b=1+e$ for the upper bound and $b=1-e$ for the lower bound. We need to know how $F_n$ changes when we add a step and how much its expectation falls when the price fluctuates. The second derivative controls the latter change.

\Needspace{14\baselineskip}
\begin{applemma}{Effect of one more step and a change in price}{profile}
Uniformly in $t\ge0$,
\[
 F_{n+1}(At)-F_n(At)=\psi(At)-\delta\rho^2 b s u(s)+O(\rho^2/n). \tag{A1}
\]
In the coordinate $t$, dividing the negative second derivative of $F_n(At)$ by $2n\delta$ gives
\[
 K(t)=
 \begin{cases}
 b r(s),&t<1,\\
 t^{-3}\{1-b(1-r(s))/t-2b\rho u(s)\}, &t>1.
 \end{cases} \tag{A2}
\]
The first derivatives agree at one.
\end{applemma}
\begin{proof}
Treat $n$ as a real variable with $t$ fixed. Since $\partial_n s=s/(2n)$, differentiating the correction gives $-\delta b\rho^2su(s)$. The derivative of this expression is $O(\rho^2/n)$ because $su(s)$ and $s(su(s))'$ are bounded. Integrating over one step gives (A1). For (A2), use $f'=-u$, $\theta'=1$ below one and $\theta'=t^{-2}$ above one. The two one-sided derivatives of $F_n(At)$ agree because $\theta$ and $\psi$ both have matching slopes at one.
\end{proof}

For $t<1$, $K(t)>0$. For $t>1$, $r(s)\ge1/2$ and $u(s)\le1/2$, so $K$ is nonnegative for small enough $\rho$. Thus $F_n$ is concave. We use the estimates only for $n\ge n_0=\lceil C_e A\rceil$, with $C_e$ large enough that $\rho\le e$. We handle the last $n_0$ steps separately. Constants multiplying $e$ are absolute. We first let $x\to\infty$ with $e$ fixed and then let $e\downarrow0$.

\paragraph{Bounding the reward at one step.}

A jump from a price well below $A$ can produce a large immediate gain. To control such jumps we add a concave term independent of $n$. This leaves the time increment in (A1) unchanged. Define
\[
 P_n(At)=F_n(At)+M_e\delta A[1-(1-t)_+^2]
\]
for a sufficiently large constant $M_e$. If the price changes from $At$ to $Av$, write
\[
 D(t,v)=P_n(At)+(v-t)\frac{d}{dt}P_n(At)-P_n(Av).
\]
This is the vertical distance from the tangent at $t$ to the graph at $v$. Concavity makes it nonnegative. Since the price is a martingale, the linear term has conditional mean zero. Thus the expected distance is exactly the expected decrease in $P_n$ at fixed $n$.

\begin{applemma}{One-step upper bound}{upper-step}
For $t\ge1/A$ and $v>0$,
\[
 g(Av)-\psi(At)-D(t,v)/(Av)
 \ \le\ \delta\rho^2[B(s)+O(e)] \tag{A3}
\]
The left side is nonpositive if $t\le1-e/8$.
\end{applemma}
\begin{proof}
We take $C_e$ large enough that $\rho\le e$.

It suffices to consider $v>t$ and $g(Av)>0$, since otherwise $g(Av)\le\psi(At)$ for $t\ge1/A$. First let $t\ge1$. For each $w\ge t$, (A2) gives $K(w)\ge[r(s)-O(e+\rho)]w^{-3}$ by monotonicity of $r$. Integrate the curvature against $v-w$ on $[t,v]$. Since $\int_t^v (v-w)w^{-3}\,dw=(v-t)^2/(2vt^2)$, this gives
\[
 \frac{D(t,v)}{Av}\ge\frac{\delta}{\rho^2}
 [r(s)-O(e+\rho)]\frac{(v-t)^2}{v^2t^2}.
\]
Here the gain $g(Av)-\psi(At)$ equals $\delta(v-t)/(vt)$. Maximizing the resulting quadratic in $(v-t)/(vt)$ gives (A3), since $r(s)\ge1/2$ and $B(s)=1/(4r(s))$ in this case.

Now suppose $t<1$ and let $d=1-t$ denote the distance to one in this calculation. The difference in rewards is
\[
 g(Av)-\psi(At)=\delta[(1+d)(v-t)-d^2]/v. \tag{A4}
\]
If $d\ge e/8$, the added term in $P_n$ alone suffices. For $v\le1$ its contribution to $D(t,v)/(Av)$ is $\delta M_e(v-t)^2/v$. Subtracting it from (A4) and completing the square leaves at most $\delta[(1+d)^2/(4M_e)-d^2]/v$. For $v>1$ the contribution is $\delta M_e[d^2+2d(v-1)]/v\ge\delta M_e d^2$, whereas the gain is at most one. A single sufficiently large $M_e$ works in both cases.

For $0<d<e/8$ take $\rho\le e$ and put
\[
 r_*=\min\{(1+e)r(s),\,1/2-e/2-(1+e)\rho\}.
\]
On $w\ge t$ $K(w)$ in (A2) is at least $r_* t^3/w^3$. Below one use monotonicity of $r$, and above one use $r\ge1/2$ and $u\le1/2$. Integrating twice as above and writing $h=(v-t)/v$, the left side of (A3) divided by $\delta$ is at most
\[
 \frac{h-d^2}{t}-\frac{r_* t h^2}{\rho^2}
 \le \rho^2\left[\frac1{4r_*t^3}-\frac{s^2}t\right]
 \le \rho^2[B(s)+O(e)] .
\]
For the last inequality, if the minimum takes its first value then $(1+e)t^3\ge1$. Otherwise $r_* t^3\ge1/2-O(e)$ and $r(s)\le1/2$. In either case $1/(4r_*t^3)\le1/(4r(s))+O(e)$ uniformly.
\end{proof}

\paragraph{Taking conditional expectations.}
Write $X=\min(L,Y)$ and $\E_{\rm prev}$ for conditional expectation given the past in this calculation. We convert the deterministic inequality (A3) into a conditional expectation. If $z=At\ge1$, then $\E_{\rm prev}X\le1$ and $X\le Y=Av$. Multiplying (A3) by $X$ and taking expectations gives
\[
 \E_{\rm prev}[Xg(Y)]\le\psi(z)+\E_{\rm prev}D(t,v)+\delta\rho^2[B(s)+O(e)] .
\]
We can omit the final term when $t\le1-e/8$. At $Y=0$ the gain vanishes.

If $z<1$ and $g(Y)>0$, then $Y>\lambda>1$ for large $A$. By concavity $D(t,v)\ge D(1/A,v)$. Apply the nonpositive bound in (A3) at price one, where $\psi(1)=0$. Replacing zero by $\psi(z)$ costs at most $-\psi(z)=c(1-z)\le c \E_{\rm prev}(L-Y)_+$, since $\E_{\rm prev}L=1$ and $\E_{\rm prev}Y=z$.

We now subtract a constant depending on $n$ to remove the correction at price zero. Set $Q_n(z)=P_n(z)-2\delta Ab f(-1/\rho)$. The expected distance below the tangent is still $Q_n(z)-\E_{\rm prev}Q_n(Y)$. Combining this with $(L-\lambda)_+\le(L-Y)_++Xg(Y)$ gives the next estimate.

\begin{applemma}{Expected excess at one step}{centered}
Under the preceding hypotheses, for $n\ge n_0$ and $z\ge0$,
\[
 \begin{aligned}
 \E_{\rm prev}[(L-\lambda)_++Q_n(Y)]\le {}&Q_{n+1}(z)+(1+c)\E_{\rm prev}(L-Y)_+\\
 &+\delta(3/4+O(e))\frac{(z-1)_+}{n}
 +O_e\left(\frac{Az}{n^2}\right).
 \end{aligned}\tag{A5}
\]
\end{applemma}
\begin{proof}
Put $s_0=-1/\rho$. In units of $\delta\rho^2$, the derivative of the correction in $Q_n$ with respect to $n$ is $b[-su(s)+s_0u(s_0)]$. For $t>1-e/8$, subtract the increment in (A1) from the preceding gain bound, accounting for the subtracted constant. Using $s_0u(s_0)=-1/4+O(\rho^2)$ leaves at most
\[
 B(s)+bsu(s)+b/4+O(e)=3/4+O(e).
\]
Here $A\le(1+O(e))(z-1)$ for sufficiently large $A$ at fixed $e$. For $t\le1-e/8$ the gain comparison is nonpositive after the charge for $z<1$. On $[s_0,s]$ the derivative of $su(s)$ is $O_e(\rho^3)$ and $s-s_0=t/\rho$. Integrating the time derivative over $[n,n+1]$ thus costs $O_e(\rho^4t)=O_e(Az/n^2)$, including at $z=0$.
\end{proof}

\paragraph{Accumulated error.}
Apply (A5) successively, starting with $m$ steps and stopping when $n_0$ remain. Each $Q_n$ on the left cancels the corresponding term from the next step in expectation. The last errors sum to $O_e(p)$ since $\E z=p$ and $\sum_{n\ge n_0}A/n^2=O(1)$. To retain the coefficient $3/4$ in the other error, apply Jensen's inequality conditionally using $\E_{\rm prev}L=1$ and $\E_{\rm prev}Y=z$. This gives
\[
 \E(z-1)_+=p-1+\E(1-z)_+\le p-1+\E(L-Y)_+ .
\]
Thus replacing the expected positive part by $p-1$ in the sum costs only $O(1)d$, even when $p<1$.

\emph{The final steps.} Starting at price $z$, stop when the price first reaches or exceeds $\lambda$ in the last $n_0$ steps, or at the end if it never does. The expected price when we stop is $z$. Indeed, each increment of the martingale has conditional mean zero and we know before each increment whether we have already stopped. Summing the increments up to any such stopping time therefore preserves the mean. Since prices are nonnegative, the probability of reaching $\lambda$ is at most $z/\lambda$. Before reaching it $Xg(Y)=0$, at that step $Xg(Y)\le Y$, and afterwards $Xg(Y)\le L$ with $\E_{\rm prev}L=1$. Thus the expected sum of these terms is at most $(1+n_0/\lambda)z$. The terms $(L-Y)_+$ are already included in $d$.

\emph{The two endpoints.} At $n_0$, $\rho$ is bounded away from zero for fixed $e$. Since $f$ has bounded derivative and $\psi(z)\ge-c$, we have $Q_{n_0}(z)\ge-O_e(1+z)$. At the start, $Q_m(z)\le mc(z-1)+O_e(z)$ because $\psi(z)\le c(z-1)$, $f$ decreases, and the extra concave term is $O_e(z)$.

\emph{Choosing the scale.} The harmonic sum $\sum_{n=n_0}^{m-1}1/n$ equals $\log R+O_e(1)$. We choose $A$ so that the coefficient of $p-1$ from $Q_m$ and this sum equals $k\lambda$. Equivalently,
\[
 k\lambda=mc+(3/4)\delta\log R,\qquad
 A^2-a^2=(3/4)A\log R/k .
\]
The positive root satisfies $A\sim a$ since $\log R/R\to0$. Combining the estimates gives
\[
 H\le k\lambda+(p-1)\big[mc+(3/4)\delta\log R\big]
 +O(1)d+O(e)(1+p)\log R+O_e(1+p).
\]
The bracket equals $k\lambda$, so the main term is $pk\lambda$. For large $x$ the term $O(1)d$ is at most $\lambda d$. Divide by $J=kp+d\ge k$ to obtain $H/J\le\lambda+O(e)\log R/k+O_e(1/k)$. Now $A-a\sim(3/8)\log R/k$ and the derivative of $A^2/(2A-1)$ tends to $1/2$. Hence the coefficient of $\log R/k$ is at most $3/16$ after letting $e$ decrease to zero.

\paragraph{Constructing scores that attain the correction.}
We next build the score process used in system~$-$. The price will always dominate the score, which limits the value of any audit policy. At the same time we want the process to produce enough large scores to make system~$+$ nearly attain the upper bound. We first design the random scores, then explain how to assign them to runs in each system.

\begin{appconstruction}{A martingale matching the upper bound}{martingale}
Use $A=a$, $b=1-e$, $\eta=e^4$ and $t_*=1-\eta$. Increase $C_e$ as needed. Start at price $At_*$. While $n\ge n_0$ steps will remain after this one and the current price $At$ satisfies $t_*\le t\le1+\sqrt\eta$, set
\[
 h=\frac{\rho^2}{2r(s)},\qquad v=t+h .
\]
With probability $1/(Av)$ the score and new price both equal $Av$. Otherwise the score is zero and the new price is $At'$ with $t'=t-h/(Av-1)$. The mean score is one and the mean new price is $At$.
\end{appconstruction}

We use two boundary rules.
\begin{itemize}
\item If $t'<t_*$, replace $At'$ by a random choice between $1$ and $At_*$ with mean $At'$. If the price reaches one, all subsequent scores and prices equal one.
\item If the price exceeds $A(1+\sqrt\eta)$, keep it fixed. Also keep every price fixed for the final $n_0$ steps. At a fixed price $Y>1$ continue to draw a score $Y$ with probability $1/Y$ and zero otherwise.
\end{itemize}
The formula for $r$ gives $h=O(\rho^2+(1-t)_+^2)$. Thus for sufficiently large $C_e$ every price above one lies in $A[1-\eta,1+2\sqrt\eta]$, and for large $A$ the intermediate price $At'$ exceeds one. The replacement is therefore feasible. At every step the new price dominates the score and its conditional mean is the old price.

Consider $(L-\lambda)_+$. While the price exceeds one, a positive score $Av$ exceeds $\lambda$, so the conditional expected excess is $(Av-\lambda)/(Av)=g(Av)$. At price one the excess is zero. We compare this quantity with the change in $F_n$.

\begin{applemma}{One-step lower bound}{lower-step}
Consider a step of Construction~\ref{con:martingale} at which the price is still changing. Conditional on the current price $At$, the new price $Y$ before any random replacement at the lower boundary satisfies
\[
 g(Av)+\E_{\rm prev} F_n(Y)-F_{n+1}(At)\ge\delta\rho^2[1/2-O(e)]. \tag{A6}
\]
\end{applemma}
\begin{proof}
Before the random replacement at the lower boundary, the variance of $Y/A$ is $h^2/(Av-1)$. The linear term in the tangent at $t$ averages to zero. Bounding the second derivative by (A2) shows that the expected gap below the tangent of $F_n$ is at most
\[
 \frac{\delta h^2}{\rho^2(v-1/A)}\sup_{[t',v]}K .
\]
First suppose $d=1-t\ge\rho$. Then $h=O(d^2)$, and $d\le\eta$ ensures $v<1$. The argument of $r$ changes by $O(d^2/\rho)$ over $[t',v]$, while its absolute value stays comparable to $d/\rho$. From the formula for $r$, $|(\log r)'(s)|\le C/(1+|s|)$ for $s\le0$ with an absolute constant $C$. Integrating over that interval gives
$r(\theta(w)/\rho)\le(1+O(\eta))r(s)$ for $t'\le w\le v$. Thus $\sup K\le(1-e/2)r(s)$, since $b=1-e$ and $\eta=e^4$. For large $A$ the expected gap is at most $\delta r(s)h^2/(v\rho^2)$. Subtracting this from (A4) leaves at least
\[
 \frac\delta v[h-d^2-r(s)h^2/\rho^2]
 =\delta\rho^2 B(s)/v\ge\delta\rho^2 B(s).
\]

Now let $t>1-\rho$. Then $r(s)\ge r(-1)>0$, $h=O(\rho^2)$ and $|t-1|\le\sqrt\eta+\rho$. The argument of $r$ changes by $O(\rho)$ on $[t',v]$. Since $|r'|\le1/2$, $\sqrt\eta\le e$ and $\rho\le e$, (A2) gives $\sup K\le r(s)+O(e)$. The reward difference is
\[
 g(Av)-\psi(At)=\delta[h-\rho^2\min(s,0)^2]+O(e\rho^2),
\]
using (A4) below one and $\delta h/(vt)$ above. Subtracting the expected gap leaves at least $\delta\rho^2[B(s)-O(e)]$. In both cases (A1) now gives (A6), since $B(s)+bsu(s)=1/2+O(e)$.
\end{proof}

\paragraph{Summing the gain.}

Two exceptions prevent us from applying (A6) at every step. We bound their probabilities first.

\emph{Reaching price one.} The mean price remains $At_*$. Once the price reaches one it stays there. On all other runs it is at most $A(1+2\sqrt\eta)$. Hence the probability of reaching one is at most
\[
 \frac{A(1+2\sqrt\eta)-At_*}{A(1+2\sqrt\eta)-1}=O(\sqrt\eta).
\]

\emph{Reaching the upper boundary.} Track $(t-1)_+^2$ for the rescaled price. If $1-t\ge\rho$ then $v<1$ as above. Otherwise the expected increase is at most the variance before the random replacement, $O(\rho^4/A)$, by the inequality $(x+y)_+^2\le x_+^2+2x_+y+y^2$. The replacement has no effect because both possible values are below one. Summing gives $O(1/C_e)$. At the upper boundary the tracked quantity exceeds $\eta$ and stays there. Markov's inequality bounds the probability of reaching it by $O(1/(\eta C_e))$, which we make smaller than $e$. With a fixed price above the boundary the left side of (A6) is at least $-O(\rho^2)$ by (A1).

\emph{Cost of the random replacement.} Set $F_n(1)$ to zero for this calculation once the price reaches one. The part $n\psi$ is linear below $A$ and $\psi(1)=0$, so the replacement preserves it in expectation. The correction at $At_*$ is $O(A(1+\log R))$. Between $t'$ and $t_*$ its derivative in $t$ is $O_e(A)$ because $u(s)=O(1/|s|)$ there. The probability that the replacement gives price one is $(t_*-t')/(t_*-1/A)$. Thus the change in the correction is bounded by this probability times $O(A(1+\log R))+O_e(A)$. The price can fall to one only once per run. The total expected loss is therefore $O(\sqrt\eta A\log R)+O_e(A)$.

Let $S$ be the expected number of steps that start with price above one, and $B_0$ the expected number of steps with $L>\lambda$. At a step starting above one the score has conditional mean one and is either zero or greater than $\lambda$. Thus the expected sum of $(L-\lambda)_+$ is $S-\lambda B_0$. The final $n_0$ steps contribute a nonnegative amount and $F_{n_0}$ is $O_e(A)$ at their start. Sum (A6), cancel successive terms in $F_n$ and use $f(-\eta\sqrt{m/A})=\tfrac18\log R+O_e(1)$. We obtain
\[
 S-\lambda B_0\ge mc(At_*-1)
 +\delta A(3/4-O(e))\log R-O_e(A).
\]
The coefficient $3/4$ comes from two sources. The initial correction $2\delta Ab f(-\eta\sqrt{m/A})$ contributes $1/4-O(e)$ in units of $\delta A\log R$. The sum of (A6) contributes $1/2-O(e)$ because $\sum_n\rho^2=A\log R+O_e(A)$. The price bounds and the probability of reaching one give $\Pr(L>\lambda)=(1+O(\sqrt\eta))/A$ at each step.

\begin{appconstruction}{Giving priority to runs with unused audits}{assignment}
Let $q=k/B_0=(1+O(\sqrt{\eta}))/a$. In system~$-$ select a publicly identified fraction $q$ of runs once at the start. On those runs use the price process just constructed. Give every other run score one at all steps.

In system~$+$ select a fraction $q$ of runs at every step, giving priority to runs with the fewest previous scores above $\lambda$ and breaking ties at random. On each selected run draw the score independently from its distribution at that step in Construction~\ref{con:martingale}, including the probability of a score of one. Give all other runs score one.
\end{appconstruction}

In system~$-$ the expected price at each of the $k$ audit times on a selected run is at most $At_*$ by the stopping argument above. For an unused audit, use the final price to bound its zero reward. Thus $J\le k[1+q(At_*-1)]$. In system~$+$ selection depends on past scores and independent randomness. Drawing the score afresh preserves both its marginal distribution and its conditional mean of one. Audit the first $k$ actions scoring above $\lambda$. How much reward do we lose by stopping at $k$?

Return to chronological indices $t=1,\ldots,m$. Let $p_t$ be the probability of a score above $\lambda$ at step $t$ in Construction~\ref{con:martingale}. In system~$+$ let $F_i(t)$ be the probability that fewer than $i$ scores have exceeded $\lambda$ through step $t$. Then $F_0=0$ and $F_i(0)=1$ for $i>0$. The rule selects a fraction $\min(q,F_i(t-1))$ of all runs with fewer than $i$ such scores. Only runs with exactly $i-1$ can leave this set at step $t$. Thus
\[
 F_i(t)=F_i(t-1)-p_t[\min(q,F_i(t-1))-\min(q,F_{i-1}(t-1))].
\]
Let $t_i$ be the first step with $F_i(t_i)\le q$. Through step $t_k$ every selected run has at least one audit left. If $t_k$ did not exist, we would use $qB_0=k$ audits on average, even though some runs used fewer than $k$ and none used more. Hence $t_k$ and all earlier $t_i$ exist. For $i>1$ we have $F_i(t_{i-1})=1$ since every run selected through step $t_{i-1}$ had at most $i-2$ previous scores above $\lambda$ when selected. The decrease from one to at most $q$ therefore requires $\sum_{s=t_{i-1}+1}^{t_i}p_s\ge(1-q)/q$.

To count unused audits, put $G_i(t)=\sum_{j=1}^i2^{i-j}F_j(t)$ for $t\ge t_i$. Every $F_j$ with $j\le i$ is then at most $q$, so the minima in the recurrence can be removed. Summing the recurrence gives
\[
 \sum_{j=1}^i2^{i-j}F_{j-1}=\frac{G_i-F_i}{2},
 \qquad G_i(t+1)\le(1-p_{t+1}/2)G_i(t).
\]
Use $G_i=F_i+2G_{i-1}$ and the preceding bound on the sum of $p_s$ to obtain
\[
 G_i(t_i)\le q+2\exp[-(1-q)/(2q)]G_{i-1}(t_{i-1})\le 2q
\]
by induction from $G_1(t_1)\le q$ for sufficiently small $q$. At step $t_k$ the expected number of unused audits is $\sum_{i=1}^k F_i(t_k)\le G_k(t_k)\le2q$. Since $qB_0=k$ and we audited every action scoring above $\lambda$ through $t_k$,
\[
 q\sum_{t>t_k}p_t=\sum_{i=1}^k F_i(t_k).
\]
At any later step, the expected contribution from scores above $\lambda$ equals $q$ times the probability that the price in Construction~\ref{con:martingale} starts that step above one. This is at most $q$. Even skipping all later audits therefore costs at most $q(m-t_k)\le2q/\min_t p_t=O(1)$. The expected sum of all scores above $\lambda$ is $qS$. Using $q=k/B_0$, we conclude
\[
 \Gamma_A\ge\frac{S}{B_0+k(At_*-1)}-O(1/k)
 \ge \lambda+\left(\frac3{16}-O(e)\right)\frac{\log R}{k}-O_e(1/k),
\]
since $mc=k\lambda$ and
\[
 \frac S{B_0+k(At_*-1)}-\lambda
 =\frac{S-\lambda B_0-mc(At_*-1)}{B_0+k(At_*-1)}.
\]
The numerator gains $\delta A(3/4-O(e))\log R-O_e(A)$, the denominator is $(2+O(\sqrt\eta)+o(1))kA$, and $\delta\to1/2$. This proves the coefficient by taking the indicated successive limits.

\paragraph{Tighter FPR constraints.}

For the lower bound, apply the construction on a publicly identified fraction $\beta$ of runs and use score one elsewhere. The policy in system~$+$ audits only inside this fraction. In system~$-$ the first unit of each audited score contributes at most $k\beta$ in expectation. The rest is bounded by the price minus one, a nonnegative martingale of initial mean $\beta q(At_*-1)$ across all runs. Stopping it at each audit adds at most $k\beta q(At_*-1)$. The numerator lower bound and denominator upper bound therefore both acquire the factor $\beta$.

For the upper bound, simulate the decisions $D_t$ from Appendix~\ref{app:marginal}. This time count every step with $D_t=1$. Their expected number is at most $k\beta$ and their expected total score is $H$. Auditing the first $k$ such actions would give an FPR of at most $\min(1,k\beta)$. Run this policy with independent probability $\beta/\min(1,k\beta)$ and otherwise skip all audits. Since this policy is feasible, its reward is at most $J$ in expectation. Thus the first $k$ simulated audits contribute at most $\min(k,1/\beta)J$ to $H$.

Let $T$ be the step of the $k$th simulated audit, or $\infty$ if there are fewer. Put $q_0=\Pr(T\le m-k)$ and $q_1=\Pr(m-k<T\le m)$. Since $k$ simulated audits have occurred by $T$ whenever $T$ is finite, $q_0+q_1\le\beta$ and the expected number after $T$ is at most $k(\beta-q_0-q_1)$.

If $m-k<T\le m$, at most $k$ steps remain, contributing at most $kq_1$ in expectation across all runs. If $T\le m-k$, apply Lemma~\ref{lem:dual} to the remaining $h=m-T$ steps. Sum its parameters over histories at such $T$, weighted by their probabilities, to obtain $p_*,d_*$. Then
\[
 J\ge kp_*+d_*+k(\beta-q_0).
\]
Indeed, a supervisor can simulate $D_t$ without spending any audits. If $T\le m-k$, use the optimal policy after $T$. Otherwise audit all of the final $k$ actions with probability $(\beta-q_0)/(1-q_0)$ when $q_0<1$. This earns the last term because the conditional means are one.

\begin{applemma}{Excess after simulating the entire audit budget}{suffix}
Condition on the history at $T$ when $T\le m-k$. Use the upper bound's choice of $A$ and let $z$ be the initial price for the $h$ remaining steps. With $d$ from~\eqref{eq:dual}, the conditional expectation of $\sum_{t>T}(L_t-\lambda)_+$ is at most
\[
 k\lambda z+O(e)z\log R+O_e(1+z)+O(1)d.
\]
\end{applemma}
\begin{proof}
Apply Lemma~\ref{lem:centered} using $(z-1)_+\le z$ at each step, $Q_h(z)\le hc(z-1)+O_e(z)\le mc z+O_e(z)$, and $mc+(3/4)\delta\log R=k\lambda$. If $h<n_0$, the argument for the last $n_0$ steps suffices.
\end{proof}

When $T\le m-k$, bound the score at each simulated audit after $T$ by $\lambda$ plus its excess and apply Lemma~\ref{lem:suffix}. Including the contribution when $m-k<T\le m$, the expected reward after the first $k$ simulated audits is at most
\[
 k\lambda(\beta-q_0-q_1)+k q_1+k\lambda p_*+O(1)d_*
 +O(e)p_*\log R+O_e(q_0+p_*).
\]
The terms involving $q_1$ sum to a nonpositive quantity for $\lambda\ge1$. The lower bound on $J$ absorbs the remaining leading terms into $\lambda J$, including $O(1)d_*$ for large $x$. After division by $J\ge k\beta$, the first $k$ simulated audits cost at most $\min(k,1/\beta)$ in the ratio. This is negligible compared with $\log R/k$ when $k\min(k,1/\beta)=o(\log R)$, in particular for fixed $\beta>0$ and $k=o(\log x)$. This proves the claimed correction in that range.

\Needspace{19\baselineskip}
\subsection{Joint distribution of scores}\label{app:linked}
\paragraph{A comparison with one audit.}
For intuition, suppose the rewards lie in $[0,1]$ and let $v>0$ be the best expected reward with one audit and no FPR constraint. A supervisor that sees the future can take the maximum reward. An online supervisor can instead audit at the first score reaching a fixed threshold $z$. If the maximum reaches $z$, this rule earns at least $z$. Hence the probability that the maximum reaches $z$ is at most $\min(1,v/z)$. Integrating this tail probability over $0<z<1$ bounds the expected maximum by $v(1-\log v)$ \citep{hk}. \citet{allaart} uses this bound to study the advantage of knowing how many opportunities will arrive.

Report~B determines the distribution of the entire score sequence. In particular, it tells us how often $k$ or more scores cross a given threshold on the same run. We use this fact twice, first to compare the rewards below a cutoff and then to bound what exceptionally large scores can add. We return to $H,J$ for the two expected rewards, $z=J/(\beta k)$ and $L=\log x$. A subscript in $L_t$ always denotes the score at step~$t$.

\begin{appprop}{Upper bound for the joint distribution of scores}{joint-upper}
Suppose $0<\mu\le \E[L_t\mid\F_{t-1}]\le M$ with $\mu\le1\le M$ and $\E L_t=1$. For fixed $\beta>0$ and identical joint distributions of the scores on safe runs,
\[
 H/J\le L-\log L+O_{\beta,\mu,M}(1).
\]
\end{appprop}
\begin{proof}
\emph{When should the supervisor start looking for large scores?}
Put $d=J-\mu\beta k\ge0$ and take $x\ge3$. Set aside the final $k$ steps. If $\beta=1$, start at step one. Otherwise, among the first $m-k$ steps let $\tau$ be the $k$th step with $L_t>J/(\beta^2 k)$ and start looking at step $\tau+1$. Set $\tau=\infty$ if there are fewer than $k$ such steps and $\tau=0$ when $\beta=1$.

For $\beta<1$, consider the following policy in system~$-$. On an independently chosen fraction $\beta$ of runs, audit whenever the score exceeds the threshold until the budget runs out or step $m-k$ ends. Before this random selection their expected sum is at most $J/\beta$. Their sum exceeds $J/\beta^2$ whenever $\tau<\infty$, so $\Pr(\tau<\infty)\le\beta$. The same bounds hold in system~$+$ because the entire score sequence has the same distribution. Up to $\min(\tau,m-k)$, these large scores therefore contribute at most $J/\beta$ in expectation to $H$. All other audits in this period contribute at most $\beta k\cdot J/(\beta^2 k)=J/\beta$.

\emph{How many large scores can the policy collect?}
For $s>0$, let $N_s$ count steps $\tau<t\le m-k$ with $L_t>\mu+s$. If $\tau<\infty$, the supervisor in system~$-$ audits the first $\min(k,N_s)$ such actions as they arrive and spends any unused audits in the final $k$ steps. If $\tau=\infty$, it audits all of the final $k$ actions on a random fraction of those runs chosen to make the overall FPR exactly $\beta$.

This policy uses all $k$ audits on a fraction $\beta$ of runs. Each audit scheduled before seeing its score earns at least $\mu$ in conditional expectation. Each of the $\min(k,N_s)$ audits above the threshold earns $\mu$ plus an excess of at least $s$. The expected sum of these excesses is at most $J-\mu\beta k=d$, so
\[
 \E\min(k,N_s)\le\min(\beta k,d/s).
\]
\emph{Convert the counts into a reward bound.}
Both systems have the same distribution of $N_s$. Among steps $\tau<t\le m-k$, system~$+$ can audit at most $\min(k,N_s)$ actions scoring above $\mu+s$. Set $w=M(x-2)$. Each audited score contributes one to this count for a range of $s\in(0,w)$ of length $\min((L_t-\mu)_+,w)$. Integrating over $s$ therefore bounds the expected sum of these quantities by
\[
 \int_0^w\min(\beta k,d/s)\,ds
 \le d\big[1+\log_+(\beta kw/d)\big],
 \qquad \log_+ y=\max(0,\log y).
\]
The right side is zero by continuity when $d=0$.

The expected sum of $(L_t-\mu-w)_+$ over \emph{all} steps $\tau<t\le m-k$ is at most $d$. To see why, use the policy above with $s=w$. If $N_w<k$, it collects every positive term. Otherwise, after the $k$th score above $\mu+w$, at most $m-2k$ steps remain before the final $k$ steps. Their conditional expected sum is at most $M(m-2k)=kw$. This is exactly the amount subtracted from the first $k$ excesses over $\mu$ when we raise the threshold to $\mu+w$. Thus the expected total is bounded by the expected sum of the first $k$ excesses over $\mu$, at most $d$.

The final $k$ scores contribute at most $k$ in expectation. For $\tau<t\le m-k$, the part of each audited score up to $\mu$ contributes at most $\mu\beta k$ in total expectation. Divide by $J$ and set $u=d/(\mu\beta k)$. The only term that can grow unboundedly is bounded by
\[
 \max_{u>0}\frac{u\log_+(w/(\mu u))}{1+u}=W(w/(\mu e)),\qquad u=d/(\mu\beta k),
\]
where $W(y)$ is the nonnegative solution of $W(y)e^{W(y)}=y$. Indeed, on the positive branch the derivative vanishes when $\log(w/(\mu u))=1+u$, and the objective then equals $u$. The identity $W(y)+\log W(y)=\log y$ gives $W(y)=\log y-\log\log y+O(1)$ as $y\to\infty$. This proves the claim. In particular, for $\mu=M=1$ the bound is $2+W((x-2)/e)$ at $\beta=1$, when $\tau=0$, and $2+3/\beta+W((x-2)/e)$ otherwise.
\end{proof}

\begin{appprop}{Interception probabilities under report B}{joint-scale}
Assume no advance warning. For $x\ge3$ and any attainable $z$, uniformly over $m,k,z$,
\[
  \sup_{xl/\beta=z}\frac hl=(1-1/z)\log_+(x/z)+O_\beta(1).
\]
For fixed $\beta>0$, $h/l\sim L$ requires $z\to\infty$ and $\log z=o(L)$. At the finer scale $h/l=L-\log L+O(1)$ one must have $l=\Theta(\beta L/x)$ and $h=\Theta(\beta L^2/x)$.
\end{appprop}
\begin{proof}
Take $\mu=M=1$ in the preceding proof and retain $u=z-1$ before maximizing. This gives
\[
  \frac HJ\le O_\beta(1)+\frac{u}{1+u}\log_+\frac{x-2}{u}  \le O_\beta(1)+(1-1/z)\log_+\frac{x}{z},
\]
since $u\log(1+1/u)\le1$ for $u>0$, with the logarithmic term interpreted by continuity at zero.

\paragraph{Which values of the smaller optimum are attainable?}
For $k<m$ the possible values are $1\le z<x/\beta$. After every possible history the next score has conditional mean one, so it must be positive with some probability. By induction there is positive probability that all $m$ scores are positive. On that event every policy misses at least one positive term. Since the expected sum of all scores is $m$, Equation~\eqref{eq:reward} gives an optimum strictly below one.

To obtain the converse, reveal independent Bernoulli$(p)$ variables $B_t$ one at a time on safe runs and set $L_t=1+c(B_t/p-1)$ for $0\le c\le1$. With $p$ fixed, the optimum varies continuously in $c$ because the set of feasible randomized policies on these observations is compact and fixed and each payoff is continuous. At $c=0$ the optimum is $\beta/x$. At $c=1$ and $mp\le\beta$, auditing the first $k$ steps with $B_t=1$ is feasible. Conditional on harm at $t$, $B_t=1$ with probability one and the chance of any earlier one is at most $mp$. Thus the optimum approaches one as $p\downarrow0$. Use two identical copies to realize any intermediate optimum.

If $x/z<16$ or $z=1$, identical copies suffice for the lower bound up to a bounded term. Otherwise we construct a sequence of increasingly valuable opportunities. Both supervisors see the same distribution of scores, but only one learns in advance which opportunity will be the last.

\begin{appconstruction}{Knowing when the last large scores can occur}{levels}
Fix $u=z-1>0$ and $N=\lfloor\sqrt{x/z}/4\rfloor$. Divide the run into consecutive groups indexed by $j=N,N-1,\ldots,1$, followed by steps with score one. Each group has $k$ blocks of
\[
  n_j=\left\lceil 2[1+2u(N/j)^2]\log(j+1)\right\rceil .
\]
steps each. Since $\log(j+1)\le\sqrt j$ and $\sum_{j\ge1}j^{-3/2}\le3$, we have $1+\sum_j n_j\le(4+12u)N^2\le12zN^2\le x$. Thus all the groups fit before the final $k$ steps.

Choose $a\in[u,2u]$. On a publicly identified fraction $\beta$ of runs, start with group $N$. In each group $j$ reached, draw scores independently. Each score is $1+c_j$ with probability $1/(1+c_j)$ and zero otherwise, where $c_j=a(N/j)^2$. Continue to group $j-1$ with probability $(j-1)^2/j^2$, independently of the scores. Otherwise all remaining scores equal one. Runs outside the selected fraction have score one throughout.

In system~$+$ the supervisor learns at the start which group will be last. In system~$-$ it learns whether the sequence continues only as each group begins. Even knowing the last group leaves the conditional mean of each score equal to one. The two systems have the same joint distribution of scores. As in Appendix~\ref{app:single}, we can give them the same distribution of public observations on safe runs by drawing their observations independently and revealing both sequences step by step.
\end{appconstruction}

\paragraph{What can the supervisor earn without knowing the last group?}
In system~$-$ consider a variable equal to $c_j$ during each group $j$ reached. Set it to zero on unselected runs and after the sequence ends, except that if group one is reached, keep $c_1$ until the run ends. This is a nonnegative martingale with initial expectation $\beta a$ because $c_{j-1}(j-1)^2/j^2=c_j$ and the scores tell us nothing about whether the sequence continues. It bounds $(L_t-1)_+$ at every step. Stop it at the first audit, the second audit, and so on, using the end of the run if an audit is unused. Thus each audit contributes at most $\beta a$ in expected excess above one. The first unit of each score contributes at most $\beta k$ in total expectation, so $J\le\beta k(1+a)$.

For a lower bound, on selected runs audit the first positive score in each block of group $N$ and spend any unused audits in the final $k$ steps. In any group $j$ reached, a block has only zeros with probability at most $e^{-n_j/(1+c_j)}\le(j+1)^{-2}$. Thus
\[
 1+a[1-(N+1)^{-2}]\le J/(\beta k)\le 1+a .
\]

\paragraph{Fixing the smaller optimum exactly.}
At each draw record whether the score is positive. The finite list of deterministic policies then stays fixed as $a$ varies, and the reward and FPR of each policy vary continuously. Any randomized policy is a mixture of these rules. Along a converging sequence of parameters, a subsequence of optimal mixtures converges to a feasible mixture at the limit. Hence the limiting reward cannot exceed the optimum there. Conversely, use an optimal mixture from the limit at a nearby parameter. If its FPR becomes $\beta'>\beta$, run it with probability $\beta/\beta'$ and otherwise skip all audits. This adjustment vanishes in the limit because $\beta>0$. These two arguments prove continuity.

At $a=u$ the normalized optimum is at most $z$, and at $a=2u$ it is at least $z$. Choose an intermediate $a$ giving equality. The supervisor in system~$+$ can always ignore the extra information until each group begins, so the ordering of the optima is correct.

\paragraph{The benefit of knowing when to wait.}
In system~$+$ save all audits for the last group. Audit the first positive score in each of its $k$ blocks and spend any unused audits in the final $k$ steps. Multiplying the probabilities of continuing gives probability $\beta j^2/N^2$ of reaching group $j$. Given that we reach it, the probability it is last is $2/j-1/j^2$. Each positive score there exceeds one by $a(N/j)^2$, so
\[
  H/(\beta k)\ge1+a\sum_{j=1}^N(2/j-1/j^2)(1-(j+1)^{-2})  \ge1+u(2\log N-O(1)).
\]
Since $2\log N=\log(x/z)+O(1)$, this gives the matching lower bound.

\paragraph{Near equality.}
A ratio asymptotic to $L$ requires both $1-1/z$ and $\log_+(x/z)/L$ to tend to one. At the finer precision $L-\log L+O(1)$ the upper bound gives $L/z+\log z\le\log L+O(1)$ since $(\log z)/z$ is bounded. With $v=z/L$, the function $1/v+\log v$ diverges at both ends of $(0,\infty)$. Hence $z=\Theta(L)$, which gives the stated probabilities. Conversely, choosing $z=L$ in the construction attains $L-\log L+O(1)$ and completes the lower bound in Theorem~\ref{th:many}. Taking $z=\sqrt L$ still gives a ratio asymptotic to $L$, so leading-order equality alone cannot force the finer scales.
\end{proof}

\subsection{Predictive sufficiency}
\begin{appprop}{Optimality of score-based policies}{sufficiency}
Under report~C, a policy based only on scores and past audit decisions can match the feasibility and reward of any full-history policy. Hence $\Gamma_C=1$ for every $1\le k\le m$.
\end{appprop}
\begin{proof}
Take any policy that uses the full public history. On safe runs, tabulate its conditional probability of auditing at step $t$ given the scores $L_{1:t}$ and its earlier audit decisions. A second policy draws its decision from this table using independent randomness. On a history with zero probability in the table, skip the audit. Always stop after $k$ audits.

Suppose the two policies have the same distribution of scores and decisions up to the current decision. They still agree after it by construction. By Definition~\ref{th:predictive}, given the scores so far, no additional public observation changes the distribution of the next score. Earlier decisions use only those observations and private randomness, so conditioning on them does not change this distribution either. Induction now gives the same joint distribution of the entire score and decision sequences.

The run-level FPR is a function of this distribution, as is the reward in Equation~\eqref{eq:reward}. Both systems can implement the same score-based policy and obtain the same value. Applying the argument to an optimal policy gives $\Gamma_C=1$.
\end{proof}

Under predictive sufficiency the supervisor needs only the scores so far and the number of audits used. These determine the remaining budget, whether an audit would be the first on this run, the reward of auditing and the distribution of the next score \citep[Definition~3]{subramanian}.

\subsection{When the recorded scores are estimates}\label{app:estimates}

What changes if the evaluator records an estimate $S_t$ in place of $L_t$? Assume $S_t$ is finite, nonnegative and determined by the public history through step~$t$. Keep the single-harm assumptions of Section~\ref{sec:model}, including no advance warning for $L_t$. The two systems have the same distribution of $S_{1:m}$ on safe runs, and each satisfies Definition~\ref{th:predictive} for the estimates. The supervisor can still use the entire public history. We now divide rewards by $m$ to work in units of interception probability.

\begin{appprop}{Sharp bounds for estimated scores}{score-error}
Suppose the error in each system satisfies
\[
 \delta_{\rm sys}=\frac1{2m}\sum_{t=1}^m\E_0|L_t-S_t|\le\delta .
\]
Let $b=\beta k/m$ be the fixed schedule's interception probability. Set $\kappa=1$ if both systems must satisfy \emph{calibration}, $S_t=\E_0[L_t\mid S_{1:t}]$ at every step, and $\kappa=2$ otherwise. For $1\le k\le m$ and $0<\beta\le1$, the suprema over admissible pairs are
\[
 \sup(h-l)=\min(1-b,\kappa\delta),\qquad
 \sup h/l=\min(1/b,1+\kappa\delta/b).
\]
A single sequence of pairs of systems approaches both suprema, even with $\E_0[S_t\mid\F_{t-1}]=1$.
\end{appprop}

\begin{proof}
Apply the simulation in Proposition~\ref{prp:sufficiency} to the optimal policy of system~$+$ using $S_{1:t}$ in place of $L_{1:t}$. The simulated rule preserves the distribution of estimates and audit decisions on safe runs. It is feasible in both systems, and gives the same value of $m^{-1}\E_0\sum_t I_tS_t$. To compute the interception probability we must replace $S_t$ by $L_t$. We bound the error in this substitution.

\paragraph{Calibrated scores.}
For a policy using only recorded scores and private randomness, conditioning on $S_{1:t}$ gives $\E_0[I_t L_t]=\E_0[I_t S_t]$ by calibration. Thus the best such policy has the same true interception probability $v$ in both systems and $v\ge b$. For the original policy in system~$+$, which may use other information, the difference satisfies
\[
 \frac1m\E_0\sum_t I_t(L_t-S_t)
 \le\frac1m\sum_t\E_0(L_t-S_t)_+=\delta_{\rm sys},
\]
where calibration gives equal means, so the expected positive error is half the expected absolute error. For the simulated policy, using $S_t$ in place of $L_t$ gives the exact interception probability. Therefore $b\le v\le l\le h\le v+\delta$.

\paragraph{Arbitrary estimates.}
Run the simulated rule in system~$-$. Use $\E_+$ and $\E_-$ for the expectations on safe runs in the respective systems. Subtract and add the common value computed with $S_t$. Bounding each resulting error in the direction that increases the gap gives
\[
 h-l\le\frac1m\sum_t
 \big[\E_+(L_t^+-S_t)_+ +\E_-(S_t-L_t^-)_+\big]
 =\delta_++\delta_-\le2\delta .
\]
Indeed, $a_+=(|a|+a)/2$ and the signed terms cancel since the true likelihoods have mean one and the recorded scores have matching means. In both cases $l\ge b$ and $h\le1$ give the stated upper bounds.

\begin{appconstruction}{Rare high scores and a chance to audit the final actions}{score-lottery}
For $b<1$ take $0<p<\beta/m$, $\beta'=\beta-mp$, $b'=\beta' k/m$ and
\[
 c=\min\left(1,\frac{\kappa\delta}{(1-p)(1-b')}\right).
\]
On safe runs both supervisors observe independent Bernoulli$(p)$ draws $B_t$ one at a time. At step $m-k+1$, before the audit decision, also reveal an independent Bernoulli$(\beta')$ draw $D$. Let $L_t^-=1$ throughout. In system~$+$ set $L_t^+=1+c(B_t/p-1)$ except that when $D=1$ the final $k$ scores are all one. In both systems record $S_t=1$ for $\kappa=1$ and $S_t=(1+L_t^+)/2$ for $\kappa=2$.
\end{appconstruction}

\paragraph{Checking the report and its error.}
Both true scores have conditional mean one, including when $D$ is revealed because the current $B_t$ is independent. The constant estimate is calibrated. The midpoint estimate also has conditional mean one. For $c>0$ its value at step $m-k+1$ equals one exactly when $D=1$. Before this step future draws are independent of the past, and afterwards the recorded scores already reveal $D$. This proves predictive sufficiency even for $k=m$. For $c=0$ all scores equal one.

The expected fraction of steps where $B_t$ is used to compute $L_t^+$ is $1-b'$. On each such step $\E_0|B_t/p-1|=2(1-p)$. Hence the calibrated errors in systems $+$ and $-$ are $c(1-p)(1-b')$ and zero. Taking the midpoint makes each error $c(1-p)(1-b')/2$. The choice of $c$ ensures that neither exceeds $\delta$.

\paragraph{Checking the attainable values.}
System~$-$ has optimum $b$ because all scores are one. In system~$+$ audit whenever $B_t=1$ until the budget is exhausted. If $D=1$, spend all remaining audits in the final $k$ steps. The probability of any audit is at most $\beta'+mp=\beta$. Conditional on $D$, at each step where $L_t^+$ uses $B_t$, an audit is available with probability at least $1-mp$, independently of $B_t$. When available, the expected score collected is $p(1-c)+c\ge c$. When $D=1$, with probability at least $1-mp$ no earlier draw has equaled one, leaving all $k$ audits available for the final steps. Hence
\[
 h\ge(1-mp)[b'+c(1-b')]\ge\min(1,b+\kappa\delta)-2mp ,
\]
using $b-b'=kp\le mp$ and $c(1-b')\ge\min(1-b',\kappa\delta)$. Let $p\downarrow0$ at fixed $m,k,\beta,\delta$. For $b=1$ both optima are one.
\end{proof}

For example, take $m=k=1$, $\beta=1/2$ and two equally likely observations on safe runs. With $S=(1/2,3/2)$, $L^-=(1,1)$ and $L^+=(0,2)$, both errors equal $1/4$. In either system audit only on the second observation. This is optimal and gives interception probabilities $1/2$ and one, attaining the factor two. Without predictive sufficiency even exact scores permit the ambiguity of report~B.

\proofchapter{Proof of Theorem~\ref{th:all}}{Multiple harmful actions}
\label{app:multiple}

\begin{proofpanel}{myabstract}{Proof strategy}{Finding the first harmful action in time to correct the rest}
Any successful policy must find the first harmful action while it still has enough audits for the rest. We first use the public scores to bound the probability of that first success. Sampled labels give a stronger comparison, but identify probabilities for specified sets of actions only. We explain why we must sum over these sets before selecting the first few harms. For the matching examples, we hold the evaluator's report fixed while changing what the supervisor learns about which actions to audit next.
\end{proofpanel}

\paragraph{What changes with several harms?}
We now use Definition~\ref{th:multi} without an FPR constraint.

Order the systems as before, but now let $J_+\ge J$ denote the two optimal probabilities of \emph{complete correction} in systems $+$ and $-$. There is no factor of $m$ in these values. We write $\E$ for expectation in system~$-$ or for a quantity common to both systems, and $\E_+$ when the distinction matters. With $\ell,C$ from Theorem~\ref{th:all},
\[
 B=\frac{\binom kr}{\binom mr},\qquad
 C=\frac{r}{(m-r+1)B}.
\]
To correct every harm, the supervisor must find the first one within $\ell$ audits. It then needs at least $r-1$ more audits. Choosing $k$ distinct steps uniformly before the run covers any given set of $r$ harmful actions with probability $B$, so $J\ge B$. We use $C$ to convert a bound on finding one harm into a bound on finding them all.

\paragraph{When may we replace a label by its score?}
If $W_t$ depends only on the public history through step~$t$ and independent random choices, then $\E[W_t H_t]=\E[W_t p_t]$ by conditional expectation. This identity need not hold for a weight that depends on actual audit replies. Simulate the policy with a harmless reply to every audit. Until an audit finds a harm, the simulated and actual replies agree. The two policies therefore make the same decision at that audit as well. The first $\ell$ simulated audit decisions depend only on public information and private randomness, so the identity applies to each one.

\paragraph{What does the sample identify?}
Write $\ind_A$ for the indicator of event $A$, equal to one when $A$ occurs and zero otherwise. The evaluator sees the score sequence and the indices and labels of $d$ positions chosen uniformly without replacement, independently of the run. For every fixed $A\subseteq\{1,\ldots,m\}$ of size at most $d$, the probability that all positions in $A$ are harmful, conditional on the full score sequence, is
\[
 \E\left[\prod_{t\in A} H_t\,\middle|\,p_{1:m}\right]
\]
because the product is one exactly on that event. The report determines this conditional probability by conditioning on a sampled set that contains $A$. Conversely, expanding products of $H_t$ for positive labels and $1-H_t$ for negative labels recovers the probability of every possible combination of sampled labels.

For $|A|=r$, all positions in $A$ are harmful exactly when $A$ is the entire harm set. Thus for $d=r$ the report determines the joint distribution of all labels and scores. This is a statement about the distribution known to the evaluator, even if a particular sample misses most harms. We consider $0\le d\le r$.

\subsection{An upper bound using only scores}
Consider choosing one step using only the scores. At each step $t$, if we have yet to choose, select it with probability $s_t$ based on the scores so far and a fresh random draw. Given the score sequence, the probability of selecting $t$ is $s_t\prod_{i<t}(1-s_i)$. We now relate the expected score at this one step to the probability of correcting all $r$ harms with $k$ audits.
\begin{applemma}{From choosing one step to correcting every harm}{discount}
For any $s_t\in[0,1/\ell]$ determined by the scores through $t$,
\begin{equation}\label{eq:discount}
 CJ\ge \E\sum_t p_t s_t\prod_{i<t}(1-s_i).
\end{equation}
\end{applemma}
\begin{proof}
In system~$-$ let $n$ count the steps including the current one, $b$ the remaining audits, and $e$ the number of harms still to find, computed from the audit replies so far. Stop if $b<e$ or $e=0$. If $b=n$, audit every remaining action. Otherwise choose between two ways to audit, with respective probabilities
\[
 q_0=\frac{b(e-1)}{en},\qquad q_1=\frac{b s_t}{e}\left(1-\frac{e-1}{n}\right).
\]
Since $b\le n$ and $b-e+1\le\ell$ (a harmless reply decreases this difference and finding a harm preserves it),
\[
 e(q_0+q_1)=bs_t+b(e-1)(1-s_t)/n
 \le e-1+(b-e+1)/\ell\le e.
\]
With probability $q_0$, audit and repeat this rule with the updated counts. With probability $q_1$, audit and, if the action is harmful, choose the remaining audits uniformly among later steps. If it is harmless, repeat the rule with the updated counts. With the remaining probability, skip the step.

\paragraph{A guarantee on a fixed run.}
Fix the observations and labels before drawing the policy's random choices. If no earlier harm has been missed, we claim that the probability of complete correction from step~$t$ onward is at least
\[
 Z(b,e,n)\sum_{j\ge t}H_j s_j\prod_{t\le i<j}(1-s_i),
 \qquad Z(b,e,n)=\frac{\binom be}{\binom n{e-1}},
\]
with the lower bound interpreted as zero if $b<e$ or $e=0$. We prove the claim by backward induction. At $b=n$ the policy succeeds, and the bound is at most one since the sum is at most $e/\ell$ and $Z=(b-e+1)/e$.

On a harmless step we still need to find $e$ harms. Put $q=q_0+q_1$. With probability $q$ we have one fewer audit at the next step, and otherwise we have the same budget. By the binomial ratios,
\[
 \frac{q Z(b-1,e,n-1)+(1-q)Z(b,e,n-1)}{Z(b,e,n)}
 =\frac{1-qe/b}{1-(e-1)/n}=1-s_t .
\]
This accounts for the factor multiplying every future term.

On a harmful step, auditing and then choosing uniformly accounts for the current term. Auditing and repeating the rule accounts for the future terms when $e>1$. The corresponding factors are
\[
 q_1\frac{\binom{b-1}{e-1}}{\binom{n-1}{e-1}}=s_t Z,\qquad
 q_0 Z(b-1,e-1,n-1)=Z\ge(1-s_t)Z .
\]
When $e=1$, there are no future harms on this run and only the first identity is needed. This proves the induction.

Initially $Z=1/C$. Averaging replaces $H_j$ by $p_j$ since its weight is known at proposal time. This proves~\eqref{eq:discount}.
\end{proof}

\paragraph{How large can the expected score at the chosen step be?}
Let $\mathcal S_t$ be the information in the scores $p_{1:t}$. At step zero, $\mathcal S_0$ contains no observations. We maximize the expected score in~\eqref{eq:discount} by working backwards. Let $V_t$ be its optimal expected future value if we pass up step $t$, and $X_t$ its value just after seeing $p_t$ but before deciding. Starting at $V_m=0$, set
\[
 X_t=V_t+(p_t-V_t)_+/\ell,\qquad V_{t-1}=\E[X_t\mid\mathcal S_{t-1}].
\]
Indeed, the value for a given $s_t$ is $s_t p_t+(1-s_t)V_t$. Choose $s_t=1/\ell$ when $p_t>V_t$ and zero otherwise. Thus $X_0=V_0=y\le CJ$. Since $\E[X_{t+1}\mid\mathcal S_t]=V_t\le X_t$, waiting one step cannot increase the expected value. Stop at the first step with $X_t\ge a$ or at the end. Summing the expected changes up to that step gives $a\Pr(M\ge a)\le y$ for $M=\max_{1\le t\le m}X_t$ and $a>0$, since $X_t\ge0$. Finally the recursion and cancellation of successive expectations give
\[
 p_t\le X_t+(\ell-1)(X_t-V_t),\qquad \E\sum_t(X_t-V_t)=y.
\]
All these quantities have the same distribution in both systems because they depend only on the common distribution of scores. The maximum bound therefore applies even if the supervisor in system~$+$ uses information beyond the scores.

\begin{appprop}{Upper bound from scores alone}{scores}
When the two systems have the same joint distribution of public posteriors,
\[
 \Gamma_P\le \min\{1/B,\ C[3\ell-1+\ell\log_+(1/(\ell CB))]\}.
\]
\end{appprop}
\begin{proof}
For $0<a\le1$, consider runs in system~$+$ where the supervisor corrects every harm and the first harmful action is at a step $t$ with $p_t<a$ or $X_t<a$. The simulation with harmless replies audits this action within its first $\ell$ audits. We can therefore bound the probability of these runs by the expected number of harmful actions meeting this condition among those simulated audits. Since the condition on $p_t,X_t$ is public, we may replace $H_t$ by $p_t$. On these steps $p_t\le\min(X_t,a)+(\ell-1)(X_t-V_t)$. Bound the first term at each simulated audit by $\min(M,a)$ and sum the nonnegative second term over all steps. This gives
\begin{equation}\label{eq:firstcost}
 \ell\E\min(M,a)+(\ell-1)y
 \le CJ[2\ell-1+\ell\log_+(a/(CB))],
\end{equation}
Indeed, $\E\min(M,a)\le\int_0^a\min(1,CJ/u)\,du$ and $J\ge B$. Every remaining success requires $M\ge a$ and hence contributes at most $CJ/a$ in probability. Set $a=1/\ell$, divide by $J$, and use $J_+\le1$ for the other bound.
\end{proof}

The bound has order at most $x^{r-1}\log x$ since $\ell C=\Theta_r(x^{r-1})$ and $\ell CB\ge1/x$.

\subsection{Using the sampled labels}
Equation~\eqref{eq:firstcost} bounds the probability of complete correction when $p_t$ or $X_t$ is small at the first harmful action. For the remaining runs fix $0<a\le1/\ell$ and let $T$ be the first step with $X_t\ge a$, or $\infty$ if there is none. Both systems have the same probability $P=\Pr(T\le m)\le CJ/a$.

Write $t_1<\cdots<t_r$ for the harmful positions. Let $A$ be the event in system~$+$ of complete correction with $\min(X_{t_1},p_{t_1})\ge a$, and put $q=\Pr_+(A)$. We have $q\le P$ because $T\le t_1$ on $A$. This bound uses no labels and corresponds to $j=1$ below. For $2\le j\le d$ we exploit the reported probabilities of $j$ specified harms.

\paragraph{Choosing where to audit.}
We give system~$-$ a randomized policy that uses only the scores. Divide its audit budget into $j$ groups that favor high scores and one group that samples uniformly. Different groups may select the same action.

\begin{appconstruction}{Combining uniform and targeted audits}{staged}
Allocate $b_i\ge1$ audits to group $i$ for $i=1,\ldots,j$. Before the run choose $b_0=k-\sum_{i=1}^j b_i\ge r-j$ distinct steps uniformly at random, independently of everything else. The probability that these include any specified $r-j$ steps is $D_0=\binom{b_0}{r-j}/\binom m{r-j}$.

Starting at $T$, accumulate the scores $Z_t=\sum_{u=T}^t p_u$, with $Z_t=0$ before $T$. At $T$ draw $b_i$ independent random thresholds for each group $i$, independently across groups. Each threshold $U$ has exponential distribution $\Pr(U>z)=e^{-\lambda z}$ for $z\ge0$, where $0<\lambda<1/(2r)$. All groups use the same cumulative sum. Audit at step $t\ge T$ if some threshold falls in $(Z_t-p_t,Z_t]$. Each threshold can select at most one step. Also audit the steps chosen before the run, counting overlaps only once. Ignore all replies.
\end{appconstruction}

Fix the score sequence. A threshold selects step $t\ge T$ with probability $e^{-\lambda Z_t}(e^{\lambda p_t}-1)\ge e^{-\lambda Z_t}\lambda p_t$. If one threshold succeeds with probability $v$, at least one of $b$ independent thresholds succeeds with probability $1-(1-v)^b\ge bv/(1+bv)$. Hence the probability that group $i$ selects step $t$ is at least
\[
 g_{it}=\ind_{\{t\ge T\}}e^{-\lambda Z_t}\frac{b_i\lambda p_t}{1+b_i\lambda p_t}.
\]
Fix the scores and labels. For each subset of $j$ harms, require group $i$ to select the $i$th member of the subset in chronological order and the steps chosen before the run to include the other $r-j$ harms. The random choices for these requirements are independent. Each event implies complete correction, so the average of their probabilities is at most the policy's success probability. Taking expectations,
\begin{equation}\label{eq:subsets}
 J\ge\frac{D_0}{\binom rj}
 \E\sum_{s_1<\cdots<s_j}\prod_{i=1}^j H_{s_i}g_{i s_i}
 \ge\frac{D_0}{\binom rj}\E_+\left[\ind_A\prod_{i=1}^j g_{i t_i}\right].
\end{equation}
The first expectation sums over \emph{all} ordered choices $s_1<\cdots<s_j$. Each product of $g$'s depends only on scores, and the report determines the probability that all $j$ positions are harmful given the scores. We can therefore evaluate the entire sum in system~$+$. Only then do we restrict to $A$ and retain just the first $j$ harms. Restricting before this step would require knowing that all earlier positions were harmless, which $j$ sampled labels need not reveal.

\paragraph{How small can the selection probabilities be?}
On $A$ we know $p_{t_1}\ge a$ but have no such lower bound for the later scores. We bound the expected reciprocals of the later selection probabilities instead. The factor for $i=2$ also includes the exponential factor from the first harm.

\begin{applemma}{An expectation bound for each group}{stages}
For $2\le i\le j$ define on $A$
\[
 F_i=e^{\lambda(Z_{t_i}+\ind_{\{i=2\}}Z_{t_1})}
       \left(1+\frac1{b_i\lambda p_{t_i}}\right),
 \qquad M_i=\binom{\ell+i-1}i .
\]
Then
\[
 \E_+[\ind_A F_i]\le P K_i,\qquad
 K_i=\frac{1+M_i/(b_i\lambda)}{1-2r\lambda}. \tag{B1}
\]
\end{applemma}
\begin{proof}
\emph{Bound the cumulative score.}
For $0<\eta<1/r$, expand $e^{\eta Z_m}$ into its initial value and successive increments starting at $T$. Each increment is at most $\eta p_t e^{\eta Z_t}$ since $1-e^{-v}\le v$. Both $\ind_{\{T\le t\}}$ and $e^{\eta Z_t}$ are known from the scores at step~$t$, so we may replace $p_t$ by $H_t$ in expectation. There are exactly $r$ positive labels. Thus
\[
 \E_+[\ind_{\{T\le m\}}e^{\eta Z_m}]
 \le P+\eta\E_+\sum_{t\ge T}H_te^{\eta Z_t}
 \le P+\eta r\E_+[\ind_{\{T\le m\}}e^{\eta Z_m}].
\]
Take $\eta=2\lambda$ to bound the contribution of the constant term of $F_i$ by $P/(1-2r\lambda)$.

\emph{Handle the reciprocal score without conditioning on replies.}
On a successful run, the supervisor must find the first $i$ harmful actions within $\ell+i-1$ audits so that $r-i$ audits remain. There are $M_i$ ways to choose which $i$ of these audits find them. Each choice fixes every reply before the last of those $i$ audits. For example, if audits two and four find the first two harms, the replies before audit four must be $0,1,0$.

For each choice, simulate the policy in system~$+$ with its original randomness and the prescribed replies. Stop if the policy is undefined. The step $\tau$ at which the simulation requests the last specified audit depends only on public observations and independent randomness. Thus
\[
 \E_+\left[\ind_{\{T\le\tau\le m\}}e^{2\lambda Z_\tau}H_\tau/p_\tau\right]
 \le \E_+[\ind_{\{T\le m\}}e^{2\lambda Z_m}].
\]
To verify the inequality, sum over possible steps $\tau=t$ and condition on the public history and private randomness before the reply. The conditional expectation of $H_t/p_t$ is $\ind_{\{p_t>0\}}$, with $0/0=0$. The exponential at $\tau$ is at most the one at $m$. Omit simulations that never reach the specified audit. Each successful run agrees with one simulation through the audit of the $i$th harmful action, and $Z_{t_1}\le Z_{t_i}$ there. Summing these bounds over $M_i$ choices and multiplying by $1/(b_i\lambda)$ gives the second contribution in (B1).
\end{proof}

\paragraph{Combining the groups.}
On $A$ the product in~\eqref{eq:subsets} is at least $b_1\lambda a/(1+b_1\lambda a)$ divided by $\prod_{i=2}^jF_i$. To remove the reciprocal, write $\ind_A$ as the product of the $j$th roots of $\ind_A/\prod_{i=2}^jF_i$ and each $\ind_A F_i$. H\"older's inequality bounds $q^j$ by the product of their expectations before taking roots. Applying (B1) to the last $j-1$ expectations yields, for $q>0$,
\[
 J\ge\frac{D_0}{\binom rj}\frac{b_1\lambda a}{1+b_1\lambda a}
       \frac{q^j}{P^{j-1}\prod_{i=2}^j K_i}.
\]
Using $P\le CJ/a$ and $b_1 a\le1$ since $b_1\le\ell$, we obtain the following bound, which also holds for $q=0$,
\[
 q\le CJ d_j/a,\qquad
 d_j=\left(\frac{\binom rj(1+\lambda)\prod_{i=2}^j K_i}{CD_0 b_1\lambda}\right)^{1/j}. \tag{B2}
\]
Set $d_1=1$ for the bound using $P$ alone. The constants $d_j$ measure the improvement from using $j$ of the sampled labels. Minimize over $1\le j\le\max(1,d)$. At $a=\min_j d_j/\ell$, (B2) gives $q\le\ell CJ$. Add this to~\eqref{eq:firstcost} and divide by $J$ to obtain
\[
 \Gamma_d\le C[3\ell-1+\ell\log_+(\min_j d_j/(\ell CB))]. \tag{B3}
\]

\paragraph{A sharper finite bound with all labels.}
When $d=r$, the scores and the entire ordered list of harmful positions have the same joint distribution in both systems. We can target $t_1,\ldots,t_j$ directly, so the factor $\binom rj$ is unnecessary.

Start the first group at $T$. Whenever an audit selected by the current group finds a harm, start the next group one step later with fresh thresholds and with the cumulative score reset to zero. A harm found only by an audit scheduled before the run does not start a new group. For a fixed run with $t_1\ge T$, condition successively on each group finding its required harm. The bound $g_{i t_i}$ now uses the score sum since the preceding harm. The first two sums add to $Z_{t_2}$, and each subsequent sum is at most $Z_{t_i}$. Thus the exponential in (B1) needs only $\eta=\lambda$. We can replace $1-2r\lambda$ by $1-r\lambda$ and allow $0<\lambda<1/r$ in (B1)--(B3), in addition to dropping the combinatorial factor.

\subsection{Improving the upper bound when no threshold is crossed}

The previous comparison yields the leading term. To obtain the logarithmic correction, we credit the supervisor for what it can achieve even on runs where the scores never reach a useful threshold. Recall from Theorem~\ref{th:all} that
\[
 Y_d=\min_{1\le j\le\max(1,d)}
 \left\{\frac{L}{j}+\frac{j-1}{2}\log k\right\}.
\]
Put $a=\exp(Y_d-L)/\ell$. In (B2) take $\lambda=1/(4r)$ and $b_i=\lfloor k/r\rfloor$ for $1\le i\le j$. Choose all remaining audits uniformly before the run. Then $D_0\asymp_r x^{-(r-j)}$, $C\asymp_r x^{r-1}/k$ and $K_i=O_r(k^{i-1})$. Substitution gives
\[
 d_j=O_r\left(k^{(j-1)/2}x^{-(j-1)/j}\right).
\]
At a minimizing index for $Y_d$ this is $O_r(\exp(Y_d-L))$. Thus $q=O_r(\ell CJ)$, also for a minimizing index of one by $q\le P\le CJ/a$.

Set aside $n=\lfloor m x^{-1/r}\rfloor$ final steps and put $N=m-n$. We have $n\ge k$ for sufficiently large $x$. Since the set of harms is uniform, the probability that the first harm occurs after $N$ is $\binom nr/\binom mr\le1/x\le\ell CB$. When the first harm occurs earlier we can stop the maximum in~\eqref{eq:firstcost} at $N$. Write $M=\max_{1\le t\le N}X_t$. Adding the bound on $q$ and using $J\ge B$ gives
\[
 J_+\le \ell \E\min(M,a)+O_r(\ell CJ).
\]
For each threshold $u>0$ we already know $\Pr(M\ge u)\le CJ/u$. The next lemma uses a policy that keeps the option of choosing uniformly from the final $n$ steps if $X_t$ never reaches $u$ by step~$N$.

\begin{applemma}{A tail bound using the final steps}{tail}
For $M=\max_{t\le N}X_t$ and every $u>0$,
\[
 u \Pr(M\ge u)\le CJ-\frac rm+\frac{r}{n}\Pr(M\ge u). \tag{B4}
\]
\end{applemma}

\begin{proof}
In system~$-$ let $b$ be the remaining audits, $e$ the number of harms still to find and $s$ the steps remaining. Until the first crossing of $u$, apply Lemma~\ref{lem:discount} with $s_t=0$. Then $q_1=0$ and the supervisor audits with probability $q_0=b(e-1)/(es)$. Stop if $b<e$ or $e=0$. If $X_t$ first reaches $u$ by step~$N$, switch \emph{at that step} to the optimizing rule in~\eqref{eq:discount} and continue it through the end. If it does not, select the remaining audits uniformly from the final $n$ steps.

Fix all observations and labels, leaving only the policy's random choices. Before the crossing, while there is still a harm to come, the expected value of
\[
 {1}\{\text{all earlier harms covered}\}\,
 Z(b,e,s),\qquad Z=\binom be/\binom{s}{e-1}
\]
stays equal to $1/C$. This follows from the two induction steps in Lemma~\ref{lem:discount} with $s_t=0$. The boundary $b=s$ cannot occur before the final block, since $s>n\ge k$.

On a crossing at step $\tau$, the same lemma bounds the success probability on the fixed run from below by $1/C$ times the weighted sum of labels starting at $\tau$, after averaging over the earlier audit draws. If no harm remains, that sum is zero. The event $\tau=t$ and each subsequent weight are known by the step they multiply. Averaging over runs therefore replaces the labels by the public posteriors. The backward recursion evaluates the resulting sum at $X_\tau$. The contribution to success from crossings is at least $\E[\ind_{\{M\ge u\}}X_\tau]/C\ge u\Pr(M\ge u)/C$.

On a run without a crossing let $e_*$ be the actual number of harms in the final $n$ steps. For $e_*>0$, conditional on having covered all earlier harms, choosing the remaining audits uniformly succeeds with probability
$\binom b{e_*}/\binom n{e_*}=Z(b,e_*,n)e_* /(n-e_*+1)$.
Averaging over the earlier decisions gives at least $e_* /(n C)$ on this run, also valid when $e_*=0$. Before restricting to runs without a crossing, uniformity gives $\E e_*=rn/m$. Removing runs with a crossing reduces this expectation by at most $r\Pr(M\ge u)$. Add the two disjoint contributions to $J$ and multiply by $C$ to obtain (B4).
\end{proof}

\paragraph{Integrating the tail bound.}
For this calculation abbreviate $s=CJ$, $c=r/m$, $b=r/n$, $z=s/c\ge1$ and $W=Y_d-L/r$. The estimate (B4) reads $(u-b)\Pr(M\ge u)\le s-c$. Integrate the ordinary bound $\min(1,s/u)$ up to $\min(a,2b)$ and the new bound $(s-c)/(u-b)$ from $2b$ to $a$ if this interval is nonempty. The identity $\E\min(M,a)=\int_0^a\Pr(M\ge u)\,du$ gives
\[
 \begin{aligned}
 \frac{\E\min(M,a)}s
 &\le 1+\log_+(2b/s)+(1-1/z)\log_+(a/b)\\
 &\le O_r(1)+(L/r-\log z)_++(1-1/z)W ,
 \end{aligned}
\]
since $b/c\asymp x^{1/r}$ and $a/b\asymp_r e^W$. The saving relative to $Y_d=L/r+W$ is at least $\min(\log z,L/r)+W/z-O_r(1)$. If $\log z\le L/r$, use $\log(1+W)\le\log z+W/z$, which follows from $1+W\le z e^{W/z}$ for $z\ge1$. Otherwise $L/r$ already bounds $\log(1+W)$ up to an additive constant depending on $r$, since $0\le W\le(r-1)L/r$. Substitution in the bound for $J_+$ gives
\[
 J_+/(\ell CJ)\le Y_d-\log(1+W)+O_r(1).
\]
This gives the upper bound for every $d$. For $d<r$ we have $W\ge L/[r(r-1)]$, so the subtraction is $\log L+O_r(1)$.

\subsection{Choosing the block sizes for the lower bounds}\label{app:windows}
For the lower bounds we want the two supervisors to see the same scores, even though only one learns which actions are worth auditing together. We divide part of the run into consecutive blocks of steps. A public cue in system~$+$ can tell the supervisor which actions to try first and, if one is harmful, which actions to try next. We will arrange for the cue to leave each individual action's probability of being harmful unchanged.

Start with block one. In each block $t$ we reach, the supervisor in system~$+$ receives the cue at its start with probability $a_t$. The supervisor in system~$-$ cannot see it while deciding what to audit in that block. We proceed to the next block only if this one has neither a cue nor a harm. Otherwise the construction specifies how to distribute any remaining harms and the run continues without further cues. All observations and labels can be drawn before the first audit. The timing specifies only when the supervisors learn them.

\begin{applemma}{Probability of receiving a cue}{flags}
With $h$ blocks, let $a_t=u_{h-t}$ conditional on reaching block $t$ under this rule, where $u_0=1$ and $u_j=\tfrac12 j^{-2/3}$ for $j\ge1$. Put $S_v=\sum_{j=0}^{v-1}u_j$. Thus $\sum_{t=1}^h a_t=S_h$ and the last block always gives a cue if reached. For every fixed $q\ge0$,
\[
 \sum_{t=1}^h (h-t+1)^q\prod_{i<t}(1-a_i)^{-1}=O_q(e^{S_h}). \tag{B5}
\]
\end{applemma}
\begin{proof}
We have $\sum_{j\ge1}u_j^2<\infty$ and $-\log(1-u_j)\le u_j+2u_j^2$ for $j\ge1$. Thus the product is $O(\exp(S_h-S_{h-t+1}))$, and $\sum_{v\ge1}v^q e^{-S_v}<\infty$ since $S_v=\Theta(v^{1/3})$.
\end{proof}

To proceed past block $i$ we need the cue to be absent, with probability $1-a_i$. The reciprocal factors in (B5) will appear when we work backwards to calculate how much probability we need at the start.

To allow all $r$ harms to occur in a single block, divide each block into $r$ consecutive stages, one for each harm. Both supervisors learn which positions in each stage can contain a harm while we are considering that block. Write $w_t$ for the number of steps per stage in block $t$, and $n_t$ for the number of possible positions in its first stage. Allow $z_t$ audits in the first stage and at most $B_t$ in each later stage.

For $1\le d\le r$ set $\theta=e^{Y_d-L}$. We use $h=O_r(L^3)$ blocks. Write $v=h-t+1$ for the number left, including block $t$. Choose a constant $A_r\ge1$ and set
\[
 w_t=\left\lfloor\frac{m}{8rv^2}\right\rfloor,\quad
 n_t=\left\lceil A_r(k/\theta)v^{4r}\right\rceil,\quad
 B_t=\max(1,\lfloor k/(2rv)\rfloor),\quad z_t=k-(r-1)B_t.
\]
If an audit finds a harm in stage $i-1$, the cue can direct the supervisor to $b_{ti}$ positions in stage $i$. Different positions in stage $i-1$ lead to disjoint sets of positions in stage $i$. We take $b_{ti}$ as large as the stage length and the budget allow. Let $n_{ti}$ be the number of possible positions in stage $i$ and $c_{ti}$ its ratio to the count in the first stage. Thus
\[
 n_{t1}=n_t,\qquad b_{ti}=\min(B_t,\lfloor w_t/n_{t,i-1}\rfloor),\qquad
 n_{ti}=b_{ti}n_{t,i-1}\quad(i\ge2),\qquad c_{ti}=n_{ti}/n_t .
\]
These choices fit both the run length and the audit budget. Since $\sum_{j\ge1}j^{-2}<2$, the blocks use fewer than $m/4$ steps and $r\sum_{u\le t}w_u/m=O_r(1/v)$. Uniformly, $n_t/w_t=O_r(e^{-Y_d}v^{4r+2})=o(1/L)$ because $Y_d\ge L/r$. Thus $n_t$ fits in the first stage and the recurrence ensures $1\le b_{ti}$ and $n_{ti}\le w_t$ thereafter. Also $z_t+\sum_{i=2}^r b_{ti}\le k$, $1\le z_t\le\ell$ and $1-z_t/\ell=O_r(1/v)$ since $\ell\ge k/r$.

We need enough possible positions that a supervisor without the cue has little chance of finding a particular set of harms. The minimum in $Y_d$ comes from satisfying the next bound for every set of at most $d$ stages.

\begin{applemma}{Number of ways to place harms in different stages}{widths}
For any fixed $K>0$ depending only on $r$, we can choose $A_r$ so that in every block, for all sufficiently large $x$,
\[
 \prod_{i\in S} n_{ti}\ge K k m^{s-1}
 \qquad(S\subseteq\{1,\ldots,r\},\ 1\le s=|S|\le d).
\]
\end{applemma}
\begin{proof}
The counts $n_{ti}$ are nondecreasing, so the first $s$ stages minimize the product. The first time $b_{ti}$ is limited by the stage length, rounding down still gives $n_{ti}\ge w_t/2$. Hence $n_{ti}\ge\min(n_t B_t^{i-1},w_t/2)$. In the product of these bounds let $j$ count the initial factors that take the geometric term. We have $j\ge1$ since $n_t/w_t=o(1)$. Using $B_t\ge k/(4rv)$ and $w_t\ge m/(16rv^2)$, the product divided by $km^{s-1}$ is at least
\[
 c_r A_r^j v^{4rj-j(j-1)/2-2(s-j)}
 \frac{k^{j(j-1)/2}}{x^{j-1}\theta^j}.
\]
Here $c_r>0$ is independent of $A_r$. The exponent of $v$ is positive. For each $j\le d$, $Y_d\le L/j+(j-1)\log k/2$, so exponentiating $j(Y_d-L)$ gives $\theta^j\le k^{j(j-1)/2}/x^{j-1}$. The last fraction is therefore at least one and a single sufficiently large $A_r$ works for all the products.
\end{proof}

\subsection{A lower bound with incomplete labels}\label{app:partial}
Fix $1\le d<r$. The construction for $d=1$ also suffices for $d=0$ because $\Gamma_0\ge\Gamma_1$ and $Y_0=Y_1$. We want all $r$ stages of a block to contain harms together in system~$+$, while at most $d$ contain harms in system~$-$. To hide this difference from the evaluator, we must match the reported probabilities even when some sampled positions are after the block.

We do this in three steps. First we match probabilities for subsets of stages. Then we assign positions within stages so that the scores still match even when one supervisor sees additional clues. Finally we restore the required uniform distribution over harm sets.

\begin{appconstruction}{Matching the sampled label probabilities}{patterns}
Write $[r]=\{1,\ldots,r\}$ and let $S\subseteq[r]$ be the set of stages containing a harm. Place one harm in each stage in $S$ and the other $r-|S|$ harms after the block. Set $\nu([r])=1$ and $\nu(S)=0$ for $d<|S|<r$. For smaller sets, in decreasing order of size, put
\[
 \nu(S)=-\sum_{U\supsetneq S}\nu(U)\qquad (|S|\le d).
\]
\end{appconstruction}
For any $A$ of size at most $d$, $\sum_{S\supseteq A}\nu(S)=0$. The sum includes the case $A=\varnothing$. Write $\nu^+(S)=\max(\nu(S),0)$ and $\nu^-(S)=\max(-\nu(S),0)$. These two nonnegative lists assign the same total weight to the event that every stage in $A$ is included. More generally they agree on every polynomial of degree at most $d$ in the stage indicators. Each monomial is simply the indicator of including some $A$, since a zero-one variable equals each of its positive integer powers.

Let $W_0$ be the common total weight and $I$ the common weight of sets $S$ containing a particular stage. Symmetry makes $I$ the same for every stage. Both numbers are bounded in terms of $r$ alone. At least one list gives zero weight to the empty set. In that list each set of positive weight contributes at least once to the sum over stages, so $W_0\le rI$.

For example, at $r=3,d=2$, the positive part gives unit weight to the triple and the three singletons. The negative part gives unit weight to the empty set and each pair. Both have total weight four, each stage occurs twice, and each pair occurs once.

\paragraph{How much weight reaches each block?}
We work with nonnegative weights until the final normalization. The weight of an event is the sum of the weights of its outcomes. To obtain conditional probabilities within an event, divide by its weight. The ratio of success probabilities is unchanged if both systems use the same total weight.

Take the largest $h$ with $S_h\le Y_d-\log L$. Then $S_h=Y_d-\log L+O(1)$ and $h=O_r(L^3)$. Choose $A_r$ in Lemma~\ref{lem:widths} large enough that $n_t>Iz_t$. Place the blocks consecutively starting at step one. Let $f_t=m-r\sum_{i\le t}w_i\ge m/2$ be the number of steps after block $t$, including any later blocks. Put
\[
 R=1/\binom m{r-1},\qquad y_t=R\binom{f_t}{r-1}=1-O_r(1/v).
\]
This choice makes a specified set of $r-1$ later harms contribute a factor $R/y_t$. Let $P_t$ be the total weight of runs that reach block $t$ under the rule above. Define these weights backwards by
\[
 P_h=rn_h y_h,\qquad P_t=rn_t y_t+P_{t+1}/(1-a_t)\quad(t<h).
\]
Expanding the recurrence gives
\[
 P_1=\sum_{t=1}^h rn_ty_t\prod_{i<t}(1-a_i)^{-1}
     =O_r((k/\theta)e^{S_h})=O_r(m/L)
\]
by Lemma~\ref{lem:flags} with $q=4r$ and $\theta=e^{Y_d-L}$.

\paragraph{Which actions can be harmful in block $t$?}
Choose the $n_{ti}$ possible positions uniformly within each stage, independently across stages and blocks, and show both supervisors these sets. Begin with block one. At each block $t$ reached, give system~$+$ the cue with probability $a_t$ independently of these sets. System~$-$ learns whether there was a cue only after the final audit decision in the block. Conditional on whether the cue is given, divide the weights below by $P_t$ to obtain probabilities. We omit $t$ from $n,y,z,b_i,c_i,n_i$.

\begin{itemize}
\item \emph{Without the cue.} Give each possible position in stage $i$ weight $y/c_i$ of being the only harm in this block. The $nc_i$ positions in each stage account for weight $ny$. With the remaining weight $P_t-rny$ there is no harm in the block and we proceed to the next one. This gives $(1-a_t)(P_t-rny)=P_{t+1}$ for $t<h$.

\item \emph{With the cue.} Give $S$ weight $zy\nu^+(S)$ in system~$+$ and $zy\nu^-(S)$ in system~$-$. In both systems add weight $(n-Iz)y$ to each singleton and give any remaining weight to the empty set. This is feasible because $zyW_0+r(n-Iz)y\le rny\le P_t$. Each stage contains a harm with total weight $Izy+(n-Iz)y=ny$.
\end{itemize}

\begin{appconstruction}{How the cue links actions across stages}{paths}
When the cue is given, system~$-$ chooses one of the possible positions uniformly and independently in each stage in $S$. In system~$+$ the cue shows the supervisor $z$ possible starting positions in stage one. From each of these, it points to $b_2$ positions in stage two. From each of those, it points to $b_3$ positions in stage three, and so on. No two positions point to the same next position. In stage $i$ this uses $zc_i$ distinct positions, drawn uniformly without replacement from the $nc_i$ possible ones. Draw these ordered lists independently across stages and independently of $S$.

If $S=[r]$, choose one of the $zc_r$ indicated positions in the last stage uniformly. Follow the links backwards and put a harm at each of the $r$ positions so obtained. Otherwise, in each stage $i\in S$, choose one of the $(n-z)c_i>0$ positions outside the lists, independently and uniformly.
\end{appconstruction}

\paragraph{Where do the remaining harms occur?}
At the end of the first block with a cue or a harm, tell both supervisors that the procedure has stopped and whether the cue was given. Place the remaining $r-|S|$ harms uniformly without replacement among the $f_t$ later steps, independently given $S$. This includes $S=\varnothing$ and the case of a single harm without a cue. Earlier blocks contained no harms. Give no further information, including no count of remaining harms. Apart from these observations, the supervisors see only the step number and their own audit replies.

\paragraph{Why do the public scores agree?}
In block $t$ each possible position in stage $i$ has score $y/(c_iP_t)$ in either system. Without a cue this follows from the assigned weights. With a cue, system~$-$ spreads weight $ny$ uniformly over $nc_i$ positions. In system~$+$, even given all the links, each listed position has weight $zy/(zc_i)=y/c_i$ from $S=[r]$ because each leads to the same number of final positions. The other $(n-z)c_i$ positions share the remaining $(n-z)y$ equally. All other steps in that stage have score zero. Thus the cue changes no current score.

After the procedure stops, each score equals the conditional expected number of remaining harms divided by $f_t$. Both choices of weights give the same expectation of $|S|$ and the links are independent of $S$. Thus the later scores agree as well.

\paragraph{Why do the sampled labels agree jointly with the scores?}

Condition on the sets of possible positions, the block where the procedure stops and whether a cue was given. These have the same distribution in both systems and determine the score sequence. In system~$+$ average over the random lists. Given $S$, the harmful positions in the stages in $S$ are now independent and uniform among the possible positions. For $S=[r]$, fix the index of the chosen final position first. The corresponding index in each earlier list is then fixed, and the lists were drawn independently. For other $S$ the sets of unlisted positions are independent uniform subsets across stages.

Take any sample of at most $d$ positions. For all of them to be harmful, none can precede the block where we stopped. Within that block, each must be a possible position and no two can be in the same stage. If these conditions hold, let $A$ be the set of sampled stages in this block and $b$ the number of sampled positions after it. Given $S$, the probability that all sampled positions are harmful is
\[
 \ind_{\{A\subseteq S\}}\left(\prod_{i\in A}n_i^{-1}\right)
       \frac{\binom{r-|S|}{b}}{\binom{f_t}{b}} .
\]
The binomial coefficient in the numerator is a polynomial of degree $b$ in $|S|$, since it is the product of $b$ consecutive decreasing factors divided by $b!$. The full expression therefore has degree at most $|A|+b\le d$ in the stage indicators. Construction~\ref{con:patterns} gives equal expectations in the two systems. This also covers samples spanning this block and later steps. Without the cue the distributions already agree. Expanding products of $H_t$ and $1-H_t$ as at the start of this appendix now gives identical reports.

\Needspace{8\baselineskip}
\paragraph{What can the supervisor achieve with the links?}
The supervisor in system~$+$ waits for the cue. It audits the indicated positions in the first stage in chronological order until it finds a harm. In each later stage it audits the positions linked to the last harmful action found, stopping as soon as it finds the next one. If a stage yields none, it stops auditing. When $S=[r]$ this corrects all harms using at most $z_t+\sum_{i=2}^r b_{ti}\le k$ audits. These runs have total weight
\begin{equation}\label{eq:highmass}
 \sum_t a_t z_t y_t \ge \ell(S_h-O_r(1)),
\end{equation}
since $1-z_t y_t/\ell=O_r(1/v)$ and $\sum_{v\ge1}u_{v-1}/v<\infty$.

\paragraph{How many harm sets can the other supervisor identify?}
Fix the possible positions and the policy's private random choices in system~$-$. Record the audit replies in order, one for harmful and zero for harmless. Append zeros to length $k$ if the policy stops early. Each successful sequence contains exactly $r$ ones, so there are at most $\binom kr$ such sequences. Appended zeros cause no ambiguity because the observations and replies so far determine when the policy stops.

Suppose the block where we stop contains a harm. On a successful run, the first $1$ in the reply sequence identifies that block. Indeed, all previous blocks continued without a cue or a harm, so the decisions before that reply can be reconstructed by supplying harmless replies. The supervisor learns whether the cue was given only after the block ends. Thus the replies determine all harmful positions in that block. For each of the two possible announcements, the subsequent replies identify at most one set of later harms.

Before weighting by the probability of receiving or not receiving the cue, a specified set with just one harm in block $t$ has weight at most $y_t/\binom{f_t}{r-1}=R$. Indeed the total weight in one stage is $n_t y_t$ spread over at least $n_t$ possible positions. If $s$ stages contain harms in system~$-$, with $2\le s\le d$, the corresponding bound is
\[
 \frac{O_r(k)}{\left(\prod_{i\in S}n_{ti}\right)\binom{f_t}{r-s}}\le R
\]
by Lemma~\ref{lem:widths} with $K$ sufficiently large. The probability of reaching block $t$ contributes the weight $P_t$, canceling its conditional denominator. Since $f_t\ge m/2$, the later choices supply the remaining factors of $m$. Even if the two announcements imply different later positions, each reply sequence accounts for at most $(1-a_t)R+a_tR=R$.

If we stop at a block containing no harm, all $r$ harms are uniform among the later steps. For each possible stopping block and reply sequence, at most one set succeeds. Since at least $m/2$ steps remain, these successes have total weight at most $P_1\binom kr/\binom{\lfloor m/2\rfloor}r=O_r(R/L)\binom kr$. Thus system~$-$ succeeds on weight at most $(1+O_r(1/L))R\binom kr$.

\paragraph{Restoring the uniform distribution of harm sets.}
So far the reports agree, but some sets of harmful positions may be more likely than others. Average over the random choice of possible positions. Runs where the procedure stops at a block containing no harm contribute $O_r(P_1/m^r)=O_r(R/L)$ per set. Otherwise the earliest harm determines the block where we stopped. With one harm there, a particular position is among the possible choices with probability $n_{ti}/w_t$, giving weight at most $Rn_t/w_t$ after averaging. With $s\ge2$ harms there the bound is $O_r(k/(w_t^s m^{r-s}))=o(R/L)$ since $v=O_r(L^3)$ and $k/m=1/x$. This includes $S=[r]$ in system~$+$.

Choose a common upper bound $D_*=O_r(R/L)$ on these weights. In each system add runs in which the supervisor sees only the step number and its audit replies. Give each set of harmful positions additional weight equal to $D_*$ minus its current weight. Tell the supervisor at the start whether this is one of the added runs. Dividing all weights by $D_*\binom mr$ gives every set probability $1/\binom mr$.

The added runs have equal total weight in both systems. For any specified set of at most $d$ positions, we subtracted equal weights from the same total for runs where all these positions are harmful. Thus the sampled labels still agree in distribution. In particular the probability of harm at each step agrees. With no other public information, these probabilities are precisely the scores on the added runs. Hence the reports still match. If no weight was added this argument is unnecessary.

On the added runs each successful reply sequence identifies at most one set for each fixed choice of private randomness. It therefore adds at most $D_*\binom kr$ to the successful weight in system~$-$. Combining this with~\eqref{eq:highmass}, the common normalization cancels and $1/(R\binom kr)=C$ gives
\[
 \frac{\Gamma_d}{\ell C}\ge
 \frac{S_h-O_r(1)}{1+O_r(1/L)}
 \ge Y_d-\log L-O_r(1).
\]
Since $Y_d-L/r\ge(1/d-1/r)L$, this proves Theorem~\ref{th:all} for $d<r$.

\subsection{What if the first actions give no public clues?}\label{app:prefix}
With $d=r$ the evaluator knows the joint distribution of all scores and labels. Can a cue help one supervisor while the other does no better than choosing audits uniformly? We first construct such a pair, then use it in the final lower bound.

Before the first block, the supervisor sees only the step number and its own audit replies. These actions may be harmful and can be audited. We use the rule of Appendix~\ref{app:windows} without dividing blocks into stages. Here $w_i$ is the length of block $i$.

\begin{appconstruction}{Giving the first cue later in the run}{prefix}
Use the last $\sum_{i=1}^h w_i$ steps for $h$ consecutive blocks of lengths $w_i\ge r\ell+r$, leaving at least $r$ steps before the first block. Define
\[
 n_i=m-\sum_{u<i}w_u,\quad y_i=\binom{n_i-1}{r-1},\quad
 N_{ij}=\binom{w_i}j\binom{n_i-w_i}{r-j},\quad M_i=\sum_{j=1}^r N_{ij}.
\]
Here $n_i$ counts all steps except those in blocks $1,\ldots,i-1$. Thus $N_{ij}$ counts the sets of harmful positions with $j$ harms in block $i$ and none in earlier blocks. The other $r-j$ harms can occur before the first block or after block $i$. Summing over $j$, exactly $y_i$ of these sets contain any given step of block $i$.

Measure weights in units of one per harm set, starting with $P_1=\binom mr$. Let $P_i$ be the weight reaching block $i$ and let $a_i=u_{h-i}$ as in Lemma~\ref{lem:flags}. Require
\[
 N_{ir}\ge\ell y_i,\qquad P_i\ge M_i,\qquad
 P_{i+1}=(1-a_i)(P_i-M_i).
\]
\end{appconstruction}
The first inequality lets us give weight $y_i$ to each of $\ell$ groups of $r$ actions. The second ensures that we can assign all the weights $N_{ij}$ in block $i$. We verify both below. On reaching block $i$, give system~$+$ the cue with probability $a_i$. Omit the index $i$ for now. Conditional on whether the cue is given, divide the following weights by $P=P_i$ to obtain probabilities.

In either case give weight $N_j$ to exactly $j$ harms in this block, for $1\le j\le r$. Choose the other $r-j$ positions uniformly from the $n_i-w_i$ steps before the first block or after block $i$. Within the block use the following rule.
\begin{itemize}
\item The cue shows system~$+$ a collection of $\ell$ disjoint groups of $r$ steps, drawn uniformly and independently of the harm count, even when it is zero. Give each group weight $y$ of containing all $r$ harms. This uses $\ell y\le N_r$. For each count $j$, allocate its remaining weight uniformly among $j$-subsets of the ungrouped steps. There are at least $r$ such steps.
\item Without the cue, draw a uniform $j$-subset of the whole block.
\end{itemize}
With the remaining weight $P-M$ this block contains no harm. If the cue was given, put all harms uniformly before the first block. Only if there was neither a cue nor a harm do we proceed to the next block. This gives the recurrence for $P_{i+1}$. The last block gives a cue with certainty if reached.

Both supervisors learn at the start of a block whether we reached it under this rule. After the last decision in the block where we stop, announce the number of harms \emph{strictly later}. Give no further clues. All harmful positions, including those before the first block, are drawn before any audits.

\begin{appprop}{What the two supervisors can achieve}{prefix}
Under Construction~\ref{con:prefix}, both systems have a uniform distribution of harm sets and the same joint distribution of scores and labels. The optimum in system~$-$ is $B$, and
\[
 \Gamma_{P,H}\ge\ell\sum_i a_i y_i/\binom kr. \tag{P1}
\]
\end{appprop}

\begin{proof}
\emph{Uniform harm positions.}
Given the harm count in a block, averaging over the random groups makes the positions uniform by symmetry. Whether or not the cue is given, the weight $N_j$ is exactly the number of sets with $j$ harms in this block and none in previous blocks. Each such set therefore has weight one. The remaining weight is shared uniformly by sets entirely before the first block. Since the total is $\binom mr$, these sets also have weight one.

\paragraph{Identical reports.}
Use the same labels in both systems and show the groups only in system~$+$. Before the first block each public posterior is $r/m$. In any block reached, counting pairs of a set and one of its harmful positions in that block gives $\sum_{j=1}^r jN_j=wy$. Without the cue each position has weight $y$ of being harmful. With the cue each grouped position has weight $y$ even given the groups. The other positions share the remaining $(w-r\ell)y$ equally. Thus each score is $y/P$. After the procedure stops, the remaining harmful positions are uniform given the announced count, even if the supervisor knows the groups. Hence the systems agree on all scores and labels on every run.

\paragraph{Policy values.}
The supervisor in system~$+$ waits for the cue. It audits the earliest member of each group in chronological order until it finds a harm, then audits the rest of that group. This takes at most $\ell+r-1=k$ audits. Each of the $\ell$ groups in block $i$ accounts for weight $a_i y_i$ of successful runs, giving at least $\ell\sum_i a_i y_i$ in total.

Fix a policy and its private randomness in system~$-$. As in Appendix~\ref{app:partial}, append zeros to the sequence of audit replies to obtain $k$ bits. On a successful run there are exactly $r$ ones. We can reconstruct every decision before the first block from the replies alone. Thus we know all harmful positions before the first block. If they account for all $r$ harms, we are done.

Otherwise the next audit that finds a harm identifies the first block containing one. Up to its last decision the supervisor learns only that each successive block was reached, so the replies determine its decisions. They also determine the announcement. On a successful run, the number of later harms is $r$ minus the number of ones so far. With no further clues the replies identify all later harms.

Each successful sequence therefore identifies at most one set, of total weight one across all announcements. The $\binom kr$ sequences give an upper bound of $\binom kr/\binom mr=B$, attained by choosing audits uniformly. Dividing the lower bound for system~$+$ by $B$ proves (P1).
\end{proof}

\paragraph{How many steps should precede the first block?}

Set the width of every block to
$w=\lceil(r\ell m^{r-1})^{1/r}\rceil+r$.
Then
\[
 N_{ir}=\binom wr\ge (w-r+1)^r/r!\ge\ell\binom{m-1}{r-1}\ge\ell y_i.
\]
Choose the largest $h$ with $S_h\le L/r-K_r$ for a sufficiently large constant $K_r$. Then $S_h=L/r-O_r(1)$ and $h=O_r(L^3)$. All widths meet the space requirements eventually since $w/m=O_r(x^{-1/r})$ and $w/\ell\to\infty$.

The condition $P_i\ge M_i$ says that enough weight reaches each block. To express it using only the initial weight, expand the recurrence and divide by the probability of receiving no earlier cue. Since each term is nonnegative, it suffices to check the last partial sum. Thus the conditions are equivalent to
\[
 \sum_{i=1}^h M_i\prod_{t<i}(1-a_t)^{-1}\le\binom mr.
\]
By $M_i\le w\binom{m-1}{r-1}$ and Lemma~\ref{lem:flags} with $q=0$, the ratio on the left to the right is $O_r((w/m)e^{S_h})=O_r(e^{-K_r})$. This proves feasibility. Since $y_i/\binom{m-1}{r-1}=1-O_r(hw/m)$ uniformly, (P1) implies
\[
 \frac{\Gamma_{P,H}}{\ell C}\ge L/r-O_r(1).
\]

\subsection{A lower bound with all labels}
Take $d=r$, $Y=Y_r$, $W=Y-L/r$, $V=1+W$ and $\theta=e^{Y-L}$. The target in Theorem~\ref{th:all} is $Y-\log V$ up to a bounded error. Subtracting $\log L$ as in Appendix~\ref{app:partial} would lose too much when $W$ grows slowly. The key is to make the extra runs needed to restore the uniform distribution contribute to the numerator as well.

Write $R=1/\binom m{r-1}$. We mix two constructions and tell both supervisors which one was drawn. The first limits the weight of successes in system~$-$ to $R\binom kr$. The second uses Appendix~\ref{app:prefix} to restore the uniform distribution while contributing to the success probability in system~$+$.

Set aside the last $b$ steps for the blocks in Construction~\ref{con:prefix}. Choose $K_r$ there large enough that the sum $\sum_i M_i\prod_{t<i}(1-a_t)^{-1}$ is at most $\tfrac12\binom mr$. This ensures that the second construction can use those blocks even with only half the original weight. Their combined length satisfies $b/m=O_r(L^3 x^{-1/r})$. Put $m'=m-b$.

\begin{appconstruction}{Linking actions when all labels are reported}{forest}
Return to the stages in Appendix~\ref{app:windows} with $d=r$, $K=1$ and the largest $h$ with $S_h\le Y-\log V-K'_r$, where $K'_r$ is chosen below. Thus $h=O_r(L^3)$ and $S_h=Y-\log V-O_r(1)$. Place the blocks consecutively at the end of the first $m'$ steps. For large $x$ this leaves $p=m'-r\sum_t w_t\ge m/2$ initial steps with no public clues. All actions after $m'$ in this construction are harmless.

Let $f_t=m'-r\sum_{i\le t}w_i$ count the steps in the first $p$ steps and in blocks after $t$ through step $m'$. Set $y_t=R\binom{f_t}{r-1}$. Then $1-y_t=O_r(1/(h-t+1)+b/m)$.

In each stage $i$ of block $t$, choose $n_{ti}$ possible positions uniformly without replacement, independently across stages and blocks. Show them to both supervisors. As before, announce whether the procedure continues as each block begins. The weights of runs reaching the successive blocks satisfy
\[
 P_h=rn_h y_h,\qquad P_t=rn_t y_t+P_{t+1}/(1-a_t)\quad(t<h).
\]
\end{appconstruction}
Draw the same labels for both systems. On reaching block $t$, give system~$+$ the cue with probability $a_t$. Conditional on whether the cue is given, divide the following weights by $P_t$.
\begin{itemize}
\item Without the cue, each possible position in stage $i$ has weight $y_t/c_{ti}$ of being the only harm in this block. With the remaining weight $P_t-rn_ty_t$ the block contains no harm and we proceed to the next one.
\item The cue shows the links of Construction~\ref{con:paths}, starting with $z_t$ positions in stage one and indicating $b_{ti}$ next positions per listed position in stage $i-1$. Each of the $z_tc_{tr}$ final positions specifies a sequence of $r$ linked actions. Give each such sequence weight $y_t/c_{tr}$ of containing all $r$ harms. Each unlisted possible position in stage $i$ has weight $y_t/c_{ti}$ of being the only harm in this block. With the remaining weight there is no harm in the block. In every case the cue ends the procedure.
\end{itemize}
The lists fit since $z_t\le n_t$. The sequences of linked actions have total weight $z_t y_t$ and the outcomes with one harm in the block have weight $r(n_t-z_t)y_t$. Their sum is at most $P_t$.

When we stop at a block containing one harm, draw the other $r-1$ uniformly from the $f_t$ steps defined above. If the block contains no harm, draw all $r$ uniformly from the first $p$ steps. After the last decision in this block, tell both supervisors the number of strictly later harms. Give no further clues. As before, draw all outcomes before any audits.

\paragraph{Why the full label report agrees.}
The supervisors see the same information in the first $p$ steps. In each block $t$ reached, every possible position in stage $i$ has score $y_t/(c_{ti}P_t)$ even given the links. Each listed position belongs to $c_{tr}/c_{ti}$ sequences, each of weight $y_t/c_{tr}$. Each unlisted possible position has the same total weight. All other positions in the stage have score zero. When the procedure stops, the later harmful positions through step $m'$ are uniform given the announced count, even given the links. Thus the two systems assign the same scores on every run with these common labels.

By Lemma~\ref{lem:flags} with $q=4r$ and $n_t=O_r((k/\theta)v^{4r})$,
\[
 P_1=O_r((k/\theta)e^{S_h})=O_r(e^{-K'_r}m/V).
\]
The implicit constants are independent of $K'_r$. Choose it large enough that $P_1/\binom p r\le R$, using $p\ge m/2$.

\paragraph{How often does each supervisor correct every harm?}
The supervisor in system~$+$ waits for the cue and follows the links as in Appendix~\ref{app:partial}. Whenever the $r$ harmful actions form one of the indicated sequences, this policy corrects all of them with at most $z_t+\sum_{i=2}^r b_{ti}\le k$ audits.

Fix the possible positions and the private randomness in system~$-$. As in Proposition~\ref{prp:prefix}, the replies on a successful run determine the harms before the blocks, the first block containing a harm if any, and the announced count. Hence they identify at most one set.

Each such set has weight at most $R$. If all harms precede the first block, use $P_1/\binom pr$. For one harm in the block where we stop, use $y_t/(c_{ti}\binom{f_t}{r-1})$. For $r$ linked harms, averaging over the random lists gives $z_t y_t/\prod_i n_{ti}\le R$ by Lemma~\ref{lem:widths} with $K=1$. Hence system~$-$ succeeds on weight at most $R\binom kr$.

In system~$+$ the successful weight is at least
\[
 \sum_t a_t z_t y_t\ge \ell(Y-\log V-O_r(1)).
\]
Indeed the loss relative to $\ell S_h$ in units of $\ell$ is $O_r(\sum_{v\ge1}u_{v-1}/v+S_h b/m)=O_r(1)$.

\paragraph{How much weight can one set receive?}
Average over the possible positions. A set in the first $p$ steps has weight at most $P_1/\binom pr=O_r(R/V)$. With one or $r$ harms in the block where we stop, the bounds are $R n_t/w_t$ and $k/w_t^r$, respectively, both $o(R/L)$. Thus some $D=O_r(R/V)$ bounds every set's weight.

\paragraph{The second construction restores the uniform distribution.}

Give each set weight $2D$ minus its weight in the first construction. This lies in $[D,2D]$ and equals $2D$ for every set meeting the last $b$ steps. Dividing by the combined weight $2D\binom mr$ gives the uniform distribution.

Temporarily divide these new weights by $2D$. They sum to at least $\tfrac12\binom mr$, and each set meeting the final $b$ steps now has weight one. Apply Construction~\ref{con:prefix} with the first block starting at step $m'+1$ and with this sum as initial weight. Our choice of $K_r$ ensures that enough weight reaches each block. Whenever we stop at a block containing no harm, draw the harmful positions from the first $m'$ steps with probabilities proportional to the prescribed weights.

Sets meeting the last $b$ steps still have weight one, leaving the required total for sets in the first $m'$ steps. The latter sets affect both systems' scores equally. Both supervisors see the same information through $m'$, and none of these sets contains a later harm.

In the original units each successful sequence of replies in system~$-$ accounts for at most $2D$, giving at most $2D\binom kr$ in total. System~$+$ earns at least $2D\ell\binom m{r-1}(L/r-O_r(1))$ by the calculation after (P1).

\begin{proofpanel}{proofblue}{Theorem~\ref{th:all}}{Combining the two constructions}

Let $\eta=2D/R=O_r(1/V)$. Each supervisor can optimize separately in each construction. Adding the weights of successful runs before taking the ratio cancels the common normalization, giving
\[
 \frac{\Gamma_{P,H}}{\ell C}\ge
 \frac{Y-\log V+\eta L/r}{1+\eta}-O_r(1)
 \ge Y-\log V-O_r(1).
\]
The last inequality loses at most $\eta W=O_r(1)$ since $V=1+W$. This matches the upper bound uniformly over the allowed budgets.
\end{proofpanel}
\proofchapter{Proof of Proposition~\ref{prop:advance}}{Bounded advance warning}
\label{app:robust}

Write $a=1-\varepsilon$ and $M=1+\varepsilon$ for the bounds in Proposition~\ref{prop:advance}.
\paragraph{How much can an earlier observation reveal?}
Fix a history $h$ through step $t-1$ with $P_0(h)>0$. Sum over the possible next observations $o$, omitting those with $P_0(h,o)=0$ by absolute continuity. Then
\[
 \E_0[L_t\mid\mathcal H_{t-1}=h]
 =\sum_o\frac{P_0(h,o)}{P_0(h)}
             \frac{P_t(h,o)}{P_0(h,o)}
 =\frac{P_t(h)}{P_0(h)}.
\]
For example, if an earlier history occurs on $10\%$ of safe runs, $\varepsilon=0.2$ allows it on $8\%$ to $12\%$ of runs whose harm occurs at $t$.

The unconditional mean $\E_0L_t$ is still one since the probabilities under $P_t$ sum to one. All audit replies before $t$ report harmless actions under both distributions. Summing over histories through $t$ therefore gives $\E_t I_t=\E_0[I_tL_t]$ as in Equation~\eqref{eq:reward}.

\subsection{Report A -- marginal score distributions}
In~\eqref{eq:marked}, $M$ bounds the conditional means of future scores. The fixed schedule and the final $k$ steps use only the fact that each score has unconditional mean one. Thus Appendix~\ref{app:marginal} gives the upper bound $\sqrt{Mx}/2+O_\beta(x^{1/4})$.

Take $M=1+\varepsilon$ in Construction~\ref{con:lottery}. At each step the selected runs have conditional mean score $M$. On all other runs the conditional mean is between $2-M=1-\varepsilon$ and one. Independent extra observations preserve these bounds, so the construction attains the leading term $\sqrt{Mx}/2$.

\subsection{Report B -- the joint distribution of scores}
Use $\mu=a$ in Proposition~\ref{prp:joint-upper} for the lower bound on the expected score of an audit chosen before seeing its score. The only growing term in the ratio is bounded by
\[
 W(M(x-2)/(ae))=\log x-\log\log x+O_\varepsilon(1).
\]
Here $W(y)e^{W(y)}=y$. Multiplying the argument by a fixed factor changes $W$ by a bounded amount. The remaining terms are $O_{\beta,\varepsilon}(1)$ since $a=1-\varepsilon>0$ is fixed.

Construction~\ref{con:levels} has conditional means one, so it remains feasible. Taking $z=\log x$ as in Proposition~\ref{prp:joint-scale} gives the matching lower bound.
\hfill\qedsymbol

\proofchapter{Proof of the one-audit expansion in Theorem~\ref{th:many}}{One audit under a run-level constraint}
\label{app:third}

\begin{proofpanel}{myabstract}{Proof strategy}{From the finite recursion to the limiting constant}
How much can advance knowledge of future scoring opportunities help when only one audit is available? We compare a supervisor that sees the entire public history with one that sees only the scores, keeping their joint score distribution fixed. We derive an exact recursion when $\beta=1$, approximate it by a function independent of run length, and then show that a smaller FPR cap cannot change the constant term. Write $L=\log m$ and $C=C_B$.
\end{proofpanel}

\subsection{Finite recursion without an FPR constraint}
Take $n$ steps, one audit and no advance warning. As in Appendix~\ref{app:single}, an audit at $t$ earns $L_t$ on a safe run, so the optimal expected reward is $nJ^\star$. Waiting until the final step guarantees one in expectation. Write $1+H$ for the optimal expected reward with the full public history and $1+V$ for the optimum with only the scores. Thus $H$ and $V$ measure how much each supervisor gains over waiting until the end.

For a given joint distribution of scores, observing only the scores gives the smallest possible optimum. Any supervisor can ignore extra cues. Conversely, using just the scores as public observations is admissible since
$\E_0[L_t\mid L_{1:t-1}]=1$ by iterated expectation. The independent construction in Appendix~\ref{app:single} then gives the two systems the same distribution of public observations on safe runs. Their optima are unchanged.

To test whether a proposed ratio $a$ is large enough, subtract $a$ times the smaller reward from the larger. This gives $1-a+H-aV$. Define
\[
 G_n(a)=\sup(H-aV),\qquad a\ge0,
\]
over all admissible $n$-step examples. The constant score one gives zero. Since $0\le H,V\le n-1$, $G_n$ is nonnegative, nonincreasing and continuous. In fact changing $a$ by $\Delta$ changes $G_n$ by at most $(n-1)|\Delta|$.

\begin{appprop}{Exact recursion for one audit}{recursion}
The exact ratio is the unique root of $G_m(a)=a-1$ for $a\ge1$. Start at $G_1=0$. For $G=G_{n-1}$,
\[
G_n(a)=\max\left\{G(a),G(a)+1-a,
\max_{0\le b\le a}\frac{G(b)}{1+G(b)}[1-a+b+G(a)]\right\}.
\]
\end{appprop}

\begin{proof}
For any pair the difference of rewards is $(1+V)[(1+H)/(1+V)-a]$. Because $1\le1+V\le m$, its supremum vanishes exactly at the supremum of the ratios, even if no pair attains that ratio. Equivalently, $G_m(a)=a-1$. The left side is nonincreasing and the right side strictly increasing, so the root is unique. With one step both supervisors earn one, giving $G_1=0$.

\paragraph{Upper bound in the recursion.}

Let $G=G_{n-1}$. Before the final step an optimal policy can skip any score below one, since waiting guarantees an expected reward of one. At the last step it can use the audit if still available.

Condition on the first score $z$ and write $w=(z-1)_+$. Among runs with this score let $q$ be the probability that the supervisor using the full public history waits. It can base that choice on cues unavailable to the other supervisor. Conditional on waiting, the remaining steps still form an admissible example. The decision to wait uses information already available, so future scores still have conditional mean one. Retain the previous public history as initial information for that supervisor. Given that this supervisor waits, write $1+h$ and $1+v$ for the optimal expected rewards on the remaining steps with the full public history and with only the scores, respectively. If $q=0$, put $h=v=0$.

The supervisor seeing only scores can earn $1+w$ in expectation by auditing now if $z\ge1$ and otherwise waiting until the end. It can also follow the policy optimized for runs on which the other supervisor waits, even though it does not observe that decision. On histories of zero probability given that decision, let this policy wait until the last step. It takes only scores at least one before the final step. Even on runs where the other supervisor stops, the final score still has conditional mean one. Thus continuing earns at least $q(1+v)+(1-q)=1+qv$ in expectation. Subtracting one from each supervisor's reward, we can bound the conditional difference in the definition of $G_n$ by
\[
(1-q)w+qh-a\max(w,qv).
\]
Compare $w$ with the range of $G$ on $[0,a]$.
\begin{itemize}
\item If $w\le G(a)$, use $\max(w,qv)\ge qv$ and $h-av\le G(a)$ to bound the difference by $G(a)$.
\item If $w\ge G(0)$, then $h\le G(0)\le w$. Using $\max(w,qv)\ge w$ gives at most $(1-a)w$.
\item Otherwise choose $b\in[0,a]$ with $G(b)=w$. Since $h\le w+bv$, the difference is at most $w+bqv-a\max(w,qv)\le(1-a+b)w$.
\end{itemize}

To average these bounds using only $\E z=1$, subtract $G(a)$ and divide by $z$ when $z>0$. In the third case $z=1+w$, so adding back $G(a)$ gives
\[
 G(a)+\frac{(1-a+b)w-G(a)}{1+w}
  =\frac{G(b)}{1+G(b)}[1-a+b+G(a)].
\]
In the second case, $[(1-a)w-G(a)]/(1+w)$ lies between its value at $G(0)$ and its limit $1-a$. These give the candidate $b=0$ and the increment $1-a$. The first case has nonpositive increment, including at $z=0$. Thus each conditional difference is bounded by $G(a)$ plus $z$ times the largest candidate increment. Averaging proves the upper bound.

\paragraph{Approaching the upper bound.}

We show how to approach each of the three terms in the maximum.

\emph{The first two terms.} Use first score one and then a continuation approaching $G(a)$ for the first term. For the second, draw first score $1+w$ with probability $1/(1+w)$ and zero otherwise. After a positive draw give only unit scores. After zero use an independent continuation approaching $G(a)$. Both supervisors take the positive draw and wait on zero. The resulting difference tends to $G(a)+1-a$ as $w\to\infty$.

\emph{The third term.} Fix $b$ and choose examples for the remaining steps approaching $G(b)$. Both rewards are bounded, so along a subsequence they converge to $(1+h,1+v)$ with $h-bv=w=G(b)$. We need only the case in which the third term exceeds $G(a)$. Then $w>0$ and $v>w$. Indeed if $v\le w$ then $(1-a+b)w\le h-av\le G(a)$, precluding a strict improvement.

Use the same first score distribution with this finite $w$. After zero, use an example approaching $G(a)$. After a positive score, independently choose the example approaching $(1+h,1+v)$ with probability $q=w/v$ and set every later score to one otherwise. Only the supervisor using the full public history learns which case was chosen. It waits in the first case and audits immediately in the second.

After a positive first score, a supervisor that sees only scores can wait and earn an expected reward tending to $q(1+v)+(1-q)=1+qv$. To attain this limit, use a rule optimized for the first case that always spends its audit by the end. In the second case every audit earns one. Even knowing the case cannot improve on this limit. Since $qv=w$, waiting and auditing immediately are equally good in the limit. The other supervisor earns at least $1+(1-q)w+qh$ in the limit. Substituting $h=w+bv$ gives the desired difference $(1-a+b)w$ after subtracting one from each reward. Averaging over the first score gives the third term. Each example has finitely many public histories and every future score has conditional mean one, even given the extra cue.
\end{proof}

\subsection{Approximating the recursion for long runs}
We seek a function $f$ independent of the run length $n$ such that $nf(a)$ approximates $G_n(a)$ to within one unit.

For a given $a\ge0$, split $a$ into a finite nonempty sequence of increments $0\le d_i<1$ with $\sum_{i=1}^N d_i=a$. Put
\[
 s_i=1-d_i,\qquad F_1=s_1,\qquad F_{i+1}=\frac{s_{i+1}F_i}{1+F_i},
 \qquad f(a)=\sup F_N ,
\]
where we take the supremum over all $N\ge1$ and all such increments. Appending an increment $d$ multiplies $e^aF_N$ by $e^d(1-d)/(1+F_N)\le1$. Reducing the last increment also increases $e^aF_N$ because $e^d(1-d)$ decreases in $d$. Thus we can reduce the total $a$ by removing or shortening final increments without decreasing this quantity. It follows that $e^af(a)$ is nonincreasing and $0<f(a)\le e^{-a}$.

A single increment gives $1-a$ for $a<1$. For $N\ge2$, separate the last increment $a-b$ from the preceding total $b$. Including values $a-b\ge1$ adds only nonpositive terms, so
\[
 f(a)=\max\left\{1-a,\sup_{0\le b\le a}
 \frac{f(b)}{1+f(b)}(1-a+b)\right\}.
\]
Each expression with fixed $b$ is affine in $a$. We may include $b>a$ without increasing the supremum, since $f(b)\le e^{a-b}f(a)$ and $(1+b-a)e^{a-b}\le1$. Therefore $f$ is convex as a supremum of affine functions. It is continuous for $a>0$, and $1-a\le f(a)\le e^{-a}$ gives continuity at zero.

\begin{applemma}{An approximation within one unit}{stationary}
For all $a\ge0$ and $n\ge1$,
\[
 n f(a)-1\le G_n(a)\le n f(a).
\]
\end{applemma}
\begin{proof}
We prove both bounds by induction. They hold at $n=1$ because $0<f\le1$ and $G_1=0$. For the induction step, the third candidate in Proposition~\ref{prp:recursion} for $G_{n+1}$ minus $G_n(a)$ is
\[
 \frac{G_n(b)(1-d)-G_n(a)}{1+G_n(b)},\qquad d=a-b .
\]
\emph{Upper bound.} Substitute $nf$ for $G_n$ in the full third candidate before subtracting $nf(a)$. This is valid because the candidate is increasing in both values when its bracket is nonnegative, and a negative term cannot be the maximum. By the defining maximum for $f$, $(1-d)f(b)\le(1+f(b))f(a)$. The increment is consequently at most $nf(a)f(b)/(1+nf(b))\le f(a)$. The other two increments are zero and $1-a$, both at most $f(a)$.

\emph{Lower bound.} If $f(a)=1-a$, the direct increment $1-a$ suffices. Otherwise choose a maximizing $b$ by continuity. We need only consider $(n+1)f(a)>1$, since $G_{n+1}\ge0$. The equality $f(a)=(1-d)f(b)/(1+f(b))$ gives $nf(b)>1$ and $nf(a)>1-f(a)\ge d$. Hence the third candidate still has positive bracket after replacing $G_n$ by $nf-1$. This gives
\[
 G_{n+1}(a)\ge
 \frac{nf(b)-1}{nf(b)}[nf(a)-d]
 =nf(a)-1+f(a)+\frac{d}{nf(b)}.
\]
This proves the induction.
\end{proof}

\begin{applemma}{Convergence to the limiting constant}{constant}
The limit $C=\lim_{a\to\infty}(a+\log f(a))$ is finite. For $a\ge0$ and every integer $M\ge3$,
\[
 0\le a+\log f(a)-C\le 4/M+(M+2)e^{-a}.
\]
In particular this is $O(e^{-a/2})$ with $M\sim2e^{a/2}$.
\end{applemma}

\begin{proof}
The function $a+\log f(a)$ decreases, so it remains to bound how much it can still decrease. Extend any sequence of increments with sum $a$ and final value $F$ by increments $d_j=2/(M+j)$ for $j\ge1$ and integer $M\ge3$. From a current value $v$ the decrease in the sum of the increments plus the logarithm of the current value is
\[
 -d_j-\log(1-d_j)+\log(1+v).
\]
The first two terms sum to at most $\sum_jd_j^2\le4/M$ because $-d-\log(1-d)\le d^2$ on $[0,1/2]$. Before step $j$ the current value is at most
\[
 F\prod_{i<j}(1-d_i)=F\frac{(M-1)M}{(M+j-2)(M+j-1)} .
\]
Summing the displayed bounds gives $MF$ by cancellation of consecutive reciprocals. This bounds the total contribution of $\log(1+v)\le v$. Since $\sum_j d_j$ diverges, the extension reaches arbitrarily large totals for a bounded decrease. The limit is finite. Taking starting values $F$ approaching $f(a)\le e^{-a}$ proves the stated bound, even with $M$ in place of $M+2$.
\end{proof}

\paragraph{Computing the constant.}
For an upper bound on $C$ we must bound $a+\log F_N$ for every choice of increments with large sum $a$. A lower bound needs only one choice that we can extend. Iterating the recurrence for the reciprocals gives $y_N=1/F_N=\sum_{i=1}^N\prod_{j=i}^N s_j^{-1}$. Thus
\[
 \sum_i d_i-\log y_N=
 \sum_i d_i-\log\left(\sum_{i=1}^N
       \exp\left(\sum_{j=i}^N-\log(1-d_j)\right)\right)
\]
is concave. Indeed, the logarithm of a sum of exponentials is convex and increasing in each input, and each input is convex in the increments. A tangent plane therefore gives an upper bound. Choose the increments to satisfy $s_{i+1}=s_i(1+F_i)$ so that all components of its gradient agree. Differentiating the recurrence gives
\[
 \frac{\partial}{\partial d_i}\left(\sum_j d_j-\log y_N\right)
 = 1-\frac1{s_i}\prod_{j=i}^{N-1}(1+F_j)^{-1}=1-1/s_N .
\]
Choose $s_1$ so that $s_N\le1$ is close to one and put $A=\sum_i d_i$. For any other $N$ increments with sum $A'\ge0$, the linear term in the tangent plane is $(1-1/s_N)(A'-A)\le(1/s_N-1)A$. Thus $A+\log F_N+(1/s_N-1)A$ is an upper bound for all choices of $N$ increments. Adding more increments can only decrease the quantity we are bounding. Since any sum larger than $N$ requires more than $N$ increments, this bounds $C$ from above. Extending our chosen sequence as in Lemma~\ref{lem:constant} gives the lower bound $A+\log F_N-4/N-(N+2)F_N$.

The \href{https://github.com/Cyh1368/evaluation-ambiguity/blob/v1.0.0/data/processed/evaluation-ambiguity-review/linked_constant.csv}{integer certificates} represent each endpoint of $s_i,F_i,A$ as an integer divided by $10^{50}$. Substituting $s_{i+1}=s_i(1+F_i)$ into the recurrence gives $F_{i+1}=s_i F_i$ and then $s_{i+1}=s_i+F_{i+1}$. Both updates are increasing in their inputs. Rounding each product down for the lower endpoints and up for the upper endpoints therefore bounds each exact value from below and above. A 90-step search selected a feasible starting value. The proof uses the resulting bounds and requires no optimality of the search. For $N=65{,}536$ the numerator of $s_1=F_1$ over $10^{50}$ is
\[
39952466772705857673927816169224443756827470323063.
\]
For the lower endpoint of $A$ sum one minus the upper endpoints of $s_i$, and reverse the choices for the upper endpoint. To bound a logarithm write its argument as $2^j y$ with $1\le y\le2$ and use $\log(2^jy)=j\log 2+\log y$. Set $z=(y-1)/(y+1)$. In the series for $\log y$, the first 80 terms give $2\sum_{i=0}^{79}z^{2i+1}/(2i+1)$. The remaining terms are nonnegative and bounded by the geometric sum $2z^{161}/(161(1-z^2))$. Apply the same bounds to $\log 2$.

\begin{proofpanel}{myabstract}{Numerical certificate}{Bounds on $C_B$}
Substituting these intervals in the tangent and extension bounds gives
\[
 -1.7962632993\le C\le-1.7961269817.
\]
The \href{https://github.com/Cyh1368/evaluation-ambiguity/blob/v1.0.0/scripts/evaluation_ambiguity_review/audit_constant.py}{calculation with rational numbers} verifies the bounds independently of the search.
\end{proofpanel}

\subsection{Imposing the run-level FPR constraint}

\paragraph{Why an optional audit changes the recursion.}
With one audit the FPR is the probability of using it on a safe run. The policy may have to leave the audit unused to meet this constraint. We account for this by subtracting a price whenever the policy audits. Let $V^\lambda$ denote the maximum expected net reward for a supervisor observing only scores, with price $\lambda\ge0$. An audit at step $t$ earns $L_t-\lambda$, and no audit earns zero. A final score that equals two or zero with equal probability gives $V^1=1/2$ by auditing only at two. Forcing an audit gives zero net reward at the same price.

For a policy with expected reward $v$ and FPR $q$, the expected reward after subtracting the price is $v-\lambda q$. If $q\le\beta$ then $v\le\beta\lambda+V^\lambda$. In fact the constrained optimum is
\[
 \min_{\lambda\ge0}\{\beta\lambda+V^\lambda\}.
\]
To see equality, mix the finitely many deterministic policies. Maximizing the mixture's expected reward with a single inequality on its FPR is a finite linear program. Its dual minimizes this expression, with $\lambda$ the multiplier for the FPR constraint.

\paragraph{Comparing the two policies at different prices.}
Write $H^\gamma$ for the analogous net optimum using the full public history at price $\gamma$. A score-only policy can guarantee $\delta=(1-\lambda)_+$ by waiting until the last step or skipping all audits. Subtract this same amount from both values and set
\[
 p=\max(1,\lambda),\quad \delta=p-\lambda,\quad
 K=V^\lambda-\delta,\qquad R=H^{p+u}-\delta,\quad u\ge0 .
\]
Thus $K\ge0$, while $R$ can be negative. The extra price $u$ lets us compare the two constrained optima for the same FPR cap. The function $h(a)=(1-100e^{-a/2})_+$ below controls how much of this price difference survives the recursion. It is zero at small $a$ and approaches one as $a$ increases.

\begin{applemma}{Comparing the two supervisors at different prices}{prices}
For $n\ge1$ remaining steps, $a\ge0$ and the prices just defined,
\[
 R-aK\le U_n(a):=(nf(a)-u h(a))_+ .
\]
\end{applemma}

\begin{proof}
\emph{Two estimates used in the induction.}
The induction will compare $U_n$ at $a$ and at a smaller argument $b$. We first show that the change in $h$ is small enough for the comparison.
For $0\le d=a-b<1$ we have
\[
 h(b)+d(1-h(b))\ge h(a),\qquad
 (1-d)h(a)f(b)/f(a)\le h(b)+d(1-h(b)).
\]
Both inequalities are immediate when $h(a)=0$. Otherwise $e^{-a/2}<1/100$. Use $1-h(b)\le100e^{-b/2}$ and $(1-d)e^{d/2}\le1-d/2$ to see that the difference $h(b)+d(1-h(b))-h(a)$ is at least $50de^{-a/2}$. To prove the second inequality, take $b\le t\le a$ and put $v=e^{-t/2}<0.017$. Convexity bounds the magnitude of the left derivative $f'_-(t)$ by the backward secant slope in absolute value, $(f(t-v)-f(t))/v$. Using the defining maximum for $f$ at $t-v$ gives $f(t)\ge(1-v)f(t-v)/(1+f(t-v))$ and $f(t-v)\le v^2 e^v$. Hence
\[
 -f'_-(t)/f(t)\le\frac{1+v e^v}{1-v}\le1+4v .
\]
Integrating the logarithmic derivative from $b$ to $a$ and using $1-d\le e^{-d}$ gives $(1-d)f(b)/f(a)\le \exp(7de^{-a/2})\le1+14de^{-a/2}$. Since $h(a)\le1$, the margin of $50de^{-a/2}$ in the first bound covers this increase. This proves the second bound.

\emph{Induction on the number of steps.}
For $n=1$ both supervisors observe the score before deciding, and the supervisor with the full public history pays at least as much per audit. Thus $R\le K$ and $0\le K\le1$. The claim follows from $(1-a)_+\le U_1(a)$, since $h(a)=0$ for $a\le1$ and $f(a)\ge1-a$.

For the step from $n$ to $n+1$, condition on the first score $z$. Write $w=(z-p)_+$ and $x=(w-u)_+$ for the two nonnegative parts after subtracting the baseline $\delta$ or imposing the extra price. Here $x$ is a local variable. Let $q$ be the conditional probability that the supervisor using the full public history waits. On runs where it waits, let $R',K'$ be the continuation values after subtracting $\delta$. Set both to zero if $q=0$. The event of waiting depends only on currently available observations and independent randomness. Including the earlier history in the continuation therefore preserves conditional mean one for future scores.

As in Proposition~\ref{prp:recursion}, the score-only supervisor can follow the continuation policy designed for the event of waiting without knowing whether that event occurred. Before the last step this policy can skip every score below $p$ because waiting guarantees $\delta$ in expectation. On the last step it accepts any nonnegative net reward. Extend this rule to histories of zero conditional probability by waiting until the end. Even on runs where the other supervisor stopped, an early audit then earns at least $\delta$, and at the last step the conditional mean of the score is still one. Hence the rule guarantees at least $\delta$ in expectation even on those runs.

Consequently the conditional score-only value after subtracting $\delta$ is at least $\max(w,qK')$. The other policy earns at most $x$ above the baseline if it stops immediately. The conditional difference is therefore bounded by
\[
 (1-q)x+q R'-a\max(w,q K').
\]
We will bound this by $U_n(a)+z[U_{n+1}(a)-U_n(a)]$, so averaging over $z$ proves the claim.

If $x\le U_n(a)$, the induction hypothesis $R'-aK'\le U_n(a)$ suffices. If $x>n=U_n(0)$, the conditional mean bound gives $R'\le n$, since even collecting all $n$ future scores earns only $n$ in expectation. The difference is therefore at most $x-aw\le z(1-a)_+$. When $a<1$ we have $h(a)=0$ and $U_{n+1}(a)-U_n(a)=f(a)\ge1-a$. When $a\ge1$ the difference is nonpositive.

In the remaining case $U_n(a)<x\le U_n(0)$. Choose $b\in[0,a]$ with $U_n(b)=x$ by continuity. Apply the induction hypothesis at $b$ to get $R'\le x+bK'$. Since $b\le a$, the conditional bound is at most $x-dw$ with $d=a-b$ and $w=x+u$. This is nonpositive for $d\ge1$. Suppose $d<1$ and first take $U_n(a)>0$. Subtracting $U_n(a)$ gives at most
\[
 n[(1-d)f(b)-f(a)]-u[h(b)+d(1-h(b))-h(a)]
 \le n f(a)f(b)\le z f(a).
\]
The first inequality uses the defining maximum for $f$ and the first estimate on $h$ above. The last inequality uses $nf(b)=x+uh(b)\le z$. Here $U_{n+1}(a)-U_n(a)=f(a)$, as needed.

Finally, if $U_n(a)=0$, then $nf(a)\le u h(a)$. The second estimate on $h$ implies $(1-d)n f(b)\le u[h(b)+d(1-h(b))]$. Rearranging gives $x-dw\le0$. Thus the desired conditional inequality holds in every case. Taking expectations and using $\E z=1$ completes the induction.
\end{proof}

\begin{appprop}{An upper bound uniform in the FPR constraint}{uniform}
If $a>2$ and $mf(a)\le(a-2)h(a)$, then $\Gamma_B\le a$ for every $0<\beta\le1$.
\end{appprop}
\begin{proof}
Choose a minimizing $\lambda$ in the score-only dual problem. At the other price, $p+u$, we need only the upper bound from the dual. Lemma~\ref{lem:prices} gives
\[
 \begin{aligned}
 \text{optimum with the full public history}&\le\beta(p+u)+\delta+aK+U_m(a),\\
 \text{score-only optimum}&=\beta p+(1-\beta)\delta+K .
 \end{aligned}
\]
Take $u=a-2$. The hypothesis $mf(a)\le(a-2)h(a)$ makes $U_m(a)=0$. Subtracting $a$ times the second line from the first leaves at most
\[
 \beta[(a-2)-(a-1)p]+[1-a(1-\beta)]\delta
 \le -\beta+\beta\delta\le0,
\]
since $p\ge1$ and $0\le\delta\le1$. This gives $\Gamma_B\le a$ simultaneously for every positive cap.
\end{proof}

\begin{appconstruction}{Restricting the comparison to a fraction of runs}{cohort}
Start with any pair at $\beta=1$. Replace the final score by one in both systems. This preserves agreement of the joint score distributions and both optima, since an unused audit on the last step earns one in conditional expectation. Draw an independent indicator that equals one with probability $\beta$ and reveal it at the start. Use the original comparison with the modified final score on those runs and score one throughout on the other runs.
\end{appconstruction}
The supervisor with the full public history can restrict its original policy to the selected fraction of runs, earning $\beta$ times its original optimum. On the other side, the first unit of each audited score contributes at most $\beta$ in expectation. All excess comes from the selected runs. Conditional on selection, the expected excess cannot exceed the original optimum minus one, since a policy without the FPR cap can fill any unused audit at the final score of one. Thus the smaller optimum is at most $\beta$ times its original value. The ratio at any positive cap is at least the original ratio.

\paragraph{Recovering the ratio from the bounds.}

Let $a$ be the root from Proposition~\ref{prp:recursion} at $\beta=1$. Lemma~\ref{lem:stationary} gives $a-1\le mf(a)\le a$. Let $l$ be the unique positive solution of $l+\log l=L+C$. Since $f(a)\ge e^{C-a}$, we have $a\ge me^{C-a}$, or $a+\log a\ge L+C$. Monotonicity yields $a\ge l$. Construction~\ref{con:cohort} therefore gives the same lower bound $l\le\Gamma_B$ at every positive cap.

For the upper bound, $l>2$ and $h(l)>0$ for all sufficiently large $m$. Take an integer $M\sim2e^{l/2}$ and put $T=4/M+(M+2)e^{-l}$, the error bound in Lemma~\ref{lem:constant} at $l$. Choose a new $a>2$ solving
\[
 a+\log(a-2)=L+C+T-\log h(l)
\]
The left side increases from $-\infty$ to $\infty$ and is smaller than the right side at $l$, so $a>l$. The error bound at $a$ is at most $T$. Lemma~\ref{lem:constant} therefore gives $mf(a)\le m e^{C+T-a}=(a-2)h(l)\le(a-2)h(a)$. Proposition~\ref{prp:uniform} now gives $\Gamma_B\le a$ for every positive cap. Since $T-\log h(l)=O(e^{-l/2})$ and the derivative of $a+\log(a-2)$ is at least one,
\[
 0\le a-l\le\log(l/(l-2))+O(e^{-l/2})=O(1/l).
\]
It remains to expand $l$. Put $l_0=L-\log L+C+(\log L-C)/L$. Expanding $\log l_0$ about $L$ gives $l_0+\log l_0=L+C+O((\log L)^2/L^2)$. The derivative of $l+\log l$ is at least one, so $l=l_0+O((\log L)^2/L^2)$. Neither endpoint of our interval for $\Gamma_B$ depends on $\beta$, which gives the claimed uniformity.

\begin{proofpanel}{proofblue}{Theorem~\ref{th:many}}{Uniform one-audit expansion}
Combining the two bounds gives, for $k=1$ and uniformly over $0<\beta\le1$,
\[
 \Gamma_B=L-\log L+C_B+\frac{\log L+O(1)}{L},\qquad C_B=C.
\]
\end{proofpanel}
\clearpage
\pdfbookmark[0]{Supplementary Material}{supplement}
\setcounter{section}{0}
\setcounter{equation}{0}
\renewcommand{\thesection}{S\arabic{section}}
\renewcommand{\theHsection}{S\arabic{section}}
\renewcommand{\theequation}{S\arabic{equation}}
\renewcommand{\theHequation}{S\arabic{equation}}
\fancyhead[L]{\sffamily\footnotesize\bfseries\color{proofblue}SUPPLEMENTARY MATERIAL}
\fancyhead[R]{\sffamily\small\color{muted}Evaluation ambiguity in AI control}
{\Large\headingfont\bfseries Supplementary Material\par}
\medskip
Report A matches marginal likelihood laws, B matches their joint law, and C adds predictive sufficiency. The examples use constructed probability laws.
\section{How many audits does an 80\% target require?}
\label{sec:budget}
Use the single-harm model with $m=5000$, uniform timing, $\beta=1$ and no advance warning. On safe runs a trial of scale $s$ returns $s$ with probability $1/s$ and zero otherwise. Use 1,500 independent trials at scale 15. The next 3,500 have a common scale, 35 with probability $3/7$ and 500 otherwise, and independent draws given the scale. One supervisor learns the second scale at launch, the other at the start of step 1,501. In both systems every next score has conditional mean one and the entire score sequence has the same law. Only the early cue can guide spending in the first block.

For a continuation vector $v$ of unnormalized rewards at remaining budgets $j$, set $(T_s v)_0=0$ and
\[
 (T_s v)_j=v_j+(s+v_{j-1}-v_j)_+/s,\qquad j\ge1 .
\]
A zero can be skipped. On a positive draw, compare taking the reward to retaining the audit. Write $u_s=T_s^{3500}0$ and $F=T_{15}^{1500}$. The late and early vectors are $F(\E u_s)$ and $\E F(u_s)$ respectively, each divided by 5,000. With $\beta=1$, rounding each update down and up on a $10^{-14}$ grid gives the following probabilities to six places.

\begin{center}
\begin{tabular}{@{}lrrrr@{}}
\toprule
Cue & 100 audits & Minimum $k_*$ & $k_*-1$ audits & $k_*$ audits\\
\midrule
Step 1,501 & .700000 & 134 & .799000 & .802000\\
Launch & .835708 & 91 & .798604 & .802803\\
\bottomrule
\end{tabular}
\end{center}
Monotonicity in budget certifies both minima. This is an attainable B pair. Over potentially different pairs matching A at $(m,k,\beta)=(5000,100,1)$, the largest gap is bounded between 25.207 and 25.370 points (Section~\ref{app:finite}). Neither number estimates the performance of a deployed agent.

\paragraph{Why timing matters.}
Both systems can be realized on a common safe law by the in\-de\-pen\-dent-copy argument in Appendix A. The cue changes the distribution of later scores while preserving their conditional mean. An evaluator would have to record when the supervisor saw this cue. At 100 audits the earlier disclosure raises attainable interception by 13.57 percentage points. With a target of 80\%, it saves 43 audits.

\paragraph{How to check the minimum.}
The Bellman updates are monotone in the two continuation values. The computed lower bound at each proposed minimum exceeds $.8$ and the upper bound at the preceding budget is smaller than $.8$. The file \mbox{\path{data/processed/m221/decision.csv}} gives the integer endpoints. Section~\ref{app:finite} gives the replay command for all numerical results.

\paragraph{Scope and disclosure.}
The examples assume perfect intervention. OpenAI Codex and Astra agents assisted with the underlying research, proofs, implementation, analysis and writing. Additional derivations and checks used OpenAI Codex. Independent proof and priority review remain open.
\section{How far apart can the two optima be?}
\label{sec:gaps}
Let $h\ge l$ be the two optimal probabilities. For report $R$, write $\Delta_R=\sup(h-l)$ over the same pairs that define $\Gamma_R$. Let $x=m/k$. The claims concern suprema, which need not be attained by finite systems.
\begin{proposition}[unbreakable]{Probability gaps and a target decision}{absolute}
Assume the single-harm model with no advance warning. With report B and $k=\beta=1$, for every $m\ge2$,
\[
 \Delta_B=\left(1-\frac2m\right)(3-2\sqrt2),\qquad
 h\le\frac14+\frac34l .
\]
Thus $h\ge1/2$ implies $l\ge1/3$ and $h-l\le1/6$. All three bounds are sharp in the limit. The line gives the limiting upper boundary for $1/3\le l\le1$.

For any $x\to\infty$ and fixed $\beta>0$,
\[
 \liminf\Delta_B\ge\beta\left(\frac{1-e^{-2}}4-\frac16\right),
 \qquad \liminf\Delta_A\ge\beta(3-2\sqrt2).
\]
Always $\Delta_A\ge\Delta_B\ge\Delta_C=0$. As $x,k\to\infty$ with $\beta=1$, $\Delta_A\to1/4$. More precisely, for any $l\to a$, the largest limiting $h$ under A is
\[
 U_A(a)=
 \begin{cases}
 \sqrt a & 0\le a\le1/4,\\
 a+1/4 & 1/4\le a\le3/4,\\
 1 & 3/4\le a\le1.
 \end{cases}
\]
\end{proposition}

\paragraph{One audit, linked scores.}
Take $k=\beta=1$. For $a\ge0$, write $D_m(a)=\sup(h-a l)$ over B-matched pairs. For any given score law the smaller value can be replaced by the score-only optimum, retaining both the report and the common safe law by the independent-coordinate construction. Hence in the notation of Proposition~D.1
\[
 D_m(a)=\frac{1-a+G_m(a)}m,\qquad
 f(a)-\frac{a}m\le D_m(a)\le f(a)+\frac{1-a}m .
\]
The inequalities are Lemma~D.2. In particular this gives an exact finite recursion for $\Delta_B$ by evaluating at one, without root finding.

For $3/4\le a\le1$ we claim
\[
 f(a)=(\sqrt{3-a}-1)^2 .
\]
Indeed two increments have $s_1+s_2=2-a$ and $F_2=s_1(2-a-s_1)/(1+s_1)$. Its maximum is attained at $s_1=\sqrt{3-a}-1$ and equals the right hand side. Both factors are feasible. This value dominates the single-increment candidate $1-a$, including its limiting value zero at $a=1$. For three or more increments apply the tangent calculation in Appendix~D to the first three, at
$(s_1,s_2,s_3)=(1/2,3/4,15/16)$. Here $\sum_{i=1}^3 d_i=13/16$, $F_3=3/16$ and every partial derivative of $\sum d_i+\log F_3$ equals $-1/15$. Any other first three increments have nonnegative sum. Appending increments can only decrease the exponential product, so
\[
 e^a F_N\le (3/16)e^{13/15}<e(3-2\sqrt2)\quad(N\ge3).
\]
For the strict comparison, $e^{2/15}>1+2/15$ suffices. On this interval $e^a(\sqrt{3-a}-1)^2$ is decreasing, since $\sqrt{3-a}(\sqrt{3-a}-1)<1$. This proves the claim.
\paragraph{An exact finite identity.}
The induction for the upper bound in Lemma~D.2 in fact starts at $G_1=0$ and gives $G_n(a)\le(n-1)f(a)$. To see the one-step comparison, replace the previous function by $u f$, $u\ge0$, in the third candidate whenever its bracket is nonnegative. Since $(1-a+b)f(b)\le (1+f(b))f(a)$, the candidate is at most $(u+1)f(a)$. The other two terms obey the same bound. At $a=3/4$ equality follows by taking the direct increment $1-a$ every time.

Put $p=f(1)=3-2\sqrt2$. We show $G_n(1)=(n-2)p$ for $n\ge2$. The initial value $G_2(1)$ is zero. For $n\ge3$ set $u=n-2$. The first two candidates equal $(u-1)p$. The third is at most
\[
 \frac{u f(b)}{1+u f(b)}[b+(u-1)p]\le u p
\]
by $bf(b)\le(1+f(b))p$. Conversely take $b=2-\sqrt2$. The direct increments give $G_{n-1}(b)\ge u(1-b)$ and $b(1-b)=(2-b)p$. Substituting this lower bound in the third candidate gives $u p$, proving the identity. Division by $m$ gives the finite claim. This is a supremum over finite experiments, with no assertion that every extremal pair is attained.

\paragraph{A target bounded away from zero.}
At $a=3/4$ this gives $h\le1/4+3l/4$. If $h\ge1/2$, then $l\ge 1/3$ and
$h-l\le 1/6$. These are sharp in the limit. To see this, fix $a\in(3/4,1)$ and choose pairs within $1/m$ of $D_m(a)$. Every subsequential limit $(h,l)$ satisfies $h-al=f(a)$ and $h-a'l\le f(a')$ for each $a'$ in the interval. Differentiability forces $l=-f'(a)=1-1/\sqrt{3-a}$. Let $a\downarrow3/4$ along a diagonal sequence to approach $(h,l)=(1/2,1/3)$. The same approximation can be chosen for every sufficiently large $m$ by decreasing $a$ in stages.

If necessary, mix in an independently announced common system with equal optima tending to one (scores $m^3$ with probability $m^{-3}$ and zero otherwise, independently at each step). A vanishing mixing probability suffices to attain $h\ge1/2$. Optima average because the mixture index is public and $\beta=1$. More generally, mixing with a fixed weight shows that in the closure of limiting pairs the upper boundary is exactly $h=1/4+3l/4$ for $1/3\le l\le1$. At $a\uparrow1$ the exposed pairs converge to $l=1-1/\sqrt2$, $h=l+3-2\sqrt2$.

\paragraph{All sparse budgets.}
Write $\rho=k/m$. For B put $n=\lfloor m/(3k)\rfloor$ and $v=n/2\ge1$. Run $k$ groups of $n$ steps with independent scores $v$ with probability $1/v$ and zero otherwise. A fair bit chooses between another $k$ groups of $2n$ steps at scale $2v$ by the same rule, or unit scores. Pad with ones. Reveal the bit at launch in the higher system and at the start of the second block in the lower system. The score laws agree, and every conditional mean is one. Take the first positive score in each group of the better block. Each group succeeds with probability at least $1-e^{-2}$. The larger optimum is at least $3\rho v(1-e^{-2})/2$. On the lower side the price $v$ followed by $2v$ or zero is a martingale when held through the padding. It dominates the scores up to one, so Lemma~A.1 gives $l\le\rho(v+1)$. For a general cap, run this example on a publicly marked fraction $\beta$ of safe runs and use ones elsewhere. The higher rule activates only within the cohort. The lower value increases over $\beta$ times its within-cohort optimum by at most $(1-\beta)\rho$. Since $\rho v\to1/6$, this proves the claimed positive lower bound.

For A, in Construction~A.3 use $M=1$, score $y=u x$ for fixed $0<u<1$, and selected mass $d=\beta u/(1+u)$. The fraction already having $k$ wins is at most $d/u=\beta-d$, so the allocation is feasible. Thus $h\ge d$, $l\le\beta\rho+du$. Optimizing $u(1-u)/(1+u)$ gives $3-2\sqrt2$ at $u=\sqrt2-1$.

\paragraph{The entire limiting upper boundary for A.}
Take $\beta=1$. Use a dual price of initial mean $p$ for the smaller optimum as in Lemma~A.1, so $ml=kp+d$. Bounding each selected score by $\lambda$ plus its excess and using the common marginals and Lemma~A.2 gives
\[
 h\le \frac{\lambda}{x}+\frac{d}{m}
      +\frac{p}{m}\left(\sqrt{\frac{m}{4\lambda}}+\sqrt2\right)^2 .
\]
For $l\le1/4$ set $\lambda=x\sqrt l/2$. The squared term is at least $k$, so replacing $p$ by $ml/k$ and dropping $d$ gives an upper bound. For larger $l$ put $\lambda=x/4$. In these two ranges respectively,
\[
 h\le\sqrt l+\frac{2l^{3/4}}{\sqrt k}+\frac{2l}{k},\qquad
 h-l\le\frac14+l\left(2\sqrt{2/k}+2/k\right).
\]
Together with $h\le1$, these bounds give the proposed limiting boundary. The errors here are uniform in $l$.

To attain it, fix $0<u\le1/2$ and $0\le v\le1-u$. At each date use three types of mean-one trials with respective masses $u,v,1-u-v$. An ordinary trial pays $ux$ with probability $1/(ux)$, a rare one pays $1/\eta$ with probability $\eta=m^{-3}$, and the rest pay one. Losses on the first two types pay zero. Take $x$ large enough that $ux\ge1$. Types are public before each decision and trials are fresh given type. In one system retain the type throughout. In the other draw it independently at each date. These systems agree on A.

With persistent types the ordinary contribution is at most $u^2$ since at most $k$ wins can be selected. Taking the first $k$ wins attains $u^2-o(1)$ because their number has mean $k/u$ and variance at most $k/u$. The rare contribution is at most $v$ and taking the first rare win earns at least $v(1-m\eta)$. The unit trials contribute at most $1/x$. Thus this optimum tends to $u^2+v$.

With fresh types reserve one audit for the first rare win, and take the first $k-1$ ordinary wins. The rare reward is again at least $v(1-m\eta)$. Ordinary wins have count $Z\sim{\rm Bin}(m,1/x)$ of mean $k$. Their contribution is
$u\,\E\min(Z,k-1)/k\to u$ by $\E|Z-k|\le\sqrt k$. Even taking all ordinary and rare wins and $k$ unit scores gives at most $u+v+1/x$ in expectation. This optimum tends to $u+v$.

For limiting smaller optimum $a$, choose
\[
 (u,v)=
 \begin{cases}
 (\sqrt a,0), & 0<a\le1/4,\\
 (1/2,a-1/4),& 1/4\le a\le3/4,\\
 ((1-\sqrt{4a-3})/2,(1+\sqrt{4a-3})/2),& 3/4\le a<1.
 \end{cases}
\]
Unit scores in both systems give the origin, and identical rare trials give $(1,1)$ in the limit. Maximizing the vertical difference now gives $1/4$.

\paragraph{Restricting the size of likelihood ratios.}
If both systems have $L_t\le M$ at every step, then $h\le M\beta k/m$ by the expected number of audits on safe runs. A blind schedule attains $\beta k/m$. Hence $\Gamma_R\le M$ and $\Delta_R\le(M-1)\beta k/m$ in this restricted class. Persistent gaps as $x\to\infty$ require growing likelihoods.

\Needspace{8\baselineskip}
\paragraph{Complete correction.}
The separate 32-action example in Section 4.3 also gives the exact additive gap for every sample size $0\le d\le4$. The two systems agree even on the full label law, so they agree on every subsample. The partition gives success one, while the other system attains only the blind probability. The latter is attainable in every system. Hence the largest difference is $1-\binom{16}4/\binom{32}4=1-91/1798$, about 94.94 percentage points. The calculation assumes exactly four harms and no safe runs.
\section{How accurate must reported scores be?}
\label{sec:robust}
Assume the single-harm model with no advance warning. The supervisor still knows its own law and can use the full public history. Replace the evaluator's $L_t$ by a nonnegative estimate $S_t$ available at time $t$. Require matching marginals of $S$ under A, its joint law under B, and additionally predictive sufficiency for $S$ under C. Keep the common safe law. For each system require
\[
 \delta_{\rm sys}=\frac1{2m}\sum_t\E_0|L_t-S_t|\le\delta .
\]
Take $\kappa=1$ when both systems must obey $S_t=\E_0[L_t\mid S_{1:t}]$ (calibration), and $\kappa=2$ when calibration is unrestricted. Let $b=\beta/x$ be blind interception and $w=\kappa\delta/b$.

\begin{theorem}[unbreakable]{Ambiguity from estimated scores}{robust}
For every $1\le k\le m$ and $0<\beta\le1$,
\[
 \Delta_C(\delta)=\min\{1-b,\kappa\delta\},\qquad
 \Gamma_C(\delta)=\min\{1/b,1+w\}.
\]
For $x\to\infty$ with fixed $\beta>0$, uniformly in $0\le\delta\le1$,
\begin{align*}
 \Gamma_A(\delta)&=(1+o(1))\min\left\{1/b,\frac{w+\sqrt{w^2+x}}2\right\},\\
 \Gamma_B(\delta)&=\min\{1/b,\max(L,w)-\log(1+(L-w)_+)\}+O_\beta(1).
\end{align*}
Here $L=\log x$ and $u_+=\max(u,0)$.
\end{theorem}

\paragraph{Where accuracy matters.}
C identifies at zero error, approaches ratio one for $\delta=o(b)$ and keeps the ratio bounded for $\delta=O(b)$. At $x=50$, $\beta=.05$, $\delta=.001$, calibrated C permits a factor of two but at most 0.1 percentage points of difference. The leading terms of A and B persist for $w=o(\sqrt x)$ and $w=o(\log x)$ respectively. When $w$ reaches order $\sqrt x$, A and B have the same order. For fixed positive error all three grow linearly in $x$.

\paragraph{What would an evaluator need to measure?}
On safe runs, compare predictions of the next score distribution with and without additional public history. A better forecast using the additional history refutes predictive sufficiency. Failure to improve in a finite test cannot establish the population equality. The error budget also needs evidence about the law of prefixes conditional on harm at each position, since
\[
 \delta_{\rm sys}=\frac1{2m}\sum_{t,h}
 |P_t(\mathcal H_t=h)-S_t(h)P_0(\mathcal H_t=h)|.
\]
The score sequence alone cannot certify these conditions.

\subsection{Proof for marginal and joint reports}
For the exact C bounds see Proposition A.16. We prove Theorem~\ref{th:robust}. Keep $h,l$ in probability units, $J=ml$, $z=l/b\ge1$, $w=\kappa\delta/b$, $L=\log x$. Each optimum uses its own true system. The error certificate concerns the full-prefix likelihood, even when the evaluator sees only estimates.

\paragraph{Transferring the upper bound.}
First suppose calibration is unrestricted. For A couple the two safe laws conditional on their common estimate at date $t$, separately at each date. For B couple them conditional on the entire estimated path. Include the higher policy's independent seed. Replacing the higher true score by the lower one at selected dates costs at most
\[
 \frac1m\sum_t \E(L_t^+-L_t^-)_+
 =\frac1{2m}\sum_t \E|L_t^+-L_t^-|\le2\delta,
\]
since both means are one. Under A project each transferred bit onto the current lower likelihood by its conditional probability and use a fresh random coin to generate a mark. Expected count and expected transferred reward are preserved. Under B the transferred bits still satisfy the pathwise count and activation constraints but may use the future. They serve solely to upper-bound the reward.

With calibration, leave the higher decisions unchanged and replace their scores by $S_t^+$. The one-sided cost is at most $\delta$ by equality of means. For A, simulate marks conditional on $S_t^-$ alone. Calibration gives exactly the transferred reward in true units. For B, the common $S$ law has conditional mean one in its \emph{own} filtration by calibration and iterated expectation. Every causal rule using these scores achieves its proxy reward on the lower system. Thus its value is at most $l$. No equality of conditional means given the larger public history of estimates is assumed.

For A, the proof through (3) needs only the expected count and expected reward of the marks. Its lower-side policies are causal. With $w_0=x^{1/4}$ in place of the cutoff there, the suffix price satisfies $kp_*/J\le1-1/z+1/(\beta w_0)$. Taking $\lambda=t\sqrt x$ there gives, for each fixed $t>0$,
\[
 \frac{h/l-w/z}{\sqrt x}
 \le t/z+(1-1/z)/(4t)+O_{\beta,t}(x^{-1/4}).
\]
For B apply the proof of Proposition~A.12 to the lower true scores or, with calibration, to the common estimates in their own filtration. All upper-side charges are pathwise bounds by counts or sums of scores, or use only the activation and count limits. The threshold, reserve and continuation rules on the lower side are causal. Their rewards are bounded by $J$, which is all that proof requires. Thus as in Proposition~A.13,
\[
 h/l\le (1-1/z)\log_+(x/z)+w/z+O_\beta(1).
\]

\paragraph{Optimization.}
If $w/\sqrt x\to c<\infty$, pass to a subsequence on which $z$ converges in $[1,\infty]$ in the A bound and then minimize over $t$. The result is bounded by
\[
 \max_{z\ge1}\frac{\sqrt{z-1}+c}{z}
 =\frac{c+\sqrt{c^2+1}}2 ,
\]
with the endpoint at infinity contributing zero. When $w/\sqrt x\to\infty$, taking $t=1$ gives $w+O_\beta(\sqrt x)$. Always apply the cap $1/b$ as well. For B, when $1\le z\le x$ the expression equals
$L-\log z-(L-w)/z+O_\beta(1)$ because $(\log z)/z$ is bounded. Its maximum up to a bounded term occurs at $z=\max(1,L-w)$. When $z>x$ the term $w/z$ is no larger than $w$. This yields the asserted upper bounds.

\paragraph{Achieving both sources of ambiguity together.}
Proposition~A.16 already gives the lower bound $\min(1/b,1+w)$ by inclusion. This suffices for A if $w/\sqrt{x}\to\infty$ and for B if $w\ge L$. Otherwise put $s=\lceil\kappa\delta m\rceil$, $m'=m-s$ and $x'=m'/k$. In the remaining regimes $s=o(m)$ and $x'/x\to1$. If $\delta=0$, omit the prefix below. Otherwise use $s$ initial steps with fresh independent Bernoulli$(p)$ observations $U_t$, lower likelihood one and higher likelihood
\[
 L_t^+=1+\frac{\kappa\delta m}{s}(U_t/p-1).
\]
Report one when calibration is required and $(1+L_t^+)/2$ in both systems otherwise. The largest error is $\delta(1-p)$. Every prefix likelihood has conditional mean one. The higher policy takes the first success and uses no later audits on that event. Its raw prefix reward tends to $\kappa\delta m$ as $p\downarrow0$ at fixed $m$. On no success it runs the higher policy of an independent exact-score body with probability $1-sp/\beta$ (choose $sp<\beta$). This keeps activation at most $\beta$ and loses vanishing reward. The lower policy can use the prefix, so we must bound its value on the \emph{whole} run.

For A choose the maximizing $z_0>1$ for the limiting $c$ and use the construction in Proposition~A.4 with $y=\sqrt{(z_0-1)x'}$, $d=\beta y/(x'+y)$. The raw lower value is at most $\beta k+kd(y-1)$, including any prefix audits, because the bonus is available only on the persistent cohort. The body contributes at least $m'd$ on the higher side. Division by $\beta k$ gives the claimed maximizing ratio to leading order.

For B choose $z_0=\max(1,L-w)$. When $z_0=1$ use the inclusion bound. Otherwise use Construction~A.14 at $x'$ with $u=a=z_0-1$ in that construction. The bonus martingale extends backwards through the prefix at its mean $\beta u$. Hence the raw lower value is at most $\beta k z_0$ including prefix audits. The higher body earns at least $\beta k[1+u(\log(x'/z_0)-O(1))]$. Adding the prefix, dividing by $\beta k z_0$ and using $\log(x'/x)=o(1)$ gives the matching bound. The body estimates are exact and independent of the prefix, preserving the reports and any calibration requirement. The common safe-law construction applies throughout. The subsequence argument for A and the uniform bounds for B allow arbitrary error sequences.
\clearpage\section{The marginal expansion for a fixed activation cap}
\label{sec:cap}
\begin{appprop}{Fixed positive cap}{extended}
Under the hypotheses of Theorem 3.1, let $x=m/k\to\infty$ and fix $0<\beta\le1$. Then
\[
 \Gamma_A=\frac{x}{2\sqrt{x}-1}
 +\left(\frac{3}{16}+o(1)\right)\frac{\log\sqrt{mk}}k .
\]
\end{appprop}
The claim extends the range proved in Appendix A.2 when $\beta<1$. The lower construction at the end of A.2 already works on a public fraction $\beta$ of the runs. We replace only the upper-bound argument for the tighter FPR constraint. Use the notation of A.2, in particular $a=\sqrt x$, $R=ka$, and the upper-bound parameters $c,\delta,e,n_0$ of the calculation through (A5). Here $\delta$ is the coefficient from A.2, unrelated to estimation error in S3. The raw rewards are $H=mh$ and $J=ml$.
\paragraph{Upper bound with an activation constraint.}
We remove the restriction on the growth of $k$ by postponing activation until the \emph{value of the remaining opportunities} is large. We work in system $-$ on safe runs, in raw units, and use the same scales as in Appendix A.2. In particular take the positive root of $A^2-a^2=(3/4)A\log R/k$ and set $\lambda=A^2/(2A-1)$.
\begin{applemma}{Excess with at least twice the audit budget in dates}{cap-suffix}
If a continuation has $h$ dates, $2k\le h\le m$, let $V$ be its unconstrained optimum with $k$ audits (only the FPR cap is removed), and write $T_h=\E\sum_{i=1}^h(L_i-\lambda)_+$. Uniformly over such continuations,
\begin{align}
 T_h &\le \lambda(V-k)+[O(e)\log R+O_e(1)](1+V/k), \label{eq:restart}\\
 T_{2k} &\le 2(V-k)+V/k .\label{eq:short}
\end{align}
\end{applemma}
For \eqref{eq:restart} use Lemma~A.1 to write $V=kp+d$. By conditional Jensen and averaging, $d\ge h(1-p)_+$, so
\[
 V-k\ge k(p-1)_++d/2 .
\]
When $h\ge n_0$, sum (A5) from $h$ to $n_0$ and use the same terminal estimate as before. Replace $p-1$ by $(p-1)_+$ in the initial bound for $Q_h$ and in the harmonic sum. Their combined coefficient is at most
$mc+(3/4)\delta\log R+O(e)\log R+O_e(1)$.
The last two errors multiply at most $1+p$. The remaining charges are $O(1)d+O_e(1+p)$. Since $\lambda\to\infty$ and $k\lambda=mc+(3/4)\delta\log R$, this proves~\eqref{eq:restart}. If $h<n_0$, the terminal estimate alone gives $T_h\le d+O_e(p)$.

For \eqref{eq:short} write $z=Y_{i-1}$ and $Y=Y_i$. For $\lambda\ge2$,
\[
 (L_i-\lambda)_+\le (L_i-Y)_++L_i\ind_{\{z>2\}}
       +\ind_{\{z\le2\}}(Y-2)_+ .
\]
The middle terms sum in expectation to at most
$\sum_i\E(z-1)_+\le2k(p-1)+d$ by conditional mean one and Jensen. The last terms sum to at most $p$ because, given the past, each is bounded in expectation by the drift of $(Y_i-2)_+$. This proves \eqref{eq:short}.

\paragraph{When to activate.}
It suffices to consider pairs approaching the leading ratio. Indeed for each $m,k$ take a pair within $1/k$ of the supremum. The leading result and Proposition~A.4 imply $J/(\beta k)\to2$. Let $V_t(j)$ be the conditional expected unconstrained optimum on dates $t+1,\ldots,m$ with $j$ audits and put $V_t=V_t(k)$. Write $W=\E V_0$, so $W\le J/\beta\le3k$ eventually by independent activation. For $t\le N=m-2k$, define
\[
 g_t=(L_t+V_t(k-1)-V_t)_+,\qquad
 V_{t-1}=\E[V_t+g_t\mid\F_{t-1}].
\]
Thus $V_t$ is a nonnegative supermartingale. Omitting a uniformly selected audit index from a simulated optimal policy gives $V_t(k-1)\ge(1-1/k)V_t$. In particular $L_t\le g_t+V_t/k$.

Let $\tau$ be the first $t\in\{1,\ldots,N\}$ with $V_t>6k/\beta$, stopped at $N$ if there is no crossing. Denote a crossing, including at $N$, by $E$ and put $q=\Pr(E)$. Bounded stopping gives $q\le\beta/2$. Write
\[
 B_*=\E[\ind_E(V_\tau-k)],\qquad
 D_*=\E\sum_{t=1}^{\tau}g_t+\E[\ind_{E^c}(V_N-k)] .
\]
Both are nonnegative, and $W=k+B_*+D_*$ by telescoping. Mix two feasible hard-budget rules. With probability $\alpha=(\beta-q)/(1-q)$ use the unconstrained optimum from the start. Otherwise wait for a crossing and use the unconstrained continuation only after it. The FPR is at most $\alpha+(1-\alpha)q=\beta$, hence
\[
 J\ge\alpha W+(1-\alpha)\E[\ind_E V_\tau]
   =\beta k+B_*+\alpha D_*,\qquad \alpha\ge\beta/2.
\]

Before a crossing $(L_t-\lambda)_+\le g_t$ for sufficiently large $x$, since $\lambda>6/\beta$. At a crossing one additional charge $V_\tau/k$ is enough. Its expectation is at most $W/k$. Apply \eqref{eq:restart} on crossing and \eqref{eq:short} on no crossing, always beginning \emph{after} $\tau$. All expectations of $V_\tau/k$ are bounded by $3$. Thus
\[
 T_m\le\lambda B_*+2D_*+O(e)\log R+O_e(1).
\]
For large $x$ we have $\alpha\lambda\ge2$. The higher policy spends at most $k\beta$ audits in expectation and the excess $T_m$ is fixed by the marginal laws. It follows that
\[
 H\le k\beta\lambda+T_m\le\lambda J+O(e)\log R+O_e(1).
\]
Divide by $J\ge\beta k$, take $x\to\infty$ at fixed $e,\beta$, and then $e\downarrow0$. The approximation error $1/k$ in the choice of the pair is negligible. This establishes the same second term for every fixed $\beta>0$. The proof makes no uniform assertion for $\beta$ tending to zero.
\clearpage\section{How to verify the finite bounds in Figures 5 and 6}
\label{app:finite}

All entries concern optima over finite laws, allowing limits of such laws. The scripts use feasibility to bound an optimum from one side and a universal inequality to bound it from the other. A search chooses parameters. Replaying those parameters establishes the inequality even if a better choice exists. The \href{https://github.com/Cyh1368/evaluation-ambiguity/tree/v1.0.0}{public repository} contains the derivations, designs, integer recurrences and plotted coordinates. Run \texttt{bash verify.sh} from its root directory to check the numerical bounds and the plotted values.

\subsection{One harm at 50 actions per audit}

\begin{center}
\small
\begin{tabular}{@{}crlll@{}}
\toprule
Report & $k$ & Outward interval & Lower & Upper\\
\midrule
A & 1 & $[4.25633,4.38597]$ & Price process & Fractional policy\\
B & 1 & $[2.22980,2.23005]$ & \multicolumn{2}{l}{Directed recursion, Proposition~D.1}\\
A & 100 & $[3.8120,3.8194]$ & Price process & Fractional policy\\
B & 100 & $[2.19736,2.40878]$ & Wins before expiry & Successive replacements\\
\bottomrule
\end{tabular}
\end{center}

\paragraph{A. A policy giving a universal upper bound.}
Write $H=mh,J=ml$ as in Appendix~A. Use the common expected sum of $(\alpha L_t-\lambda)_+$ before the final $d$ dates and $\alpha L_t$ thereafter as a reference. The higher policy earns at most this amount plus $k\lambda-\min(\lambda,\alpha d)$ in scaled units. Indeed, if an audit remains, at most $k-1$ early prices were paid. Otherwise the entire final reference of conditional mean $\alpha d$ is lost.

On the lower side, with fractional capacity $y$, spend $\min(y,d)$ on a fixed final schedule. For each earlier date choose $0\le u\le\min(1,y)$ before the observation. Spend $u$ if $\alpha L_t>\lambda$ and $(u-\alpha)_+$ otherwise. The coefficient on $L_t$ in reference minus reward is at most $\alpha-u$ on both branches. Thus a valid bound on the difference obeys
\begin{align*}
 v_d(y)&=\alpha d-\min(y,d),\\
 v_{n+1}(y)&=\min_u\{\alpha-u+\max[v_n(y-u)-\lambda,\ v_n(y-(u-\alpha)_+)]\},\\
 \alpha H-J&\le s=v_m(k)+k\lambda-\min(\lambda,\alpha d).
\end{align*}
Any tested subset of actions suffices. For capacity ticks $1/g$ interpolate adjacent plans by taking weighted averages of their fractional expenditures pathwise. The rule in Lemma~A.1 rounds the cumulative expenditure. At an interpolated crossing round the loss upward in units $1/(10^6g)$. For $s\ge0$ use $(1+s/k)/\alpha$ as a ratio upper bound since $J\ge k$. For $s<0$ one may use $1/(\alpha-s/m)$ since $H\le m$.

At $m=50$ use $(g,\alpha,\lambda,d)=(500,114/500,1,4)$, giving $s=0$ and $H/J\le500/114$. At $m=5000$ the tuple $(500,131/500,1,3)$ gives $s=33380782/(5\cdot10^8)$. The separate gap calculation uses $(100,1,12.75,13)$, giving $s/m=.253699504184$.

\paragraph{A. Matching lower witnesses.}
On the lower side start a public price at $z_*$ with probability $q$, otherwise at base $b$. At $z>b$ promote to a chosen $z'\ge z$ with probability $(z-b)/(z'-b)$, falling to the base otherwise. On promotion choose $y\ge z'$ and pay score $y$ with probability $1/y$, moving the price to $y$. On failure pay zero and randomize between grid neighbors of $(z'-1)y/(y-1)$ with that mean. Both transitions preserve the price in expectation. The active score is dominated by the resulting price. Base one pays one. Base zero uses a scale-$10^{10}$ lottery whose entire expected score is charged separately. Optional sampling therefore bounds $J$ by $k[b+q(z_*-b)]$ plus the expected number of base-zero trials.

At $m=50$ take $b=1,z_*=2$ and $q=97060026897756167148343/10^{23}$. Give all runs a final unit score. On the higher side at each earlier date assign trials in descending order of scale to runs still without a recommended win. Match the other masses by padding and ignore those outcomes. Take the first recommended win or the last unit. Each assigned unit of mass earns one in expectation and uses up $1/y$ of that mass. Floor both the supplied and assigned masses, ceil the mass used up, and retain the final unused mass, all on a $10^{-23}$ grid. This gives $H/J\ge4.25633969$ using the time-dependent choices in \texttt{separate.py}. The simple fixed-scale Construction~A.3 gives only $50/(2\sqrt{50}+1)$ here.

At $m=5000$ take $(b,z_*,q)=(1,2,.865254)$ for the ratio and $(0,14,.922739)$ for the gap. Give priority to runs with the fewest wins. If $F_j$ is the mass with fewer than $j$ active wins, set $F_0=0$ and initially $F_j=1$ for $1\le j\le k$. Let $A_t(v)$ integrate the win probability over the first $v$ mass assigned, counting zero for base trials. Then
\[
 F'_j=F_j-A_t(F_j)+A_t(F_{j-1}).
\]
The update is monotone in both inputs. Floor propagated masses on a $10^{-22}$ grid, subtract an upper integral and add a lower integral. For the ratio collect the first $k$ active wins, and for the gap also take rare base wins, subtracting $m/10^{10}$ from the probability lower bound for possible earlier exhaustion. This gives $H/J\ge3.81204939$ and $(H-J)/m\ge.25207048$ on the respective pairs. The note on 5,000 dates gives the missed-mass allowance and grid rules.

\paragraph{Other A rows.}
For $k=1$, $m=2,3,5,10,16$, compute the exact ratio by testing the sign of $\max(H-cJ)$. Tag a higher policy by remaining count and audit bit at each date, filling any unused capacity by the horizon. In a lower tag tree use nonnegative safe and likelihood masses per child, each summing to its parent's safe mass. For each date and pre-decision count their totals agree and equal the incoming safe flow from the previous count update. Reward the marked likelihood mass and subtract $c$ times the largest reward on this tree over feasible lower policies. The latter is a finite maximum of linear functions. Conversely, in the higher system redraw nodes within each count with probabilities proportional to safe mass. This restores the marginal laws and conditional means. A full-support perturbation treats zero masses. The exact-dual note eliminates histories by piecewise linear cuts. The solver checks primal and dual optimality over rationals, giving e.g.\ $4/3$ at $m=3$ and $53/33$ at $m=5$.

For the other one-audit rows use the same martingale design as at 50. With 100 audits use the count recursion above with a single active scale and unit base, except at 200 and 300 dates, where one slot is reserved for a vanishingly rare base win. The supplement records each choice and every price upper bound. Taking the tightest of valid one-sided bounds preserves validity.

\subsection{Linked scores}

\paragraph{One audit.}
Use Proposition~D.1 from $G_1=0$ on $[0,6]$ in steps of $1/20000$. For a lower bound restrict $b$ to the grid and floor values in units of $1/2000000$. For an upper use the left end of each cell for the nonincreasing $G(b)$ and the right end for $b$ in the bracket. Ignore negative brackets and round up. Bracket the crossing with $a-1$, checking the right endpoint at every step. At $m=50$ the bracketing ticks are $4459600$ and $4460100$. At $a=1$ and $3/4$ the same calculation checks Proposition~\ref{prop:absolute} directly, including an integer comparison with the quadratic irrational. The exact first two ratios at $m=2,3$ are $1,2-\sqrt3/2$, by substituting $G_2(a)=(1-a)_+$.

For the long horizons use the finite chain inequalities of Appendix~D, with rational checks of the logarithms for the constant and outward rounding to $10^{-10}$ for displayed bounds. At $2^{11},\ldots,2^{14}$ intersect with another directed recursion on $[0,10]$ of spacing $1/4000$ in units $10^{-5}$. The bounds on the residual at 1,024 lie above $C_B/2$ and those at 2,048 below it. This proves the change in which approximation is closer.

\paragraph{Several audits, lower.}
Use nondecreasing bonuses $0<c_1=\cdots=c_k\le\cdots\le c_n$ and put $1/c_i=0$ beyond $n$. Choose a terminal win index $N$ with $\Pr(N\ge i)=c_1/c_i$. Reveal it at launch only on the higher side. Until win $i$, use trials paying $1+c_i$ with probability $1/(1+c_i)$ and zero otherwise. After the last win pay ones. The lower side learns continuation after each win. Its current bonus price is a supermartingale since the continuation chance is $c_i/c_{i+1}$. Thus $J\le k(1+c_1)$. Targeting the last $k$ wins gives
\[
 \frac HJ\ge \frac{c_1}{k(1+c_1)}
 \sum_{i=1}^n(1+c_i)F_i(m)(1/c_i-1/c_{i+k}).
\]
Here $F_i(t)$ is the probability of reaching win $i$ by time $t$ with no expiry. Use $F_0=1$, $F_i(0)=0$ for $i>0$ and add $(F_{i-1}-F_i)/(1+c_i)$ from the previous row, rounding down. At 5,000 dates the verified lower fraction is $123250026931168023/56090000000000000$. Also test a late choice between an ordinary and a rare lottery after $k-1$ unit dates, using exact binomial tails.

\paragraph{Several audits, upper.}
Take the lower score-only dual price $Y$ in Lemma~A.1. The joint law of scores and these prices transfers since the price uses only score histories. Start $k$ slots at $T$ and replace the smallest slot $b$ by $u=(\min(L_t,Y_t)-1)_+$ whenever larger. This dominates any selected bonuses. Write
\[
 E=\frac1{2ke(1-e)},\quad c=\frac{1-E}{x-1},\quad
 \gamma=c(1-e),\quad A=1-c(1-2e-e/f)
\]
for $0<e<1/2$, $E<1$, $f>0$, $0<A\le1$. The successive-replacements note proves that if every one-slot sequence starting at $T\ge f$ accumulates at most $V$ in charges $(A-b/u-\gamma u)_+$, then
\[
 H/J\le\max\{1+T+V/k+E,\ V+cx+E\}.
\]
The proof charges each increase to the price, its convexity remainder and the current score. The price need be a martingale only in the lower system.

To bound a sequence, rescale slot values by $\gamma/A$ and use bins $[20/i,20/(i-1))$ for $1\le i\le9000$, with infinite right endpoint for the first. Positive gains move to smaller indices. For $S=10^{12}$ use
\[
 D_i=\max\left(\{0\}\cup
 \{D_j+S-\lfloor20S/j\rfloor-\lfloor S(j-1)/i\rfloor:1\le j<i\}\right).
\]
Then $V=AD_i/S$ suffices at $T=\max(f,20A/(\gamma i))$. At 5,000 dates take $(e,f,i)=(.09,1.2,848)$ to obtain $371793850242249991/154350000000000000$. Minimize over the tested certificates and the A upper, valid by inclusion.

\subsection{Complete correction with all labels}

\paragraph{Lower.}
Each $r$-set gets unit mass. For a window of width $w$ among $n$ available dates let $P$ be incoming mass, $N_j=\binom wj\binom{n-w}{r-j}$ and $y=\binom{n-1}{r-1}$. A flag of probability $a$ is seen only by the better informed supervisor. For occupied flagged masses $F_j$ require
\[
 0\le F_j\le N_j,\quad F_r\ge a\ell y,\quad
 \sum jF_j=awy,\quad \sum F_j\le aP,\quad
 P'=P-\sum N_j-aP+\sum F_j\ge0 ,
\]
where sums run from 1 to $r$. Place $a\ell y$ in $\ell$ disjoint $r$-groups, showing their placement on a flag. Equal incidence gives the passive score $y/P$ in both systems. The higher policy earns at least this grouped mass. Continue with $P'$ only on no flag and no occupation. Start with $P=\binom mr$ and require the last flag to be certain. Unoccupied flagged endings use the earlier silent dates. The lower supervisor can reconstruct at most one successful set from each padded reply string with $r$ hits, giving precisely the blind value $\binom kr/\binom mr$. The designs also allow a first window of roots linked to future groups. The joint-label note checks those incidences and the residual law. Each endpoint takes the best applicable design, including the flat partitions.

\paragraph{Upper.}
Combine the blind bound with the inequalities in the pooled-audits and joint-label notes. After a public price threshold trigger, pool $b$ exponential draws of rate $q$ along cumulative posterior mass, saving $k-b$ dates for a blind schedule. For $2\le j\le r$ use $j\le b\le k-r+j$, $0<q<(j-1)/(jr)$, $s=(b-j)q$ and $D=\binom{k-b}{r-j}/\binom m{r-j}$. For the first $j$ hits, bounding over possible earlier replies gives
\[
 d_*^j\ge
 \frac{\prod_{i=2}^j[(\binom{\ell+i-1}{i}+s)/(1-rqj/(j-1))]}
 {CD\, [b!/(b-j)!]q^j}.
\]
For $j=1$ take $d_*=1,s=0$. Round the root upward by an integer power comparison. A reserve of $n\ge k$ dates contains a hypergeometric number $Z$ of harms. For $1\le t\le r$ put $\lambda=\E\min(Z,t)/n,\ \mu=t/n$. The blind payment on the complement of trigger event $A_u$ is at least $\lambda-\mu\Pr(A_u)$ in units of $1/C$. Thus $(u-\mu)\Pr(A_u)\le CJ-\lambda$ in the probability units of Appendix~B. Integrating this bound with the pooled one gives the explicit one-variable maximization in the joint-label note. Its derivative changes sign at a Lambert root. The checker verifies the upper root and logarithms by rational series with remainder. The scripts retain earlier upper bounds whenever tighter.

The exact fractions for both endpoints are the final columns of \texttt{joint.csv}. Divide by $x^{r-1}$ before plotting. Compare the interval to the midpoint of the two predictions using 55-digit logarithms with a $10^{-40}$ guard. An interval crossing that midpoint leaves the ordering unresolved. The bounds certify a smaller absolute error for the refinement in seven of 27 cases and leave twenty unresolved. At $r=4,x=1000$ the ratio between the upper and lower endpoints is still 5.312, rounded to three decimals. Neither approximation is used as a bound.
\clearpage\section{What if the harm location changes?}
\label{sec:timing}
For a common exogenous prior $q$ with $0<c_-\le m q_t\le c_+$, the all-clear simulation gives $J_q(\pi)=\sum_t q_t\E_0[I_tL_t]$. Each feasible policy has between $c_-$ and $c_+$ times its uniform-prior value. Taking optima and then suprema over the same matched pairs gives
\[
 (c_-/c_+)\Gamma_R\le\Gamma_R(q)\le(c_+/c_-)\Gamma_R,\qquad R=A,B.
\]
The projection for C preserves every $\E_0[I_t L_t]$ simultaneously, hence the attainable vector of per-time interception probabilities and the optimum for every common prior.

An agent can also time its attack using earlier public cues. At $m=5000,k=100,\beta=1$, two systems with the same joint law of forced-time scores can then have guaranteed interception above $74.99\%$ and below $11.6\%$, respectively. Conditioning on the agent's choice selects histories. A test that forces harm at a given time samples the original histories.

\subsection{Choosing an attack time from public cues}\label{app:timing}

Set $\beta=1$. The supervisor commits to a policy. Before each proposal, an attacker observes the previous public history but no audits or private seed. It must launch once by date $m$. Given this choice, tilt the current safe kernel by $L_t$ and keep all earlier proposals unchanged. The conditional mean one property normalizes each kernel. We compare the largest interception probability guaranteed against every such launch rule. The reported likelihoods come from \emph{forcing} a launch at each date separately.

Draw independent types, weak with probability $u\in(0,1)$ and strong otherwise. A weak trial has score one. A strong trial has score $1/\eta$ with probability $\eta=m^{-3}$ and zero otherwise, with fresh randomness. In one system the current type arrives with the proposal, after the attacker decides. In the other, reveal the type one date earlier for $t\ge2$. Both have identical safe score paths in law. The product construction supplies a common public law. Its extra independent observations can randomize either player's decisions without revealing the relevant future draws.

In the first system audit the first $k$ strong positives. At the selected date the type is fresh, and an attack on a strong date gives a positive with certainty. The probability of an earlier strong positive is at most $m\eta$. The guaranteed value is at least $1-u-m\eta$.

In the other system the attacker privately draws a uniform rank from $1$ to $w$, attacks at that weak date among dates $2,\ldots,m$, and uses the last date if necessary. This rule is predictable. On a safe tape with at least $w$ such dates, attacking on any selected weak date leaves its proposal unchanged. For each fixed policy seed the all-clear schedule can cover at most $k$ of those $w$ ranks. Thus the value is at most
\[
 k/w+\Pr\{{\rm Bin}(m-1,u)<w\}.
\]
At $m=5000,k=100,u=1/4,w=1000$, the second term is at most
$(4999)(3/16)/(4999/4-1000)^2$ by Chebyshev's inequality. This gives the figures in Section~\ref{sec:timing}. Taking $u=\sqrt{k/m}$ and $w=\lfloor(m-1)u/2\rfloor$ sends the first guarantee to one and the second upper bound to zero as $x\to\infty$. This example changes the timing game. It makes no claim about an attacker allowed to inspect a fresh draw before acting.
\end{document}